\pdfoutput=1
\documentclass[10pt,twocolumn,letterpaper]{article}
\usepackage[T1]{fontenc}
\usepackage[pagenumbers]{cvpr}

\newcommand{\tightmethodtitle}[1]{{\fontsize{11}{13}\bfseries\textls[-35]{#1}}}

\usepackage{xcolor}

\usepackage{microtype}

\newcommand{\papertablestyle}{%
  \footnotesize
  \setlength{\tabcolsep}{0.4pt}%
  \renewcommand{\arraystretch}{1.1}%
}

\definecolor{cvprblue}{rgb}{0.21,0.49,0.74}
\usepackage[breaklinks,colorlinks,allcolors=cvprblue]{hyperref}

\title{MoBridge: Learning Transferable Latent Actions for Cross-Embodiment World Modeling}
\author{%
  Henglei Lv$^{1,2}$ \quad Bailin Deng$^{3}$ \quad Xiaoqiang Liu$^{4}$ \quad Yan Zhou$^{4}$ \quad Pengfei Wan$^{4}$ \quad Lin Gao$^{1,2,*}$\\[4pt]
  {\normalsize $^{1}$Institute of Computing Technology, Chinese Academy of Sciences \quad $^{2}$University of Chinese Academy of Sciences}\\[2pt]
  {\normalsize $^{3}$Cardiff University \quad $^{4}$KlingAI Research}\\[3pt]
  {\small Project Page: \url{https://sagileo.github.io/MoBridge} \quad Code: \url{https://github.com/sagileo/MoBridge}}
}
\newcommand\blfootnote[1]{%
  \begingroup
  \renewcommand\thefootnote{}\footnote{#1}%
  \addtocounter{footnote}{-1}%
  \endgroup
}

\makeatletter
\apptocmd{\@maketitle}{\vspace{-12pt}\noindent\begin{minipage}{\textwidth}
\centering
\includegraphics[width=\textwidth]{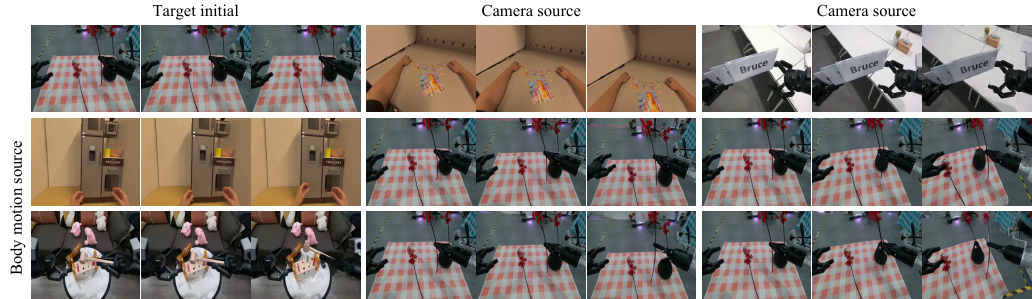}
\captionof{figure}{\textbf{MoBridge: cross-scene and cross-embodiment motion transfer.}
Rows and column groups independently vary body-motion and camera sources under fixed target initial conditions.
The shared latent-action interface supports video-driven and action-driven world modeling, with potential applications in motion-consistent demonstration synthesis for embodied learning.}
\label{fig:teaser}
\end{minipage}
\par\vspace{10pt}
}{}{\PackageError{mobridge}{Unable to insert title teaser}{}}
\newcommand{\supplementcontents}{\@starttoc{toc}}
\makeatother
\patchcmd{\maketitlesupplementary}{Supplementary Material}{Appendix}{}{\PackageError{mobridge}{Unable to rename appendix header}{}}
\patchcmd{\maketitlesupplementary}{\vspace{1.0em}}%
  {\vspace{1.0em}\par
\begin{minipage}{\textwidth}
\normalfont\normalsize\raggedright
\pdfbookmark[0]{Appendix Contents}{suppcontents}
{\large\bfseries Contents\par}
{\small\supplementcontents}
\end{minipage}
\par\vspace{.6em}}%
  {}{\PackageError{mobridge}{Unable to place the appendix contents}{}}

\begin{document}
\addtocontents{toc}{\protect\setcounter{tocdepth}{-1}}
\maketitle
\begin{abstract}
    Latent actions\blfootnote{$^*$Corresponding author.} offer a shared manipulation interface across scenes and embodiments.
    A general-purpose representation must support faithful reconstruction while preserving action semantics in novel scenarios.
    Regression-based visual reconstruction can favor demonstration-specific representations, entangling body motion with appearance and camera changes.
    We introduce \textbf{MoBridge}, an end-to-end latent-action world model that learns transferable motion representations from egocentric human and robot videos.
    A dual-mask encoder and Restricted Information Flow separate body-motion and camera pathways within a Mixture-of-Transformers.
    A latent expert contextualizes motion using the target's first frame and initial state.
    Joint visual--kinematic flow matching trains video, body-action, and camera-trajectory generation with a pretrained video decoder.
    Action/camera flow matching supports generalization across target conditions by modeling conditional motion distributions rather than regressing clean trajectories.
    Cross-pair action supervision enforces shared tool-center-point (TCP) motion and embodiment-specific articulation across target conditions without paired transfer videos.
    As a downstream application, MoBridge-13-AC predicts latents from explicit controls for action-driven world modeling, demonstrating latent-space robustness and predictability.
    MoBridge achieves state-of-the-art cross-scene and cross-embodiment motion transfer between hands and robots, with independent body-motion and camera control and zero-shot generalization to unseen robot embodiments.
    \end{abstract}


\section{Introduction}
\label{sec:introduction}

General-purpose action representations can provide a shared interface for world models to simulate action outcomes~\cite{gao2025adaworld,gao2026dreamdojo}.
Egocentric manipulation requires preserving motion semantics across human hands, robot arms, and diverse scenes.
We study video-driven motion transfer: a source demonstration drives video generation for a target hand or robot from its initial observation and state (Fig.~\ref{fig:teaser}).
Potential applications include motion-consistent demonstration pairs for embodied in-context learning~\cite{zhou2026zerowam}, human-to-robot video synthesis~\cite{xie2025human2robot}, and visual planning~\cite{du2023unipi,gao2025adaworld}.

Manipulation video models use explicit hand geometry~\cite{zhang2026jointcontrol,wang2026hand2world,chen2026handsonworld} or robot actions~\cite{guo2026ctrlworld,gao2026dreamdojo} for control.
Video transfer with these explicit-control models typically requires control estimation and retargeting to target coordinates, morphology, and initial state.
Estimation errors can propagate into generation; kinematic and contact mismatches can impair transfer~\cite{xin2026retargeting,xie2025human2robot}.

Latent actions offer a video-derived interface for policies~\cite{ye2025lapa,tharwat2025lawm,kim2025uniskill} and world models~\cite{gao2025adaworld,jiang2026olafworld}.
A target-conditioned decoder can realize their motion semantics without separately estimating and retargeting explicit trajectories.
However, self-reconstruction can entangle motion with source appearance, object dynamics, and camera changes~\cite{jiang2026olafworld,wei2026cdlam}.
Egocentric transfer must distinguish \emph{body motion}---the manipulating hand or arm's movement---from camera motion.
Robot-mounted cameras may follow the base, head, or arm; human videos also capture gaze shifts and incidental head motion~\cite{wang2026hand2world,chen2026handsonworld}.
A reach should transfer independently of head jitter, separating \emph{what motion is performed} from \emph{how it is observed}.

Common two-stage pipelines learn latent actions through regression-based visual reconstruction, then freeze the encoder for downstream training~\cite{ye2025lapa,gao2025adaworld}.
Frozen representations may mismatch downstream tasks~\cite{wang2025colaworld}, while visual regression can favor source appearance over transferable dynamics~\cite{nikulin2025laom,wei2026cdlam}.
Flow matching~\cite{lipman2023flowmatching} instead learns conditional distributions through noise-conditioned velocity prediction.
CoLA-World~\cite{wang2025colaworld} jointly trains latent actions and a video generator with this objective.
Yet visual reconstruction alone neither specifies transferable kinematics nor ensures action quality~\cite{yeom2026makes,fu2026reconstructing}.
We therefore combine visual--kinematic supervision with direct transfer training.

We introduce \textbf{MoBridge}, an end-to-end latent-action world model that learns transferable motion representations with separate body-motion and camera pathways.
Our dual-mask latent motion encoder uses grouped queries to extract complementary evidence, while Restricted Information Flow separates the pathways within a three-expert Mixture-of-Transformers.
A latent expert contextualizes source motion with the target's first frame, initial state, and embodiment; the pretrained backbone synthesizes video.

Our \emph{joint visual--kinematic flow matching} objective optimizes the latent encoder and pretrained video decoder~\cite{wan2025wan}.
Flow matching~\cite{lipman2023flowmatching} reconstructs video, body actions, and camera trajectories; video supervision shapes both latent groups, while kinematic objectives constrain their respective factors.
Action/camera flow matching supports generalization by learning conditional motion distributions instead of clean-target predictions.
Ablations show that stronger self-reconstruction need not yield better transfer.

We further introduce \emph{TCP-consistent cross-pair action supervision} for direct transfer training.
Source body-motion latents are combined with another demonstration's initial conditions and supervised against retargeted body actions.
Shared tool-center-point (TCP) motion unifies the control interface, while robot aperture and MANO~\cite{romero2017mano} articulation retain embodiment-specific detail.
This enforces cross-target motion consistency without paired transfer videos.

Experiments demonstrate cross-scene and cross-embodiment transfer, zero-shot generalization to unseen robots, appearance robustness, and cycle consistency.
For downstream action-driven world modeling, \textbf{MoBridge-13-AC} predicts latents from explicit controls to drive the same frozen decoder, demonstrating the interface's predictability.

Our contributions are threefold:
\begin{itemize}
  \item \textbf{Body--Camera-Disentangled Latent World Model}: an end-to-end architecture combining dual feature masks, Restricted Information Flow, and a target-conditioned latent expert for compositional motion transfer.
  \item \textbf{Joint Visual--Kinematic Flow Matching}: a generative latent-action learning strategy that jointly reconstructs video, body actions, and camera trajectories, linking visual dynamics to factor-specific kinematics.
  \item \textbf{TCP-Consistent Cross-Pair Action Supervision}: an action-space objective enforcing shared TCP motion and embodiment-specific articulation across source--target recombinations, without paired transfer videos.
\end{itemize}

\begin{figure*}[t]
 \centering
 \includegraphics[width=\textwidth]{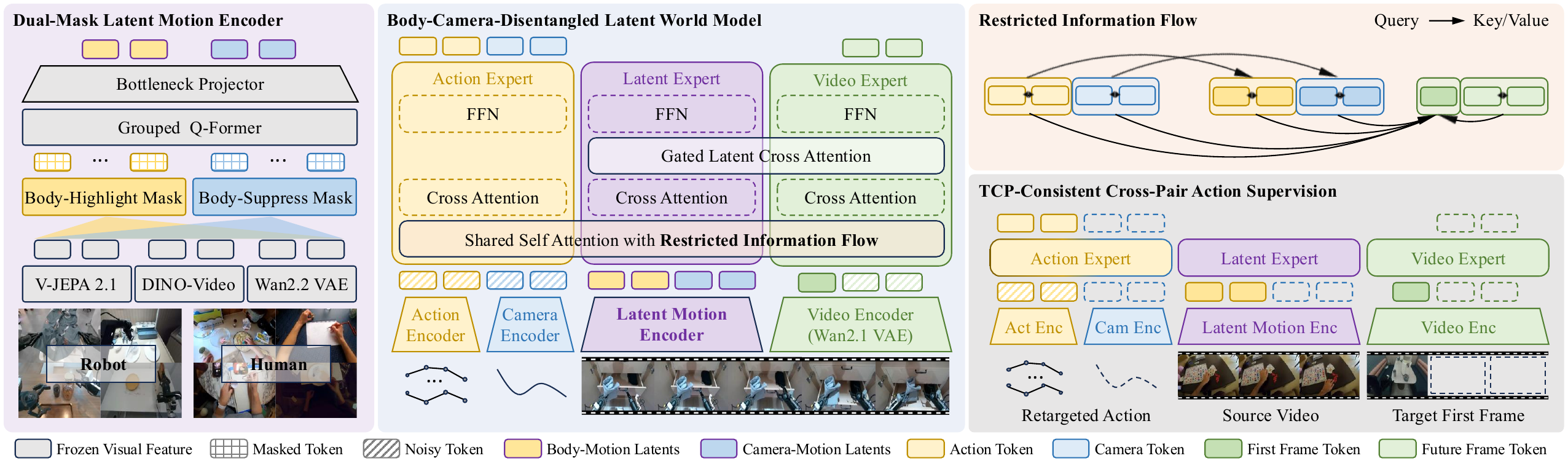}
 \caption{\textbf{Overview of MoBridge.}
 Dual-mask encoding produces body-motion and camera latents.
 The latent expert contextualizes them with target initial conditions for video/action generation.
 Restricted Information Flow separates pathways; arrows show query-to-key/value access.
 Cross-pair action supervision preserves relative source TCP motion and adapts articulation to target conditions.}
 \label{fig:pipeline}
\end{figure*}

\section{Related Work}
\label{sec:related_work}

\paragraph{Latent action learning.}
Latent actions compress visual transitions into compact interfaces for policy learning~\cite{ye2025lapa,tharwat2025lawm,bu2025univla,kim2025uniskill} and video-based robot pretraining~\cite{shen2026ld4wam,chen2024igor,tang2026alam}.
Two-stage world models typically freeze reconstruction-trained latent encoders before fitting video generators~\cite{gao2025adaworld,jiang2026olafworld,zhao2026rynnworldlatent,gao2026dreamdojo}, potentially leaving their features mismatched to downstream requirements.
Regression-based visual reconstruction can also retain appearance cues alongside motion, limiting transfer beyond the source context~\cite{nikulin2025laom,wei2026cdlam}.
To reduce these shortcuts, prior work introduces content--structure factorization~\cite{zhang2026dila}, foreground-focused learning~\cite{fechner2026masklam}, latent debiasing~\cite{wei2026cdlam}, and action supervision~\cite{nikulin2025laom}.
CoLA-World~\cite{wang2025colaworld} enables encoder--decoder co-adaptation through joint video flow matching.
Concurrent works include CLAW~\cite{ayalew2026claw}, which uses adversarial regularization without kinematic labels, and DreamX~\cite{kim2026dreamx}, which jointly models video and actions without dedicated body--camera factorization.
LAC-WM~\cite{huang2026lacwm}, also concurrent, regresses visual features and separate end-effector/camera targets under within-example cross-augmentation.
MoBridge combines shared video and factor-specific action/camera flow matching with dual feature masks and Restricted Information Flow, grounding composable body-motion and camera latents in kinematics.
Cross-pair action supervision further enforces motion consistency across different source and target examples, directly training reuse under changed target conditions.

\paragraph{Motion transfer and disentangled control.}
Reference-driven animation transfers motion through learned keypoints, attention guidance, or geometric trajectories~\cite{siarohin2019fomm,ling2025motionclone,sheng2026flexam}.
Learned motion abstractions further support cross-identity and cross-category transfer~\cite{team2026klingmotioncontrol,resslerantal2025dismo,fang2026motionbeyondmorphology}.
Camera-controlled video generation has explored pose-conditioned features and geometric positional encodings~\cite{he2025cameractrl,bai2025recammaster,bai2025syncammaster,xu2026ucm}.
More relevant to our setting, factorized controllers separate camera from subject motion~\cite{wang2024motionctrl,li2025tokenmotion,liu2026moright}.
Egocentric hand models use explicit joints, meshes, or world-space geometry~\cite{zhang2026jointcontrol,wang2026hand2world,chen2026handsonworld}, while robot world models condition simulation on explicit actions~\cite{guo2026ctrlworld,qiu2026gesim2,jiang2025enerverseac,gao2026dreamdojo}.
MoBridge drives transfer with video-derived body-motion and camera latents instead of explicit trajectories.
Target-conditioned latent interpretation adapts source motion to target appearance and embodiment; reconstruction and cross-pair supervision ground its motion semantics.

\section{Method}
\label{sec:method}

MoBridge learns transferable latent actions through a body--camera-disentangled world model, joint visual--kinematic flow matching, and cross-pair action supervision (Fig.~\ref{fig:pipeline}).
Given a source video $V_S$, it generates target video and trajectories by combining source motion with target conditions $c_T=(I_T^0,s_T^0,e_T)$.
Here $S,T$ identify source and target; $I_T^0$, $s_T^0$, and $e_T$ denote the target's initial image, initial state, and embodiment identity, respectively.

\subsection{\texorpdfstring{\tightmethodtitle{Body--Camera-Disentangled Latent World Model}}{Body--Camera-Disentangled Latent World Model}}
\label{sec:method_model}

A Dual-Mask Latent Motion Encoder extracts body-motion and camera token groups, which a Mixture-of-Transformers (MoT) interprets under target conditions.
The MoT comprises video, action, and latent experts; body-action and camera-trajectory prediction share the action expert with separate input/output interfaces.

\paragraph{Dual-Mask Latent Motion Encoder.}
We build on the frozen visual foundation model (VFM) and trainable Q-Former~\cite{li2023blip2} design of World Guidance~\cite{su2026worldguidance}.
The encoder uses Wan2.2 VAE~\cite{wan2025wan22} rather than the generation-side Wan2.1 VAE~\cite{wan2025wan}, discouraging direct source-appearance reuse through a shared codec.
V-JEPA 2.1~\cite{murlabadia2026vjepa21} supplies action-relevant dynamics, and DINO-Video~\cite{wu2026lingbotvla2} adds semantic-temporal context.
For input video $V$, a grouped Q-Former and bottleneck projector $Q_\phi$ with trainable parameters $\phi$ compress frozen visual features $F(V)$ into body-motion latents $Z_m$ and camera latents $Z_c$:
\begin{equation}
 \begin{aligned}
 Z_m&=Q_\phi(q_m,K_m\odot F(V)),\\
 Z_c&=Q_\phi(q_c,K_c\odot F(V)).
 \end{aligned}
 \label{eq:masked_encoder}
\end{equation}
Here $q_m,q_c$ are learned queries for the two groups, $K_m,K_c$ are binary feature-keep masks, and $\odot$ denotes elementwise masking before learned projection.
The body-highlight mask $K_m$ preserves hand/arm features while erasing sampled non-body regions; the body-suppress mask $K_c$ erases body features and additional background regions.
Group-isolated queries keep the two evidence streams separate.

\paragraph{Target-conditioned latent interpretation.}
The latent expert contextualizes both groups with the target's clean first-frame features, initial state, and embodiment, updating them layer by layer alongside video generation.
Delegating target adaptation lets the pretrained backbone focus on synthesis with native Wan2.1-I2V~\cite{wan2025wan} image conditioning.

\paragraph{Restricted Information Flow.}
Factor-specific attention encourages separation and limits reconstruction shortcuts (Fig.~\ref{fig:pipeline}, upper right).
Within joint token attention, body-motion and camera latent tokens attend within their own group and to the clean target reference.
Each body-action or camera-trajectory sequence reads only itself, its corresponding latent group, and the clean reference.
Noisy-video tokens read the noisy-video sequence and the clean reference, while clean-reference tokens attend only to themselves.
Future-video tokens additionally receive both contextualized latent groups through gated cross-attention.

\subsection{Joint Visual--Kinematic Flow Matching}
\label{sec:method_learning}

We use flow matching~\cite{lipman2023flowmatching} to learn conditional distributions of videos and trajectories.
Action/camera flow matching supports generalization across target conditions through noise-conditioned trajectory modeling instead of clean-target regression.
We jointly train the latent encoder and MoT, using a pretrained video model as the latent-action decoder.
Video flow matching shapes both groups; action/camera losses constrain corresponding latents.

\paragraph{TCP Action Space.}
We unify robot grippers and human hands in an 80-dimensional tool-center-point (TCP) action space.
A human hand defines a \emph{virtual gripper}: the thumb tip and a weighted index/middle fingertip form its two contacts, whose midpoint and separation give the TCP center and aperture.
Its orientation adapts HumanEgo~\cite{wang2026humanego}; robot TCPs are derived from native end-effector poses and gripper geometry.
For either side, let $p_t$ and $R_t$ be the TCP position and rotation matrix at frame $t$, expressed in the fixed initial-camera frame.
The translation $\Delta p_t$ and rotation $\Delta R_t$ relative to the initial pose are
\begin{equation}
 \Delta p_t=p_t-p_0,\qquad \Delta R_t=R_tR_0^\top.
 \label{eq:tcp_target}
\end{equation}
Here $t=0$ denotes the initial frame and $\top$ denotes transpose.
The 80D vector contains 18 TCP coordinates (3D translation and 6D rotation~\cite{zhou2019rotation} per side), two gripper apertures, and 60 local MANO~\cite{romero2017mano} pose coefficients (PCA30 per hand).
Human actions mask the aperture slots, while robot actions mask the PCA slots.
This TCP interface supports transfer to unseen manipulators while retaining embodiment-specific articulation.
Camera trajectories are poses relative to the initial camera.

\paragraph{Joint reconstruction objective.}
Self-reconstruction uses identical source and target demonstrations.
For each normalized clean target $x$ (video latents or trajectories), we construct the noisy input $x_\sigma=(1-\sigma)x+\sigma\epsilon$, where $\sigma\in[0,1]$ is the noise level and $\epsilon$ is standard Gaussian noise of the same shape.
The velocity target is $\epsilon-x$; noise and noise levels are sampled independently for video, body actions, and camera trajectories.
Squared velocity errors define $\mathcal L_{\rm self}=\mathcal L_v+\mathcal L_{\rm kin}+\mathcal L_{\rm hand}+\mathcal L_c$.
These terms supervise video, TCP motion and robot aperture, human articulation, and camera trajectories, respectively.
With video flow matching fixed, action/camera flow matching outperforms trajectory regression for transfer (Sec.~\ref{sec:ablations}).

\subsection{TCP-Consistent Cross-Pair Action Supervision}
\label{sec:method_cross}

Cross-pair supervision combines source body-motion latents $Z_m^S$ with another episode's target conditions $c_T$ to train motion reuse across initial states and embodiments (Fig.~\ref{fig:pipeline}, lower right).
The relative TCP translation and rotation from Eq.~\ref{eq:tcp_target} are copied unchanged and realized from the target's initial pose along corresponding initial-camera axes.

Absolute-width or full-range mappings can alter the initial grasp.
Our \emph{relative-travel mapping} preserves the target's initial opening by transferring the fraction of the source's remaining opening or closing travel to the target's corresponding range.
This supplies robot-to-robot and human-to-robot aperture targets, and constrains temporally regularized hand-pose fitting for robot-to-human transfer.
Human-to-human transfer applies source relative local joint rotations to the target's initial pose, followed by PCA30 projection.
Human targets retain their hand shape.
We validate source TCP labels and target initial states, screen human articulation using bounded fitting, pose-projection tolerances, and checks for degenerate grasp frames, and mask rejected targets from supervision.

We apply the same velocity-prediction objectives to these cross-pair actions and optimize the total loss
\begin{equation}
 \mathcal L=\mathcal L_{\rm self}
 +\lambda_{\rm kin}\mathcal L_{\rm cross}^{\rm kin}
 +\lambda_{\rm hand}\mathcal L_{\rm cross}^{\rm hand}.
 \label{eq:total_training}
\end{equation}
Here $\mathcal L_{\rm cross}^{\rm kin}$ supervises source TCP motion and adapted robot aperture, and $\mathcal L_{\rm cross}^{\rm hand}$ supervises retargeted human articulation; $\lambda_{\rm kin},\lambda_{\rm hand}$ weight the two terms.
The cross-pair branch shares the latent and action experts with self-reconstruction and reuses layerwise target first-frame features, avoiding an additional video-expert pass.
This trains source--target recombination without paired transfer videos.

\paragraph{Action-conditioned world modeling.}
\textbf{MoBridge-13-AC} extends the same latent interface to action-conditioned world modeling.
An additional conditional flow-matching predictor generates body-motion and camera latents from target conditions $c_T$ and specified body-action and camera trajectories.
These predictions replace video-encoded latents in the frozen world model, reusing MoBridge's cross-embodiment generative prior for explicit-action control.
Masking, coordinate conversion, attention, and retargeting details are provided in Sec.~\ref{app:implementation} (Figs.~\ref{fig:visibility}--\ref{fig:dual_mask_example}).

\begin{figure*}[!t]
  \centering
  \includegraphics[width=\textwidth]{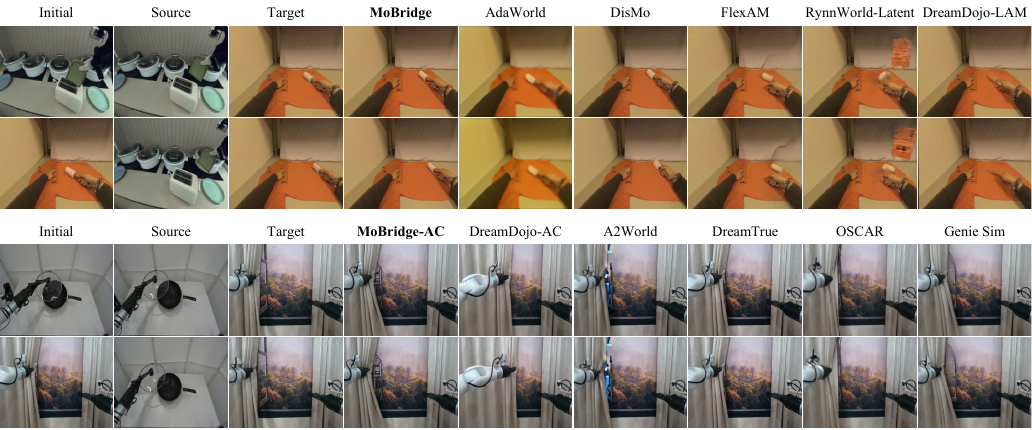}
  \caption{MotionPairBench transfer with video-driven control from Galaxea to EgoDex (top) and action-driven control from RealSource to AgiBot (bottom). The first column shows source/target initial frames; remaining columns compare two matched future instants.}
  \label{fig:qual_motionpair}
\end{figure*}

\section{Experiments}
\label{sec:experiments}
We evaluate latent action information, transferability, and independent body-motion and camera control.
Bold and underlining mark the best and second-best values within each comparison group.
Units are dB (PSNR), percent (classification), pixels (gripper trajectories), millimeters (hand-pose and TCP distances/drift), and degrees (rotation); normalized camera TransErr is dimensionless.

\subsection{Experimental Setup}
\paragraph{Training data.}
We use 400 hours of public data: 100 hours each of robot manipulation from AgiBot World~\cite{bu2025agibot}, RealSource~\cite{realsource2025world}, and Galaxea Open-World~\cite{jiang2025galaxea} (R1 Lite), and 50 hours each of egocentric human manipulation from Ego4D~\cite{grauman2022ego4d} and EgoDex~\cite{hoque2026egodex}.
For Ego4D~\cite{grauman2022ego4d}, we adapt the hand/camera pipeline of JointControlVideo~\cite{zhang2026jointcontrol}.

\paragraph{MotionPairBench.}
We construct \textbf{MotionPairBench}, a 540-case benchmark pairing 13-frame clips from held-out episodes by motion relative to their first frames.
Pairs span scenes and embodiments, covering hand/gripper translation, rotation, opening/closing, and camera motion.
Minimum motion amplitudes exclude near-static clips; maximum source--target trajectory differences ensure phase-matched motion.
These \emph{paired video references} support cross-pair action transfer; construction details are in Sec.~\ref{app:eval_materials} (Tabs.~\ref{tab:motionpair_dataset_counts}--\ref{tab:motionpair_pair_agreement}).

\paragraph{Implementation.}
We jointly train the latent encoder and MoT, adapting the Wan2.1-I2V-14B~\cite{wan2025wan} video expert with rank-32 LoRA~\cite{hu2022lora}.
For 13 frames, body-motion latents $Z_m$ and camera latents $Z_c$ each contain twelve 32D tokens.
\textbf{MoBridge-13} trains for 10,000 steps at global batch 512 with AdamW and learning rate $10^{-4}$ decaying to $10^{-6}$.
Both cross-pair loss weights are 0.25.
\textbf{MoBridge-61} adds 5,000 steps at global batch 128 for joint 61-frame generation.
Five boundary-sharing source windows yield sixty 32D tokens per group; direct latent-to-video cross-attention retains its 13-frame window alignment.
MoBridge-13-AC initializes its latent predictor from Wan2.1-T2V-1.3B~\cite{wan2025wan}, keeping the world model frozen.
Implementation and probe details are in Secs.~\ref{app:training} and~\ref{app:guide_probe}.

\begin{table}[!htbp]
\centering
\caption{LARYBench probes; baselines from DreamX~\cite{kim2026dreamx}. Inputs: two frames (first seven methods) or video.}
\label{tab:larybench}
\papertablestyle
\resizebox{\columnwidth}{!}{%
\begin{tabular}{@{}l*{9}{c}@{}}
\toprule
& \multicolumn{5}{c}{Action regression: normalized MSE$\downarrow$} & \multicolumn{4}{c}{Classification: accuracy$\uparrow$} \\
\cmidrule(lr){2-6}\cmidrule(lr){7-10}
Method & CALVIN & VLAB. & RoboCOIN & AgiBot & Avg. & Atomic & Human & Robot & Avg. \\
\midrule
LAPA~\cite{ye2025lapa} & 0.96 & 0.95 & 0.96 & 1.00 & 0.97 & 22.27 & 14.61 & 23.64 & 20.17 \\
UniVLA~\cite{bu2025univla} & 0.82 & 0.74 & 0.94 & 0.97 & 0.87 & 18.62 & 19.08 & 18.56 & 18.75 \\
villa-X~\cite{chen2025villax} & 0.86 & 0.72 & 0.94 & 0.97 & 0.87 & 15.00 & 17.80 & 29.90 & 20.90 \\
LAPA-MAGVIT2~\cite{kim2026dreamx} & 0.59 & 0.36 & 0.80 & 0.83 & 0.65 & 33.12 & 59.70 & 29.53 & 40.78 \\
LAPA-SigLIP2~\cite{kim2026dreamx} & 0.57 & 0.30 & 0.86 & 0.88 & 0.65 & 46.83 & 54.74 & 29.44 & 43.67 \\
LAPA-DINOv2~\cite{kim2026dreamx} & 0.55 & 0.26 & 0.85 & 0.86 & 0.63 & 58.04 & 55.86 & 34.19 & 49.36 \\
LAPA-DINOv3~\cite{kim2026dreamx} & 0.50 & 0.25 & 0.82 & 0.84 & 0.60 & 56.27 & 64.19 & 27.04 & 49.17 \\
\midrule
Moto~\cite{chen2025moto} & 0.43 & 0.13 & 0.54 & 0.68 & 0.44 & 41.57 & 55.11 & 56.34 & 51.01 \\
AdaWorld~\cite{gao2025adaworld} & 0.64 & 0.26 & 0.94 & 0.94 & 0.69 & 31.58 & 49.80 & 51.48 & 44.29 \\
VideoWorld2~\cite{ren2026videoworld2} & 0.72 & 0.41 & 0.82 & 0.85 & 0.70 & 14.50 & 30.24 & 37.36 & 27.37 \\
DiLA~\cite{zhang2026dila} & 0.43 & 0.09 & 0.51 & 0.52 & 0.38 & 58.51 & 65.47 & 62.76 & 62.25 \\
DreamX~\cite{kim2026dreamx} & \textbf{0.15} & \textbf{0.05} & \textbf{0.26} & \textbf{0.22} & \textbf{0.17} & \underline{68.03} & \underline{72.72} & \underline{68.26} & \underline{69.67} \\
DreamX + FAE-32~\cite{kim2026dreamx} & \underline{0.23} & 0.07 & \underline{0.31} & \underline{0.26} & 0.22 & 65.90 & 69.49 & 66.06 & 67.15 \\
\midrule
\textbf{MoBridge-13} & \underline{0.23} & \underline{0.06} & \textbf{0.26} & \underline{0.26} & \underline{0.20} & \textbf{80.73} & \textbf{80.54} & \textbf{72.31} & \textbf{77.86} \\
\bottomrule
\end{tabular}%
}
\end{table}

\begin{table*}[!t]
\centering
\caption{Video-driven body-motion transfer on MotionPairBench. Hand articulation and TCP metrics concern human targets; gripper trajectories concern AgiBot targets.}
\label{tab:video_comparison}
\papertablestyle
\begin{tabular*}{\textwidth}{@{\extracolsep{\fill}}l*{11}{c}@{}}
\toprule
Method & \multicolumn{4}{c}{Robot targets} & \multicolumn{7}{c}{Human targets} \\
\cmidrule(lr){2-5}\cmidrule(lr){6-12}
 & PSNR$\uparrow$ & SSIM$\uparrow$ & LPIPS$\downarrow$ & Gripper ADE$\downarrow$ & PSNR$\uparrow$ & SSIM$\uparrow$ & LPIPS$\downarrow$ & PA-MPJPE$\downarrow$ & PA-MPVPE$\downarrow$  & TCP ADE$\downarrow$ & TCP Rot.$\downarrow$ \\
\midrule
AdaWorld~\cite{gao2025adaworld} & 22.316 & 0.7658 & 0.2654 & 5.29 & 23.377 & 0.7396 & 0.2620 & 9.54 & 9.21  & 102.94 & 20.88 \\
DisMo~\cite{resslerantal2025dismo} & \underline{24.555} & 0.8465 & \underline{0.0759} & 2.61 & 26.239 & 0.8098 & 0.0747 & 3.98 & 3.84  & 25.97 & 6.59 \\
FlexAM~\cite{sheng2026flexam} & 24.472 & 0.8416 & 0.0772 & \underline{2.14} & \underline{26.796} & \underline{0.8152} & 0.0693 & \underline{3.61} & \underline{3.49}  & 21.83 & \underline{6.22} \\
RynnWorld-Latent~\cite{zhao2026rynnworldlatent} & 24.503 & \underline{0.8559} & 0.0803 & 2.86 & 26.510 & 0.8100 & 0.0786 & 3.74 & 3.62  & 33.53 & 7.86 \\
DreamDojo-LAM~\cite{gao2026dreamdojo} & 23.835 & 0.8400 & 0.0799 & 3.90 & 26.374 & 0.8016 & \underline{0.0688} & 3.86 & 3.73  & \underline{21.67} & 6.35 \\
\midrule
\textbf{MoBridge-13} & \textbf{26.184} & \textbf{0.8875} & \textbf{0.0503} & \textbf{1.52} & \textbf{28.963} & \textbf{0.8636} & \textbf{0.0421} & \textbf{3.36} & \textbf{3.24}  & \textbf{21.60} & \textbf{4.93} \\
\bottomrule
\end{tabular*}
\end{table*}

\begin{table}[!htbp]
\centering
\caption{Video-driven camera transfer on MotionPairBench.}
\label{tab:video_camera_comparison}
\papertablestyle
\begin{tabular*}{\columnwidth}{@{\extracolsep{\fill}}l*{5}{c}@{}}
\toprule
Method & \multicolumn{3}{c}{Video quality} & \multicolumn{2}{c}{Camera fidelity} \\
\cmidrule(lr){2-4}\cmidrule(lr){5-6}
 & PSNR$\uparrow$ & SSIM$\uparrow$ & LPIPS$\downarrow$ & RotErr$\downarrow$ & TransErr$\downarrow$ \\
\midrule
AdaWorld~\cite{gao2025adaworld} & 20.593 & 0.6846 & 0.3165 & 1.30 & 0.722 \\
DisMo~\cite{resslerantal2025dismo} & 21.839 & 0.7088 & \underline{0.1468} & \underline{1.28} & 0.622 \\
FlexAM~\cite{sheng2026flexam} & 21.603 & 0.7006 & 0.1525 & 1.52 & 0.634 \\
RynnWorld-Latent~\cite{zhao2026rynnworldlatent} & \underline{22.186} & \underline{0.7198} & 0.1502 & 1.30 & \underline{0.596} \\
DreamDojo-LAM~\cite{gao2026dreamdojo} & 20.955 & 0.6787 & 0.1566 & 1.47 & 0.672 \\
\midrule
\textbf{MoBridge-13} & \textbf{22.858} & \textbf{0.7316} & \textbf{0.1160} & \textbf{1.12} & \textbf{0.482} \\
\bottomrule
\end{tabular*}
\end{table}

\begin{table*}[!t]
\centering
\caption{GT action driven generation on MotionPairBench with (a) AgiBot robot targets and (b) human targets.}
\label{tab:action_comparison}
\label{tab:robot_action_comparison}
\label{tab:human_action_comparison}
\papertablestyle
\setlength{\tabcolsep}{1.5pt}
\begin{tabular*}{\textwidth}{@{\extracolsep{\fill}}l*{6}{c}@{\hspace{4pt}}*{7}{c}@{}}
\toprule
\textit{(a) Robot targets (AgiBot)} & \multicolumn{6}{c}{Body motion} & \multicolumn{7}{c}{Camera motion} \\
\cmidrule(lr){2-7}\cmidrule(lr){8-14}
Method & PSNR$\uparrow$ & SSIM$\uparrow$ & LPIPS$\downarrow$ & FID$\downarrow$ & FVD$\downarrow$ & Gripper ADE$\downarrow$ & PSNR$\uparrow$ & SSIM$\uparrow$ & LPIPS$\downarrow$ & FID$\downarrow$ & FVD$\downarrow$ & RotErr$\downarrow$ & TransErr$\downarrow$ \\
\midrule
DreamDojo-AC~\cite{gao2026dreamdojo} & 26.327 & 0.8931 & 0.0463 & \textbf{20.19} & 131.31 & 1.65 & 20.044 & \underline{0.7075} & 0.1714 & \underline{46.21} & \underline{486.41} & 2.26 & 0.651 \\
A2World~\cite{huang2026a2world} & 24.964 & 0.8550 & 0.0706 & 36.30 & 239.84 & 1.89 & 20.325 & 0.7055 & 0.1528 & 61.66 & 522.75 & 0.90 & 0.624 \\
DreamTrue~\cite{li2026dreamtrue} & 25.118 & 0.8834 & 0.0515 & 27.14 & 176.95 & 1.78 & 20.506 & 0.7003 & \underline{0.1386} & 46.50 & 650.76 & \underline{0.79} & 0.744 \\
OSCAR~\cite{wu2026oscar} & 24.813 & 0.8473 & 0.0705 & 26.89 & 206.22 & 2.23 & 19.478 & 0.6680 & 0.1816 & 52.64 & 644.42 & 2.28 & 0.735 \\
Genie Sim Dream~\cite{agibot2026geniesimdream} & \textbf{28.752} & \textbf{0.9255} & \underline{0.0394} & \underline{20.45} & \underline{116.38} & \underline{1.40} & \underline{20.698} & 0.6929 & 0.1826 & 52.13 & 903.56 & 1.15 & \underline{0.531} \\
\midrule
\textbf{MoBridge-13-AC} & \underline{27.421} & \underline{0.9061} & \textbf{0.0378} & 23.34 & \textbf{108.32} & \textbf{1.25} & \textbf{24.677} & \textbf{0.8214} & \textbf{0.0746} & \textbf{33.52} & \textbf{275.86} & \textbf{0.34} & \textbf{0.445} \\
\bottomrule
\end{tabular*}

\par\smallskip
\setlength{\tabcolsep}{1.5pt}
\begin{tabular*}{\textwidth}{@{\extracolsep{\fill}}l*{5}{c}@{\hspace{4pt}}*{7}{c}@{}}
\textit{(b) Human targets} & \multicolumn{5}{c}{Body motion} & \multicolumn{7}{c}{Camera motion} \\
\cmidrule(lr){2-6}\cmidrule(lr){7-13}
Method & PSNR$\uparrow$ & SSIM$\uparrow$ & LPIPS$\downarrow$ & FID$\downarrow$ & FVD$\downarrow$ & PSNR$\uparrow$ & SSIM$\uparrow$ & LPIPS$\downarrow$ & FID$\downarrow$ & FVD$\downarrow$ & RotErr$\downarrow$ & TransErr$\downarrow$ \\
\midrule
JointControlVideo~\cite{zhang2026jointcontrol} & 24.428 & 0.7564 & \underline{0.0798} & \underline{33.05} & \underline{111.54} & 22.336 & 0.7129 & \underline{0.1367} & \underline{47.06} & \underline{330.02} & \underline{1.72} & \underline{0.632} \\
Hand2World~\cite{wang2026hand2world} & 19.048 & 0.6719 & 0.2625 & 131.48 & 394.21 & 18.351 & 0.6431 & 0.2823 & 154.66 & 759.90 & 7.96 & 0.646 \\
Mask2IV~\cite{li2026mask2iv} & \underline{26.522} & \underline{0.8027} & 0.0836 & 38.82 & 148.54 & \underline{22.731} & \underline{0.7235} & 0.1632 & 55.98 & 495.43 & 2.05 & 0.798 \\
\midrule
\textbf{MoBridge-13-AC} & \textbf{30.015} & \textbf{0.8782} & \textbf{0.0358} & \textbf{22.12} & \textbf{72.98} & \textbf{25.165} & \textbf{0.7825} & \textbf{0.0923} & \textbf{35.11} & \textbf{218.31} & \textbf{0.99} & \textbf{0.384} \\
\bottomrule
\end{tabular*}

\end{table*}

\subsection{Evaluating Latent Action Representations}
\label{sec:larybench}
We probe frozen body-motion and camera latents through LARYBench~\cite{nie2026lary} action regression and classification (Table~\ref{tab:larybench}).
At matched 32-dimensional token width, MoBridge-13 exceeds DreamX + FAE-32~\cite{kim2026dreamx} by 11.05/6.25 percentage points in composite human/robot classification, with lower mean regression MSE (0.20 vs.\ 0.22).
These probes assess encoded action information; subsequent transfer tests assess cross-scene and cross-embodiment reuse.

\subsection{Motion Transfer Fidelity}
\label{sec:motion_fidelity}
\paragraph{Comparisons and metrics.}
Baselines use released checkpoints without additional training by us.
DreamDojo-LAM~\cite{gao2026dreamdojo} uses source-video latents; DreamDojo-AC~\cite{gao2026dreamdojo} is the AgiBot-post-trained action-conditioned variant.
Robot action-driven comparisons use AgiBot; video-driven comparisons cover all three robot embodiments.
Body-motion scores pool translation, rotation, and opening/closing; camera motion is evaluated separately.
We report PSNR, SSIM~\cite{wang2004ssim}, and LPIPS~\cite{zhang2018lpips}, with FID~\cite{heusel2017fid} and FVD~\cite{unterthiner2018fvd} for distributional video quality.
Framewise scores exclude the conditioning frame and weight cases equally.
Camera interfaces and scoring details are in Secs.~\ref{app:eval_metrics}--\ref{app:independent_control} (Tabs.~\ref{tab:baseline_inference}--\ref{tab:baseline_training}).

\paragraph{Video-driven transfer.}
MoBridge-13 leads PSNR, SSIM, and LPIPS in both motion subsets (Tables~\ref{tab:video_comparison} and~\ref{tab:video_camera_comparison}) and all five transfer-direction averages.
Aligned hand MPJPE/MPVPE, following JointControlVideo~\cite{zhang2026jointcontrol}, are 3.36/3.24\,mm, approximately 7\% below FlexAM~\cite{sheng2026flexam}.
Camera fidelity follows the RGB-based protocol of UCM~\cite{xu2026ucm}, with equal case weights across robot and human targets (Table~\ref{tab:video_camera_comparison}).
MoBridge-13 reduces RotErr and TransErr by 12.2\% and 19.1\% over the respective strongest baselines.
Direction-, target-, and robot motion-category breakdowns are in Sec.~\ref{app:motionpair_directions} (Tabs.~\ref{tab:video_transfer_directions}--\ref{tab:robot_body_categories}).

\paragraph{Gripper trajectory agreement.}
For AgiBot, the EWMBench~\cite{hu2025ewmbench} detector independently extracts 2D gripper bounding-box centers from generated and matched target-reference videos.
Gripper ADE compares these trajectories on common valid frames per gripper across methods.
MoBridge-13 reduces body-motion ADE from 2.14 to 1.52 pixels over the best video-driven baseline; MoBridge-13-AC reaches 1.25 with GT actions.

\paragraph{TCP motion fidelity.}
For human-target body-motion transfer, HaWoR~\cite{zhang2025hawor} and Depth Anything 3~\cite{lin2025depthanything3} recover hand and camera trajectories from generated RGB.
We compare camera-compensated, first-relative TCP displacement and rotation with frozen source-retargeted references (Table~\ref{tab:video_comparison}).
First-frame anchoring retains trajectory errors without aligning predictions to the reference.
MoBridge-13 leads both TCP measures, supporting fidelity beyond aligned hand shape.
Additional TCP references, action-driven scores, and final-frame errors are in Secs.~\ref{app:tcp_motion},~\ref{app:guide_action} (Tabs.~\ref{tab:gt_hand_fidelity},~\ref{tab:motionpair_action_motion_types}).

\paragraph{Action-driven world modeling.}
Explicit target controls test the predictability of the learned latent interface.
Under GT action control (Table~\ref{tab:action_comparison}), MoBridge-13-AC leads LPIPS and FVD in both motion subsets and target domains, alongside both camera errors.
The same latent interface supports video- and action-driven world modeling; additional transfer results are in Sec.~\ref{app:guide_action} (Tabs.~\ref{tab:motionpair_action_motion_types}--\ref{tab:motionpair_robot_directions}).

\paragraph{Qualitative comparisons.}
In Fig.~\ref{fig:qual_motionpair} (top), MoBridge-13 reproduces robot-to-human rotation that baselines under-reproduce.
With explicit actions (bottom), MoBridge-13-AC follows the requested motion; baselines move too little or in the wrong direction.
Fixed-head Genie Sim Dream~\cite{agibot2026geniesimdream} cannot follow the prescribed camera trajectory.
Fig.~\ref{fig:qual_motionpair_camera} (Sec.~\ref{app:qual_comparisons}) shows further camera-motion comparisons.

\par\penalty0
\begin{samepage}
\subsubsection{Generalization on Unseen Embodiments}
\label{sec:unseen_embodiments}
We evaluate transfer to robot embodiments absent from initial training, testing zero-shot generalization and adaptation through brief fine-tuning.
\par\end{samepage}

\paragraph{MotionPairBench-Sim.}
MotionPairBench-Sim contains 90 RoboTwin ALOHA AgileX cases across clean/random scenes and within/across tasks, with paired 13-frame references obtained by replaying retargeted source motion.
Table~\ref{tab:robotwin_13frames} compares zero-shot, clean-only, and clean+random+failure settings; the latter two follow BWM~\cite{bwmteam2026bwm} and DreamTrue~\cite{li2026dreamtrue}.
Fine-tuning excludes test episodes; clean-only training excludes randomized data.

MoBridge-13 leads all metrics in each setting, with zero-shot gains of 2.28\,dB PSNR and 27.0\% lower LPIPS over the respective strongest baselines.
After one epoch on clean data, it reaches 25.423\,dB on mixed clean/random targets, exceeding BWM~\cite{bwmteam2026bwm} by 5.20\,dB.
Clean+random+failure training improves PSNR by 0.41\,dB and reduces LPIPS by 8.1\% over DreamTrue~\cite{li2026dreamtrue}.

\begin{table}[!tbp]
\centering
\caption{13-frame transfer on MotionPairBench-Sim. $^\dagger$/$^\ddagger$: RoboTwin fine-tuning on clean-only/clean+random+failure data.}
\label{tab:robotwin_13frames}
\papertablestyle
\makeatletter
\newcommand{\settingcell}[2]{\raisebox{\dimexpr-#1\ht\@arstrutbox-#1\dp\@arstrutbox+.5\ht\@arstrutbox-.5\dp\@arstrutbox-.5\height+.5\depth\relax}[0pt][0pt]{#2}}
\makeatother
\begin{tabular*}{\columnwidth}{@{\extracolsep{\fill}}llccc@{}}
\toprule
Setting & Method & PSNR$\uparrow$ & SSIM$\uparrow$ & LPIPS$\downarrow$ \\
\midrule
\settingcell{2.2}{Zero-shot}
 & A2World~\cite{huang2026a2world} & 17.925 & 0.8072 & 0.1561 \\
 & OSCAR~\cite{wu2026oscar} & \underline{21.147} & 0.8444 & \underline{0.1140} \\
 & Genie Sim Dream~\cite{agibot2026geniesimdream} & 18.961 & \underline{0.8598} & 0.1533 \\
 & DreamDojo-LAM~\cite{gao2026dreamdojo} & 19.871 & 0.8465 & 0.1402 \\
\cmidrule(l){2-5}
 & \textbf{MoBridge-13} & \textbf{23.428} & \textbf{0.8856} & \textbf{0.0832} \\
\midrule
\settingcell{.7}{Clean-only}
 & BWM~\cite{bwmteam2026bwm}$^\dagger$ & \underline{20.227} & \underline{0.8690} & \underline{0.1018} \\
\cmidrule(l){2-5}
 & \textbf{MoBridge-13}$^\dagger$ & \textbf{25.423} & \textbf{0.9079} & \textbf{0.0608} \\
\midrule
\settingcell{.7}{\shortstack[l]{Clean\\+random\\+failure}}
 & DreamTrue~\cite{li2026dreamtrue}$^\ddagger$ & \underline{26.104} & \underline{0.9152} & \underline{0.0445} \\
\cmidrule(l){2-5}
 & \textbf{MoBridge-13}$^\ddagger$ & \textbf{26.517} & \textbf{0.9221} & \textbf{0.0409} \\
\bottomrule
\end{tabular*}
\end{table}

\paragraph{Human2Robot~\cite{xie2025human2robot}.}
We test 61-frame transfer with MoBridge-61 on paired human/7-DoF xArm demonstrations, without xArm training or dataset fine-tuning.
Table~\ref{tab:human2robot_61frames} compares joint or native long-horizon generation using direction-averaged video scores; robot-to-human TCP metrics use trajectories recovered from target RGB.

MoBridge-61 leads all four averaged metrics, gaining 0.86\,dB PSNR and reducing FVD by 31.4\% over the strongest baseline for each metric, with the lowest FVD and LPIPS in both directions.

\begin{table}[!tbp]
\centering
\caption{61-frame Human2Robot transfer. Video quality averages both directions; TCP metrics concern robot-to-human transfer.}
\label{tab:human2robot_61frames}
\papertablestyle
\begin{tabular*}{\columnwidth}{@{\extracolsep{\fill}}l*{6}{c}@{}}
\toprule
 & \multicolumn{4}{c}{Video quality (both directions)} & \multicolumn{2}{c}{\shortstack{TCP\\robot$\to$human}} \\
\cmidrule(lr){2-5}\cmidrule(lr){6-7}
Method & FVD$\downarrow$ & PSNR$\uparrow$ & SSIM$\uparrow$ & LPIPS$\downarrow$ & ADE$\downarrow$ & Rot.$\downarrow$ \\
\midrule
AdaWorld~\cite{gao2025adaworld} & 1000.94 & 18.753 & 0.7592 & 0.6475 & 58.96 & 21.25 \\
DisMo~\cite{resslerantal2025dismo} & 189.28 & 23.412 & 0.8687 & 0.3511 & 30.56 & \underline{9.70} \\
FlexAM~\cite{sheng2026flexam} & \underline{140.74} & 25.423 & 0.8911 & \underline{0.2317} & \underline{27.87} & 11.22 \\
RynnWorld-Latent~\cite{zhao2026rynnworldlatent} & 166.00 & 24.725 & 0.8885 & 0.2491 & 41.48 & 18.39 \\
DreamDojo-LAM~\cite{gao2026dreamdojo} & 201.20 & \underline{25.453} & \underline{0.8918} & 0.2757 & 32.19 & 14.93 \\
\midrule
\textbf{MoBridge-61} & \textbf{96.61} & \textbf{26.315} & \textbf{0.9029} & \textbf{0.2020} & \textbf{26.02} & \textbf{9.39} \\
\bottomrule
\end{tabular*}
\end{table}

\begin{table}[!tbp]
\centering
\caption{Fixed-target independent control: TCP/camera following and cross-factor interference. C/B denote camera/body.}
\label{tab:independent_control}
\papertablestyle
\begin{tabular*}{\columnwidth}{@{\extracolsep{\fill}}l*{7}{c}@{}}
\toprule
& \multicolumn{2}{c}{TCP following} & \multicolumn{2}{c}{Camera$\downarrow$} & C$\to$B$\downarrow$ & \multicolumn{2}{c}{B$\to$C$\downarrow$} \\
\cmidrule(lr){2-3}\cmidrule(lr){4-5}\cmidrule(lr){6-6}\cmidrule(lr){7-8}
Method & ADE$\downarrow$ & Rot.$\downarrow$ & Rot. & Trans. & Drift & Rot. & Trans. \\
\midrule
FlexAM~\cite{sheng2026flexam} & \underline{27.93} & \underline{8.49} & \underline{2.19} & \underline{0.6120} & \underline{30.92} & \underline{1.95} & \underline{0.6234} \\
\midrule
\textbf{MoBridge-13} & \textbf{18.95} & \textbf{4.85} & \textbf{2.08} & \textbf{0.3557} & \textbf{21.64} & \textbf{0.53} & \textbf{0.2519} \\
\bottomrule
\end{tabular*}
\end{table}

\subsection{Independent Motion and Camera Control}
\label{sec:independent_control}
Fixed-target exchanges test composability beyond motion-subset fidelity.
We test fixed-target body--camera composition against FlexAM~\cite{sheng2026flexam}, which supports independent camera editing.
Sections~\ref{app:independent_control} and~\ref{app:guide_response} discuss baselines without separate camera inputs and RynnWorld-Latent~\cite{zhao2026rynnworldlatent}, whose camera response was negligible in our tests.
For 24 targets (12 human, 12 robot), two body-motion and two camera sources form $2\times2$ grids of 13-frame outputs (96 videos per method), fixing target initialization, text, sampling settings, and noise seed.
Following errors compare generated motion with selected camera and target-retargeted body-motion references.
Single-control swaps measure camera-compensated TCP drift under camera changes and camera drift under body-motion changes.
We average outputs or edges within targets, then weight targets equally. Table~\ref{tab:independent_control} reports human-target TCP and camera scores for both types.

MoBridge-13 improves TCP and camera following over FlexAM~\cite{sheng2026flexam}, while reducing interference in both directions.
Following and interference are assessed jointly, since low drift can also arise from ignoring a control; coverage and camera-response details are in Secs.~\ref{app:guide_coverage},~\ref{app:guide_response} (Fig.~\ref{fig:independent_egovid_008}).

\begin{table}[!tbp]
\centering
\caption{Generation consistency, averaged over photometric and geometric perturbations.}
\label{tab:appearance_robustness}
\papertablestyle
\begin{tabular*}{\columnwidth}{@{\extracolsep{\fill}}l*{4}{c}@{}}
\toprule
Method & CLIP$\uparrow$ & SSIM$\uparrow$ & L1$\downarrow$ & LPIPS$\downarrow$ \\
\midrule
AdaWorld~\cite{gao2025adaworld} & 0.9827 & 0.9397 & 0.01373 & 0.0404 \\
DisMo~\cite{resslerantal2025dismo} & 0.9875 & 0.9137 & 0.01846 & 0.0383 \\
FlexAM~\cite{sheng2026flexam} & 0.9862 & 0.9136 & 0.01736 & 0.0363 \\
RynnWorld-Latent~\cite{zhao2026rynnworldlatent} & 0.9825 & 0.9040 & 0.02031 & 0.0443 \\
DreamDojo-LAM~\cite{gao2026dreamdojo} & \underline{0.9918} & \underline{0.9419} & \underline{0.01222} & \underline{0.0210} \\
\midrule
\textbf{MoBridge-13} & \textbf{0.9928} & \textbf{0.9510} & \textbf{0.00982} & \textbf{0.0167} \\
\bottomrule
\end{tabular*}
\end{table}

\subsection{Appearance Robustness}
Following DisMo~\cite{resslerantal2025dismo}, we evaluate all video-driven methods on 25 cases, comparing outputs under perturbed and original source videos and equally averaging photometric and geometric categories (Table~\ref{tab:appearance_robustness}).
Geometric perturbations can also change motion cues and visibility.

MoBridge-13 leads all four consistency metrics, reducing LPIPS by 20.5\% relative to DreamDojo-LAM~\cite{gao2026dreamdojo}.
Together with MotionPairBench transfer, these output-level results support robustness to source variation with preserved motion control.
Cycle transfer (Sec.~\ref{app:guide_cycle}, Tab.~\ref{tab:cycle_transfer}) assesses cross-scene and cross-embodiment motion recovery.

\begin{table}[!tbp]
\centering
\caption{Ablations with the 1.3B backbone.}
\label{tab:ablation_video}
\papertablestyle
\begin{tabular*}{\columnwidth}{@{\extracolsep{\fill}}l*{6}{c}@{}}
\toprule
& \multicolumn{3}{c}{Self-recon.} & \multicolumn{3}{c}{Transfer} \\
\cmidrule(lr){2-4}\cmidrule(lr){5-7}
Variant & PSNR$\uparrow$ & SSIM$\uparrow$ & LPIPS$\downarrow$ & PSNR$\uparrow$ & SSIM$\uparrow$ & LPIPS$\downarrow$ \\
\midrule
Regression & \textbf{29.071} & \textbf{0.8957} & \textbf{0.0397} & 25.978 & 0.8403 & 0.0633 \\
AdaLN & 27.637 & 0.8743 & 0.0460 & 25.831 & 0.8447 & 0.0627 \\
No dual-mask & 28.483 & 0.8888 & 0.0430 & \underline{26.134} & \underline{0.8511} & \underline{0.0622} \\
No cross & 28.711 & 0.8921 & 0.0418 & 26.127 & 0.8501 & 0.0624 \\
Joint & 28.687 & \underline{0.8922} & 0.0424 & 25.402 & 0.8225 & 0.0695 \\
Joint+Cam & 28.534 & 0.8903 & 0.0432 & 25.438 & 0.8354 & 0.0703 \\
\midrule
\textbf{Full} & \underline{28.742} & 0.8917 & \underline{0.0411} & \textbf{26.393} & \textbf{0.8543} & \textbf{0.0600} \\
\bottomrule
\end{tabular*}
\end{table}

\subsection{Ablation Study}
\label{sec:ablations}

All variants share Wan2.1-T2V-1.3B~\cite{wan2025wan} initialization, full fine-tuning, a clean first-frame prefix, data, TCP action space, and 5,000 updates (Table~\ref{tab:ablation_video}).

\paragraph{Variants.}
\textbf{Full} uses all proposed components.
\textbf{Regression} replaces action/camera flow matching with clean-trajectory regression in the same prediction Transformers.
\textbf{AdaLN} replaces MoT and the latent expert with time-aligned latent modulation of separate video and action experts.
\textbf{No dual-mask} removes VFM feature masking; \textbf{No cross} removes cross-pair action supervision.
\textbf{Joint} shares one latent sequence and relaxes body--camera isolation, using source-only conditioning or camera-source positional slot replacement (\textbf{Joint+Cam}).
Video flow matching is unchanged; Sec.~\ref{app:ablation_settings} details capacity and guidance.

\paragraph{Reconstruction versus transfer.}
Regression yields the strongest self-reconstruction (29.071 vs.\ 28.742\,dB), whereas Full leads transfer with 0.41\,dB higher PSNR and 5.2\% lower LPIPS.
These gains support action/camera flow matching for transfer generalization.
Conditional motion modeling provides supervision across noise levels, beyond direct regression to a demonstration's clean trajectory under a single target condition.

\paragraph{Roles of the components.}
AdaLN reduces transfer PSNR by 0.56\,dB, supporting MoT-based target conditioning.
Removing dual-mask or cross-pair supervision costs 0.26/0.27\,dB; cross-pair supervision has little effect on self-reconstruction.
Both Joint settings retain competitive self-reconstruction but lose about 1\,dB in transfer, including source-only Joint. This supports factor separation with Restricted Information Flow.

\par\penalty0
\begin{samepage}
\section{Conclusion}
\label{sec:conclusion}
We presented MoBridge, an end-to-end latent-action world model for cross-scene and cross-embodiment motion transfer.
Dual-mask encoding and Restricted Information Flow separate body-motion and camera pathways, while a target-conditioned latent expert contextualizes motion for generation.
Action/camera flow matching and TCP-consistent cross-pair supervision shape transferable motion representations alongside video generation.
Experiments demonstrate motion fidelity, independent control, and generalization to unseen embodiments, with a shared latent interface supporting video-driven and action-driven world modeling.
Future work will apply this latent interface to policy models and explore real-time interactive world modeling.
\par\end{samepage}

\clearpage
{\small
\bibliographystyle{ieeenat_fullname}
\bibliography{main,supplementary_mask_refs}
}

\clearpage
\appendix
\addtocontents{toc}{\protect\setcounter{tocdepth}{2}}
\setcounter{figure}{0}
\setcounter{table}{0}
\renewcommand{\thefigure}{S\arabic{figure}}
\renewcommand{\thetable}{S\arabic{table}}
\renewcommand{\theHfigure}{S\arabic{figure}}
\renewcommand{\theHtable}{S\arabic{table}}
\maketitlesupplementary
\setcounter{dbltopnumber}{5}
\renewcommand{\dbltopfraction}{.96}
\renewcommand{\dblfloatpagefraction}{0.55}
\section{Model Architecture and Training Details}
\label{app:representation}
We describe how MoBridge separates body-motion and camera cues and retargets end-effector motion across embodiments. We then explain how we train MoBridge-13 and adapt it for longer clips or action-conditioned generation.

\subsection{Model design}
\label{app:implementation}

\begin{figure}[!ht]
 \centering
 \includegraphics[width=\columnwidth]{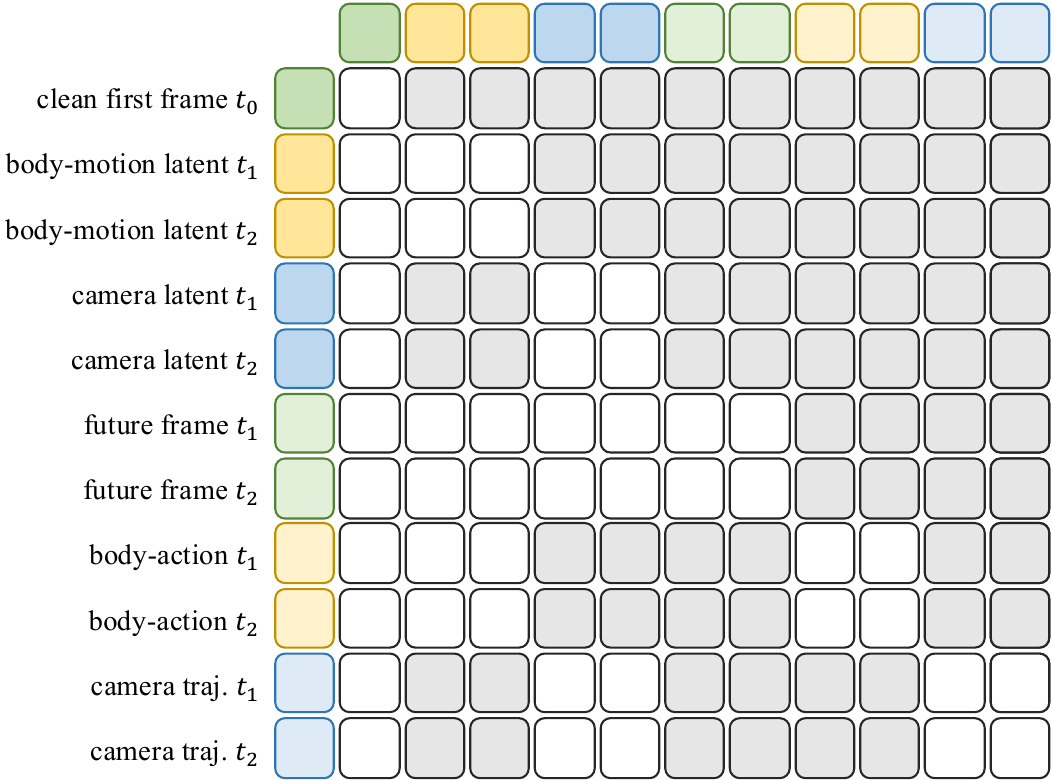}
 \caption{\textbf{Restricted Information Flow.} Rows are queries; columns are keys and values. White cells allow attention; gray cells block it. Yellow, blue, and green denote the body, camera, and video streams.}
 \label{fig:visibility}
\end{figure}

\paragraph{Restricted Information Flow.}
Figure~\ref{fig:visibility} shows how the streams share the clean target first frame while keeping their motion cues separate. The first frame reads only itself, and each latent group reads only its own group and that frame. Body-action and camera-trajectory tokens each read their own sequence, the corresponding latent group, and the first frame. Noisy video tokens can read the first frame and the noisy video sequence; only future-video tokens also read both latent groups.

\paragraph{Shared tool center point (TCP) frame.}\label{app:tcp_coordinates}
For robots, we define the TCP as the midpoint of the two finger pads. We project the annotated end-effector (EEF) origin onto the RGB image using the camera intrinsics and extrinsics. The datasets do not specify the offset from the EEF origin to the TCP. We therefore use the gripper geometry at the observed jaw opening to map the native EEF frame to the common TCP frame. AgiBot, RealSource, and Galaxea R1 Lite each have their own calibration, shared across all episodes of that embodiment without per-scene fitting.

\begin{figure*}[t]
 \centering
 \includegraphics[width=\textwidth]{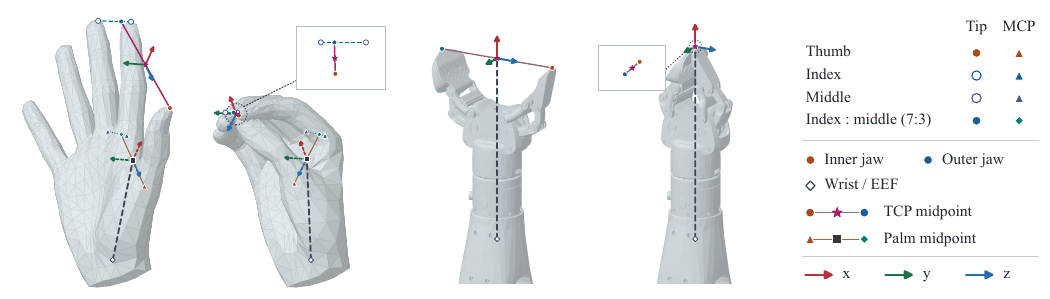}
 \caption{\textbf{A shared TCP frame for the human hand and the robot gripper.} Solid axes mark the TCP at the midpoint of the two grasp contacts. Dashed axes on the hand show the same orientation at the palm midpoint, where it is constructed from the knuckles and wrist.}
 \label{fig:shared_tcp_frame}
\end{figure*}

For human hands, we define the TCP as the center of a virtual gripper. Following Qwen-RobotManip~\cite{yuan2026qwenrobotmanip}, we place its origin halfway between the thumb tip and the 7:3 weighted mean of the index and middle fingertips; their separation gives the aperture. To keep the orientation stable when the fingertips meet, we use the metacarpophalangeal (MCP) joints, following HumanEgo~\cite{wang2026humanego}. Let \(H\) be the midpoint between the thumb MCP and the same 7:3 blend of the index and middle MCPs. For the right hand in Fig.~\ref{fig:shared_tcp_frame}, the closing axis \(z\) points from \(H\) toward the thumb MCP; for the left hand, it points in the opposite direction. The unit normal \(y\) to the plane through \(H\), the thumb MCP, and the wrist is given by the direction of \(z\times(H-W)\), where \(W\) is the wrist. The approach axis is then \(x=y\times z\). For robot grippers, \(z\) runs across the jaws, \(x\) points forward along the gripper, and \(y=z\times x\). In both cases, motion is relative to the initial TCP pose and expressed in the fixed axes of the first camera frame.

\paragraph{Cross-pair retargeting.}\phantomsection\label{app:cross}
In all four directions, the target inherits the source TCP translation and rotation relative to the first frame. We apply these changes to the target's initial TCP pose along the axes of its first camera frame. Retargeting adapts the robot gripper aperture or the human hand articulation. For a human target, we express the articulated hand's keypoints in its local TCP frame before placing them at the prescribed TCP pose.

\noindent\emph{Robot to robot.} Our relative-travel mapping transfers the fraction of the source gripper's remaining opening or closing travel to the target gripper. Each gripper's travel is measured from its own initial aperture to its limit in that direction.

\noindent\emph{Human to robot.} We measure the aperture of the source hand's virtual gripper between its two fingertip contacts. The same relative-travel mapping converts changes in this aperture into opening or closing of the target gripper.

\noindent\emph{Robot to human.} We map the source jaw travel to the target virtual gripper's opening. Many finger poses realize that opening, so we fit a smooth trajectory in the target hand's 30-dimensional principal component space, holding its shape fixed and penalizing motion of uninvolved fingers. We reject fits with aperture error above 2\,mm or closing-direction error above \(30^\circ\), then rigidly place the fitted hands along the prescribed TCP trajectory.

{\clubpenalty=10000\noindent\emph{Human to human.} We transfer the relative rotations of all 15 finger joints onto the target's initial pose, then project into its 30-component pose space. We reject projections with a joint-rotation error above \(5^\circ\), a wrist-relative joint-position error above 5\,mm, or a discontinuity in the rotation coordinates. At each frame we compute the TCP of the projected hand and rigidly align it to the prescribed TCP pose. This changes the wrist placement while leaving all 30 pose coefficients unchanged.\par}

\paragraph{Dual-mask strategy.}
We apply the two masks only during training; at inference, both branches receive unmasked features. We segment AgiBot robot arms and EgoDex hands with SAM3~\cite{carion2026sam3supp}. For RealSource and Galaxea R1 Lite, we render the arm meshes from their Unified Robot Description Format (URDF) models using measured joint angles. For the EgoVid subset of Ego4D, we render MANO~\cite{romero2017mano} hand meshes estimated by HaWoR~\cite{zhang2025hawor}.

\begin{figure}[t]
 \centering
 \includegraphics[width=\columnwidth]{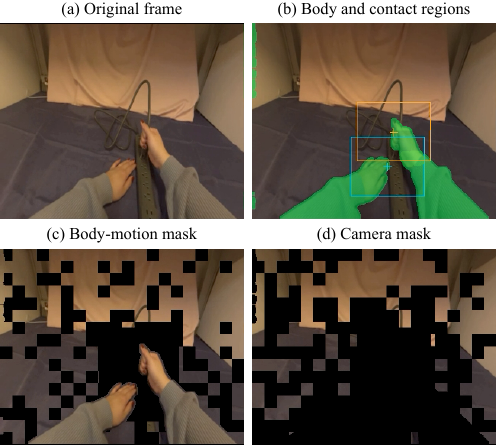}
 \caption{\textbf{Dual masking on EgoDex.} Green marks the segmented body; the boxes mark contact regions centered on the projected tool-center point (TCP). The body-motion branch retains the hands, while the camera branch hides them.}
 \label{fig:dual_mask_example}
\end{figure}

We encode the original RGB clip once. Around each projected TCP estimate we center a rectangle spanning 30\% of the frame width and 30\% of its height. Both branches mask background features inside these contact regions and independently mask additional background blocks elsewhere. The body-motion branch preserves the hand or arm even inside the rectangles; the camera branch removes it (Fig.~\ref{fig:dual_mask_example}).

\subsection{Model training}
\label{app:training}

\paragraph{MoBridge-13.}
The latent and action experts each have a hidden width of 512 and about 1.01B parameters. We initialize the latent backbone from Wan2.1-I2V-14B~\cite{wan2025wan}, linearly interpolating pretrained weight tensors along dimensions that differ in size. We train the action expert from scratch. The encoder and decoder independently apply color jitter with probability 0.8, varying brightness, contrast, and saturation by up to 20\% consistently across frames. During self-reconstruction we drop both latent groups together with probability 0.1; cross-pair supervision retains the body-motion latents. Video, action, and camera flow matching use a 1,000-step noise schedule with shift 5.

\paragraph{MoBridge-61.}\label{app:long_horizon}
Starting from MoBridge-13, we train on 61-frame clips. Each source clip is encoded in five 13-frame windows that share boundary frames, yielding 60 body-motion tokens and 60 camera tokens. The video expert generates all 61 frames jointly. It reads motion latents from the corresponding window, while video self-attention and same-group latent self-attention span the full clip.

\paragraph{MoBridge-13-AC.}\label{app:mobridge_ac}
We freeze MoBridge-13 and train a latent predictor initialized from Wan2.1-T2V-1.3B~\cite{wan2025wan}. Given the target's first frame and initial state, the predictor learns to recover the video encoder's body-motion and camera latents from their respective trajectories. At inference these predicted latents drive the same video generator in place of latents encoded from a source clip.

\section{Datasets and Evaluation Protocols}
\label{app:eval_protocol}
We first describe the inputs, metrics, and controls used in evaluation. We then explain how each benchmark pairs a source motion with a target video for comparison.

\subsection{Evaluation Protocols}
\label{app:evaluation_protocols}

\paragraph{Target conditioning at inference.}
Dual-mask training (Fig.~\ref{fig:dual_mask_example}) teaches the encoder to distinguish motion of the hand or gripper from viewpoint changes visible in the surrounding scene. At inference, it extracts body-motion and camera latents from unmasked source features. The target supplies its clean first frame and, when available, its initial proprioceptive state. Of the 102 state entries, 20 describe the two tool center points (TCPs): per side, a 3D position and a 6D rotation in the initial camera frame, plus one aperture. The remaining 82 are specific to human hands: 30 local pose coefficients, 10 shape coefficients, and one fit-validity flag per hand. Robot targets use only the first 20 entries. We normalize the state, zero unused or invalid entries, and project it to one token. Image-only targets omit this token.

The target embodiment selects a separate learned embedding. The two human datasets share one entry; each training robot has its own. At zero-shot inference on ALOHA AgileX, the frozen Galaxea R1 Lite embedding serves as a placeholder for the target embodiment. The model receives ALOHA's own first image, without proprioception; no ALOHA-specific embedding is fitted. Because Human2Robot~\cite{xie2025human2robot} lacks a calibrated initial target state, we use only the target's first RGB frame and omit both the proprioceptive and embodiment tokens.

By default, MoBridge uses an empty text prompt and sets both the body-motion and camera classifier-free guidance (CFG) scales to 1. 

\paragraph{Latent action evaluation.}\phantomsection\label{app:guide_probe}
For Table~\ref{tab:larybench}, we follow the official LARYBench~\cite{nie2026lary} evaluation pipeline. For action regression, the benchmark provides two endpoint images per sample. Following DreamX~\cite{kim2026dreamx}, we use the sample metadata to recover the original video between those endpoints and sample 13 frames from that interval, retaining the original action labels.

\subsubsection{Motion and video metrics}
\label{app:eval_metrics}
\paragraph{Hand TCP motion (HaWoR and DA3).}\phantomsection\label{app:tcp_motion}
Depth Anything 3 (DA3)~\cite{lin2025depthanything3} estimates intrinsics and poses from each RGB clip without camera annotations. Its \texttt{DA3NESTED-GIANT-LARGE} checkpoint returns translations in meters using a learned depth prior. For hand tracking, all methods share the original target video's estimated intrinsics: a centered principal point and a single focal length, the temporal median of \(\sqrt{f_x f_y}\) for horizontal and vertical focal lengths in original image pixels.

HaWoR~\cite{zhang2025hawor} independently estimates hand joints in meters in the current camera frame. We transform them into the first camera frame using the estimated rotation and translation directly, without fitting scale or pose to the reference. For TCP position \(p_t\) and orientation \(R_t\) in this frame, average and final displacement error (ADE/FDE) compare predicted and reference displacements \(p_t-p_0\) in millimeters. ADE averages Euclidean distances; FDE uses the final frame. TCP Rot. measures geodesic error in \(R_tR_0^\top\) in degrees. The same hand must be valid at frame~0 and the scored frame. MotionPairBench uses target action annotations for GT control and retargeted source actions for transfer.

\paragraph{Hand articulation (WiLoR).}
Following JointControlVideo~\cite{zhang2026jointcontrol}, we estimate hand joints and meshes with WiLoR~\cite{potamias2025wilor}. In Table~\ref{tab:video_comparison}, the reference is the matching hand in the paired target video; the hand ablations in Table~\ref{tab:ablation_motion_fidelity} instead use the retargeted source hand geometry. For each future frame and hand, a similarity transform aligns the 21 predicted joints to the reference. We apply the same transform to the 778 mesh vertices. PA-MPJPE and PA-MPVPE are the resulting mean joint and vertex distances in millimeters. Unlike TCP motion, these errors require only a valid hand in the scored frame, so a hand missed at frame~0 can still contribute. We average valid hand-frame errors within each clip, then weight clips with a defined score equally.

\paragraph{Robot gripper motion (EWMBench).}
For AgiBot, the EWMBench~\cite{hu2025ewmbench} detector tracks each gripper's 2D bounding-box center in the generated and paired target videos. Gripper ADE is the mean distance in pixels between corresponding centers on the \(320\times256\) image grid. We score a gripper in a future frame only when it is detected in the reference and by every compared method (confidence threshold 0.5), then average over grippers within each clip and weight clips equally.

\paragraph{Camera motion (DA3).}
Following UCM~\cite{xu2026ucm}, RotErr measures the mean angular error between first-frame-relative rotations. TransErr compares camera paths up to scale: with the reference fixed, we fit one nonnegative scalar to the predicted translations over the clip by least squares and divide the mean position error by the root-mean-square reference displacement. This scale is used only for TransErr; it never enters TCP compensation. We omit TransErr when the root-mean-square reference displacement is at most 1\,mm; RotErr remains defined. For video quality, framewise scores weight clips equally; FID and FVD use pooled features within each subset.

\paragraph{Motion transfer coverage (Table~\ref{tab:video_comparison}).}
A hand-frame is one hand in one future frame. Of the reference-eligible hand-frames (4,016 for PA, 4,092 for TCP), the fractions scored for PA and TCP, respectively, were 48.7\% and 47.3\% for AdaWorld~\cite{gao2025adaworld}, 97.1\% and 87.7\% for DisMo~\cite{resslerantal2025dismo}, 98.0\% and 87.5\% for FlexAM~\cite{sheng2026flexam}, 96.4\% and 87.6\% for RynnWorld-Latent~\cite{zhao2026rynnworldlatent}, 97.1\% and 88.4\% for DreamDojo-LAM~\cite{gao2026dreamdojo}, and 98.3\% and 87.2\% for MoBridge-13. Gripper ADE used 1,581 of the 2,015 AgiBot reference detections (78.5\%) shared by all six methods, spanning 84 of 90 clips.

\paragraph{Independent control coverage (Table~\ref{tab:independent_control}).}\phantomsection\label{app:guide_coverage}
All 48 human-target clips contributed to TCP following. FlexAM~\cite{sheng2026flexam} and MoBridge-13 scored 1,040/1,128 (92.2\%) and 1,057/1,128 (93.7\%) eligible hand-frames, respectively. For hand drift under a camera swap, both generated clips must yield a valid TCP estimate for the same hand and frame. Across all 24 human-target swaps, the corresponding counts were 500/564 (88.7\%) and 526/564 (93.3\%). Both methods had complete coverage for camera rotation and translation: 1,152/1,152 frames for camera following (96 clips) and 576/576 paired frames for camera drift (48 body swaps).

\subsubsection{Benchmark-specific scoring}
\label{app:benchmark_scoring}
\paragraph{MotionPairBench baseline inputs and inference.}
We compare MoBridge, trained on 400 hours of public manipulation video, with released checkpoints evaluated through their native control interfaces. This comparison measures transfer by each complete system; the matched ablations in Sec.~\ref{app:ablation_settings} test individual design choices within MoBridge.

Each clip contains 13 observations sampled as described in Sec.~\ref{app:eval_materials}. Video-driven methods take the source RGB sequence and the target's first image. Action-driven methods instead receive the target's annotated motion for GT control or the source motion retargeted to the target's initial pose for transfer. We use the target's initial joints, hand shape, or calibration as needed to express these actions in each model's native interface. External models do not receive MoBridge's state token or embodiment embedding. No method receives future target RGB. Tables~\ref{tab:baseline_inference} and~\ref{tab:baseline_training} list the inference settings and training data for each released baseline. When a method requires a longer window, we map the controls to its time grid and select the outputs at the 13 benchmark timestamps. Framewise image scores use the 12 future frames at \(320\times256\).

\begin{table*}[t]
\centering
\caption{MotionPairBench inference settings. All methods receive the target's first image; the control column lists additional inputs. Parameter counts refer to the named component or checkpoint. Frames and pixel dimensions describe generation; CFG follows each release's own convention.}
\label{tab:baseline_inference}
\footnotesize\setlength{\tabcolsep}{3pt}\renewcommand{\arraystretch}{1.08}
\begin{tabular*}{\textwidth}{@{\extracolsep{\fill}}lp{.215\textwidth}p{.285\textwidth}rrr@{}}
\toprule
Method & Released weights & Native control & Frames & Pixels (\(W{\times}H\)) & Steps / CFG \\
\midrule
\multicolumn{6}{@{}l}{\emph{Video-driven}} \\
AdaWorld~\cite{gao2025adaworld} & SVD U-Net (1.53B) + LAM & Adjacent source frames; six context slots & \(1+12\) & \(256\times256\) & \(5/1.1\) \\
DisMo~\cite{resslerantal2025dismo} & CogVideoX-5B-I2V, large adapter & Source motion embedding; 13 observations mapped to 25 frames & 25 & \(720\times480\) & \(50/1\) \\
FlexAM~\cite{sheng2026flexam} & Wan2.2-Fun-5B-FLEXAM & Source point tracks, depth, and visibility & 13 & \(640\times512\) & \(50/6\) \\
RynnWorld-Latent~\cite{zhao2026rynnworldlatent} & Cosmos3-Edge (3.37B) + RynnLAM & Source frame pairs \((0,4)\), \((4,8)\), and \((8,12)\) & 13 & \(736\times544\) & \(35/1.5\) \\
DreamDojo-LAM~\cite{gao2026dreamdojo} & 14B pretrain & Twelve latent actions from adjacent source frames & 13 & \(640\times480\) & \(35/0\) \\
\midrule
\multicolumn{6}{@{}l}{\emph{Action-driven, AgiBot target}} \\
A2World~\cite{huang2026a2world} & Cosmos-Predict2-2B, pretrained & Local end-effector increments and gripper openings & 21 & \(320\times256\) & \(35/0\) \\
DreamDojo-AC~\cite{gao2026dreamdojo} & 14B AgiBot post-train, EMA 50k & Joint, gripper, and chassis actions; initial robot state & 13 & \(640\times480\) & \(35/0\) \\
DreamTrue~\cite{li2026dreamtrue} & Wan2.1-VACE-14B, dual LoRA & Rendered robot RGB/depth and camera rays & 13 & \(320\times256\) & \(50/1\) \\
OSCAR~\cite{wu2026oscar} & Cosmos-Predict2.5-2B & Projected bimanual skeleton and gripper states & 81 & \(640\times480\) & \(35/6\) \\
Genie Sim Dream~\cite{agibot2026geniesimdream} & Cosmos3 Omni, G1 (15.17B checkpoint) & Arm actions, fixed head action; both initial wrist views & 17 & \(640\times592\) & \(10/1\) \\
\midrule
\multicolumn{6}{@{}l}{\emph{Action-driven, human target}} \\
JointControlVideo~\cite{zhang2026jointcontrol} & Wan2.1-I2V-14B-480P + hand controller & 21 camera-space joints per hand and target intrinsics & 13 & \(832\times480\) & \(30/5\) \\
Hand2World~\cite{wang2026hand2world} & Wan2.2-Fun-5B-Control, bidirectional v0.9 & Rendered hand meshes and camera rays & 13 & \(640\times512\) & \(50/1\) \\
Mask2IV~\cite{li2026mask2iv} & HOI4D stage 2 (1.44B U-Net) & First-frame masks; projected joints move the hand masks & 16 & \(512\times320\) & \(50/1\) \\
\bottomrule
\end{tabular*}
\par\smallskip
\begin{minipage}{\textwidth}\footnotesize
Runs use seed 42. For autoregressive generation, \(1+12\) denotes one initial frame and twelve predictions; the step count is per prediction. The multiview generator decodes a composite image; only its \(640\times400\) head view is scored. The two models driven by robot renders or skeletons use the fixed prompt \emph{A continuous video.} The remaining models use no positive text prompt.
\end{minipage}
\end{table*}

\begin{table*}[t]
\centering
\caption{Training footage for MoBridge and the released MotionPairBench baselines. Estimates (\(\sim\)) use reported frame, clip, or trajectory counts. NR denotes an undisclosed duration. Hours refer to the indicated training stages.}
\label{tab:baseline_training}
\footnotesize\setlength{\tabcolsep}{4pt}\renewcommand{\arraystretch}{1.09}
\begin{tabular*}{\textwidth}{@{\extracolsep{\fill}}lp{.666\textwidth}r@{}}
\toprule
Method & Training sources (hours per source, where known) & Footage (h) \\
\midrule
\multicolumn{3}{@{}l}{\emph{Video-driven}} \\
AdaWorld~\cite{gao2025adaworld} & Open X-Embodiment (1,574), Ego4D (3,056), Something-Something v2 (65), Gym Retro (9,259), Procgen (1,333), and MiraData (2,963). All estimates convert the reported frame counts (1.971B total) at 30\,fps. & \(\sim\!18{,}250\) \\
DisMo~\cite{resslerantal2025dismo} & Motion encoder: Kinetics-710 (1.8k), Something-Something v2 (121), Moments in Time (833), OpenVid-1M (2.1k). & \(\sim\!4{,}900\) \\
FlexAM~\cite{sheng2026flexam} & OpenVid-1M: 22,931 clips at 7.24\,s on average (\(\sim\!46\) h); \href{https://openaccess.thecvf.com/content/CVPR2025/html/Wang_Koala-36M_A_Large-scale_Video_Dataset_Improving_Consistency_between_Fine-grained_Conditions_CVPR_2025_paper.html}{Koala-36M}: 49,686 at 13.75\,s (\(\sim\!190\) h). Both means are for the parent corpus. & \(\sim\!236\) \\
RynnWorld-Latent~\cite{zhao2026rynnworldlatent} &
Real robot: DROID (518.55), RoboMIND (200.21), RoboMIND 2.0 (569.26), Galaxea (320.49), RoVid-X (317.93), AgiBot-Beta (310.89), AgiBotWorld2026 (295.00), MolmoAct2 (308.62), Table30 (270.44), Table30v2 (290.92), RoboCOIN (262.95), BridgeV2 (135.25), RDT-1B (27.69), Open X-Embodiment (17.30).
Simulation: RoboCasa (478.90), BEHAVIOR-1K (324.53), InternData-A1 (322.39).
Human: HowTo100M (311.77), EgoVid (299.00), EgoVerse (291.57), EgoDex (265.11), Something-Something v2 (29.71), EPIC-KITCHENS (21.51). & 6,189.99 \\
DreamDojo-LAM~\cite{gao2026dreamdojo} & Generator pretraining: DreamDojo-HV (43,827), EgoDex (829), and in-lab human video (55). The separate latent-action encoder also uses in-house robot video (hours NR). & 44,711 (pretrain) \\
\midrule
\multicolumn{3}{@{}l}{\emph{Action-driven, AgiBot target}} \\
A2World~\cite{huang2026a2world} & AgiBot (\(\sim\!2.5\)--3.0k), DROID (350), Open X-Embodiment (\(\sim\!40\)), InternData-A1 (\(\sim\!7.4\)k), InternData-M1-AgileX (\(\sim\!370\)), RoboCOIN (\(\sim\!1.8\)k), and Galaxea (\(\sim\!385\)); 2.16M trajectories. & \(\sim\!13{,}000\) \\
DreamDojo-AC~\cite{gao2026dreamdojo} & Same human-video pretraining as the LAM row, followed by in-house AgiBot demonstrations for generator post-training (hours NR). & 44,711 + NR \\
DreamTrue~\cite{li2026dreamtrue} & Stage I: AgiBotWorld-Beta (1,225.60), DROID (239.73), RoboMIND 2.0 (194.98), and RoboTwin 2.0 (572). Stage II: counterfactual post-training (9.86), reusing recorded conditions. & 2,232 (stage I) \\
OSCAR~\cite{wu2026oscar} & RH20T (\(\sim\!14\)), InternData-A1 (\(\sim\!26\)), DROID (\(\sim\!101\)), AgiBot-Beta (\(\sim\!195\)), AIROA-MoMa (\(\sim\!14\)), EgoDex (\(\sim\!192\)), and EPIC-KITCHENS (\(\sim\!8\)); 180,657 retained trajectories. & \(\sim\!550\) \\
Genie Sim Dream~\cite{agibot2026geniesimdream} & \href{https://arxiv.org/html/2601.02078v4}{Genie Sim 3.0} reports \(>10{,}000\) h of simulated demonstrations across G1 and G2. The share used for the released G1 checkpoint is unspecified. & NR (G1) \\
\midrule
\multicolumn{3}{@{}l}{\emph{Action-driven, human target}} \\
JointControlVideo~\cite{zhang2026jointcontrol} & Ego4D: about 1M hand-interaction clips, each spanning \href{https://huggingface.co/datasets/EgoHandWM/ego4d-hand-mano}{121 frames} at 30\,fps. Summed clip-hours may include overlapping footage. & \(\sim\!1{,}120\) \\
Hand2World~\cite{wang2026hand2world} & ARCTIC only for the released \href{https://github.com/NTUYWANG103/Hand2World}{v0.9 bidirectional checkpoint}. The official egocentric training split contains 187,050 frames at 30\,fps across 267 sequences. & \(\sim\!1.73\) \\
Mask2IV~\cite{li2026mask2iv} & Both stages start from \href{https://www.ecva.net/papers/eccv_2024/papers_ECCV/papers/06298-supp.pdf}{DynamiCrafter-512}, trained on \href{https://github.com/m-bain/webvid}{WebVid-10M}. Both then use the same \href{https://github.com/Reagan1311/Mask2IV/blob/2a31560fe62dd1eb7a149d7cc5467f779c5e3e78/data_csv/train_hoi4d.csv}{11,851 HOI4D clips}; overlapping intervals are counted once. & \shortstack[r]{WebVid: \(\sim\!52{,}000\)\\HOI4D: \(\sim\!6.24\)} \\
\midrule
MoBridge & AgiBot World, RealSource, and Galaxea R1 Lite (100 each); Ego4D and EgoDex (50 each). & 400 \\
\bottomrule
\end{tabular*}
\par\smallskip
\begin{minipage}{\textwidth}\footnotesize
For A2World and OSCAR, we multiply the retained trajectory count for each source by its mean trajectory duration, counting simultaneous views once. Where A2World does not report a subset mean, we use a related split (Open X: WidowX; M1-AgileX: M1-Franka). AgiBot segment means of 9.0--10.7\,s give totals of 12.9--13.3k h for A2World and 520--550 h for OSCAR.
\par\smallskip
The WebVid figure is the size of the source corpus, not an exact count of hours sampled by the checkpoint. Its underlying \href{https://arxiv.org/abs/2310.19512}{VideoCrafter1} backbone also used LAION-COCO images and 10M high-resolution videos of undisclosed duration; these are not added to the hour totals.
\end{minipage}
\end{table*}

\paragraph{Concurrent latent-action models.}
The recent DreamX~\cite{kim2026dreamx} preprint reports video-driven transfer across human and robot embodiments, but its inference code and trained weights were not publicly available at the time of evaluation. CLAW~\cite{ayalew2026claw} demonstrates source-video action transfer in simulated environments and likewise had no public code or weights. LAC-WM~\cite{huang2026lacwm} provides training code, but evaluates adaptation to new robots by fine-tuning on the target embodiment and ranking explicit action candidates for planning. That protocol differs from our transfer setting, where a source demonstration drives a new target video without target-specific training.

\paragraph{Training data scale.}
MoBridge uses 400 hours of manipulation video, the third-smallest corpus among the methods with reported or estimable footage in Table~\ref{tab:baseline_training}. Only Hand2World~\cite{wang2026hand2world} (1.73\,h) and FlexAM~\cite{sheng2026flexam} (about 236\,h) use less under this accounting. For Mask2IV~\cite{li2026mask2iv}, the 6.24\,h of HOI4D are fine-tuning data: its starting checkpoint was already trained on WebVid-10M. The ranking compares the video corpora listed in the table, not lifetime pretraining across all backbone models.

\paragraph{MotionPairBench action tracking.}
On MotionPairBench, switching from GT actions to retargeted actions changed TCP tracking success only slightly: from 88.3\% to 88.6\% for JointControlVideo~\cite{zhang2026jointcontrol}, 83.4\% to 84.5\% for Hand2World~\cite{wang2026hand2world}, and 86.7\% to 86.8\% for MoBridge-13-AC. Mask2IV~\cite{li2026mask2iv} reached 84.9\% in both settings.

\paragraph{MotionPairBench-Sim.}
MoBridge-13 and DreamDojo-LAM~\cite{gao2026dreamdojo} take source video; the other models take retargeted actions. Genie Sim Dream~\cite{agibot2026geniesimdream} uses the G1 interface and both initial wrist views as well as the head view. BWM~\cite{bwmteam2026bwm}, used only in simulation, takes absolute bimanual end-effector poses and gripper states. Its clean-trained release (Wan2.2-TI2V-5B, step 12k) runs at \(896\times672\) with 50 steps and CFG~1. For Table~\ref{tab:robotwin_13frames} we compare the first 13 consecutive frames at 30\,fps, without retiming; the external baselines are scored on the 13-frame prefix of their 33-frame outputs. After resizing to $320\times240$, we average PSNR, SSIM, and AlexNet-LPIPS over frames 1--12, then over cases. MoBridge-13 uses ten steps and unit guidance. Section~\ref{app:sim61} gives the per-method windows for the 61-frame comparison.

\paragraph{Human2Robot.}
In both directions, the five video-driven baselines take 61 consecutive source observations and only the target's first image. FlexAM~\cite{sheng2026flexam} and RynnWorld-Latent~\cite{zhao2026rynnworldlatent} generate all 61 frames jointly. AdaWorld~\cite{gao2025adaworld} predicts 60 frames autoregressively; DreamDojo-LAM~\cite{gao2026dreamdojo} runs five overlapping 13-frame windows. DisMo~\cite{resslerantal2025dismo} generates 49 frames, then pads the remaining source segment to 25 frames and retains the 12 new outputs. Continuations use generated history and count the shared endpoint once.

Using empty text, we score the 60 future frames against the paired target video with PSNR, SSIM, and VGG-based LPIPS at the reference resolution ($426\times240$). FVD uses all 61 frames resized to $224\times224$ and pre-softmax features from an inflated 3D network trained on Kinetics-400. For robot-to-human transfer, we estimate the hand TCP in both the generated and paired target videos. TCP FDE is the distance between their camera-compensated first-to-last-frame displacements (Sec.~\ref{app:eval_metrics}). The source records the robot end-effector pose in base coordinates. Comparing it with a target-hand TCP requires both the offset from the end effector to the grasp center and the extrinsics from the robot base to the target camera at the first frame. The pairing convention supplies neither a verified calibration chain nor a metric grasp-center trajectory. TCP estimates were available on 10.2\% of reference-eligible hand-frames for AdaWorld~\cite{gao2025adaworld}, 97.8\% for DisMo~\cite{resslerantal2025dismo}, 99.2\% for FlexAM~\cite{sheng2026flexam}, 94.1\% for RynnWorld-Latent~\cite{zhao2026rynnworldlatent}, 98.3\% for DreamDojo-LAM~\cite{gao2026dreamdojo}, and 98.5\% for MoBridge-61.

\subsubsection{Controlled comparisons}
\label{app:independent_control}
\paragraph{Independent body-motion and camera control.}
For each target, we cross two body-motion sources with two camera sources. All four clips use the same target first frame, text, and noise seed (42). To measure interference over future frames 1--12, we change the camera source while holding body motion fixed and measure camera-compensated hand TCP drift. Conversely, we change the body-motion source while holding the camera fixed and measure camera drift. We average within each target before averaging across targets.

\paragraph{Baseline camera inputs.}
AdaWorld~\cite{gao2025adaworld}, DisMo~\cite{resslerantal2025dismo}, and DreamDojo-LAM~\cite{gao2026dreamdojo} have no separate camera-source input. FlexAM~\cite{sheng2026flexam} uses the source tracks in the main transfer comparison; for independent control we replace the camera trajectory before rasterizing those tracks. For RynnWorld-Latent~\cite{zhao2026rynnworldlatent}, a separate camera source replaces only the 32-dimensional camera component; the 576-dimensional body component stays fixed. We verified this substitution for all 48 fixed-motion swaps. For action-driven transfer, Hand2World~\cite{wang2026hand2world} and DreamTrue~\cite{li2026dreamtrue} use the assigned trajectory for both rendering and camera rays. Other projection-based interfaces encode viewpoint in the projected controls; the action-vector interfaces receive no separate camera trajectory.

\paragraph{Appearance perturbations.}
\label{app:additional_evaluations}
We follow the source-video perturbation test of DisMo~\cite{resslerantal2025dismo}, drawing photometric and geometric transforms from its reported augmentation ranges. We apply a single sampled transform throughout each source clip and compare the output with the unperturbed generation, keeping the target, sampling seed, and any separate camera input fixed.

\subsubsection{Ablation configurations}
\label{app:ablation_settings}
\paragraph{Capacity and target conditioning.}
The ablations in Tables~\ref{tab:ablation_video} and~\ref{tab:ablation_motion_fidelity} use Wan2.1-T2V-1.3B~\cite{wan2025wan}. In \emph{Full}, the video, action, and latent experts each have 30 layers, with widths of 1,536, 512, and 512. Body-action and camera-trajectory prediction share the action expert. A six-layer Q-Former (width 1,024) produces twelve 32-dimensional slots per factor. Clean target first-frame tokens prefix the video stream and are visible to the latent and action experts. Each expert cross-attends to the projected initial state and the embodiment embedding; every fourth video block also lets future frames attend to both latent groups.

\paragraph{What changes across variants.}
\emph{Regression} keeps all three experts and replaces only action and camera flow matching with direct clean-trajectory prediction. \emph{No dual-mask} removes feature masking; \emph{No cross} removes cross-pair action supervision. \emph{AdaLN} removes the latent expert. It keeps the same video and action experts, gives the action expert its own projection of the clean first frame, and retains the state and embodiment inputs. Time-aligned slots modulate the two experts at each layer: each trajectory token uses its corresponding slot, while each future video token uses the body and camera slots for its temporal patch. The clean prefix is unmodulated.

\emph{Joint} retains the two masked inputs and the $12+12$ slot positions but removes Restricted Information Flow: queries can read both inputs and each other, and both trajectory streams can attend to all slots and to each other. \emph{Joint+Cam} uses the same weights as Joint. AdaLN has 4.350B parameters (1.925B trainable); all other settings have 4.639B (2.214B trainable). Totals include the shared frozen visual encoders and video codec, but exclude the unused decoder of the feature-side VAE and the offline text encoder.

\paragraph{Training and inference.}
We evaluate all six trained variants after 5,000 updates, at global batch 512 throughout. Self-reconstruction takes all 24 slots from the target clip. In transfer, Full and its factorized variants take the body slots from the motion source and the camera slots from the designated camera input. Joint takes all 24 from the motion source; Joint+Cam takes the last 12 from the same camera input as Full. All videos use 50 Euler steps (shift 5, seed 42), unmasked encoder inputs, and empty text. Text, body-motion, and camera guidance scales are 1.

\subsection{Benchmark Construction and References}
\label{app:benchmark_construction}
MotionPairBench and Human2Robot use recorded target videos as references; MotionPairBench-Sim instead replays the transferred motion in the target scene.

\subsubsection{MotionPairBench}
\label{app:eval_materials}
\paragraph{Temporal sampling.}
Robot manipulations typically unfold more slowly than human demonstrations. We keep human clips at their native 30\,fps and sample robots at one quarter of that rate (7.5\,fps): every fourth frame for AgiBot and RealSource, and every second frame for the 15\,fps Galaxea recordings. The 13 samples thus span 0.40\,s for hands and 1.60\,s for robots from first to last frame. We match displacements and rotations at the same sampled frame indices: a hand and a gripper can follow the same motion profile at different physical speeds.

\paragraph{Selection.}
Each pair draws its source and target clips from different held-out episodes. To avoid matching nearly identical scenes within a dataset, we pair clips from different subtasks in AgiBot, RealSource, Galaxea R1 Lite, and EgoDex. For Ego4D, we require distinct original recordings. Table~\ref{tab:motionpair_dataset_counts} gives their source-to-target breakdown.

\begin{table}[!ht]
 \centering
 \caption{\textbf{Scored MotionPairBench cases by transfer direction.} Rows give the source dataset and columns the target.}
 \label{tab:motionpair_dataset_counts}
 {\small\setlength{\tabcolsep}{2.3pt}
 \begin{tabular}{@{}lrrrrr@{}}
 \toprule
 Source & AgiBot & RealSource & Galaxea & EgoDex & Ego4D \\
 \midrule
 AgiBot     & 20 & 20 & 20 & 34 & 26 \\
 RealSource & 20 & 20 & 20 & 20 & 20 \\
 Galaxea    & 20 & 20 & 20 & 20 & 20 \\
 EgoDex     & 34 & 20 & 20 & 20 & 20 \\
 Ego4D      & 26 & 20 & 20 & 20 & 20 \\
 \bottomrule
 \end{tabular}}
\end{table}

\begin{table*}[tp]
\noindent\begin{minipage}[t]{\columnwidth}\vspace{0pt}
\centering
\caption{\textbf{MotionPairBench paired-reference agreement.} Each row measures the motion used for pairing; both camera rows describe the same 80 cases.}
\label{tab:motionpair_pair_agreement}
\small
\begin{tabular*}{\columnwidth}{@{\extracolsep{\fill}}lrrr@{}}
\toprule
Paired motion & Cases & Mean & Max. \\
\midrule
TCP translation (mm) & 160 & 3.64 & 9.10 \\
TCP rotation ($^\circ$) & 158 & 4.22 & 9.71 \\
Opening/closing (relative travel) & 142 & 0.0251 & 0.0782 \\
Camera translation (mm) & 80 & 3.63 & 9.45 \\
Camera rotation ($^\circ$) & 80 & 1.20 & 9.71 \\
\bottomrule
\end{tabular*}
\end{minipage}%
\hfill\begin{minipage}[t]{\columnwidth}\vspace{0pt}
\centering
\caption{\textbf{Human2Robot paired-reference agreement.} Mean and worst single-frame discrepancies over 60 future frames. Each human--robot pair counts once.}
\label{tab:human2robot_pair_agreement}
\small
\begin{tabular*}{\columnwidth}{@{\extracolsep{\fill}}lrrr@{}}
\toprule
Paired motion & Pairs & Mean & Max. \\
\midrule
Translation (mm) & 160 & 3.99 & 9.95 \\
Rotation ($^\circ$) & 44 & 4.42 & 9.63 \\
Opening/closing (binary change) & 114 & 0 & 0 \\
\bottomrule
\end{tabular*}
\end{minipage}
\end{table*}

\paragraph{Significance and matching.}
We first check motion within each clip, relative to its first frame. A body-translation clip must show at least 3\,cm of peak TCP displacement in one hand or gripper; a rotation clip must reach at least $20^\circ$. For opening or closing, the same hand or gripper must exceed 0.15 in normalized aperture change and reach 0.30 in relative travel (Sec.~\ref{app:cross}).

For the \emph{camera-motion} category, both clips must have a salient camera trajectory: peak translation of at least 3\,cm (4\,cm on the Ego4D subset) or peak rotation of at least $20^\circ$. We compare both trajectories relative to their respective first poses over the 12 future frames. The root-mean-square translation discrepancy must be at most 5\,mm and the maximum at most 10\,mm; the mean angular discrepancy must be at most $5^\circ$ and the maximum at most $10^\circ$. All four bounds must hold, without time warping or fitted spatial alignment.

Across categories, we compare left and right TCP trajectories separately, using the same translation and rotation bounds. Mean and peak absolute differences in relative opening travel must not exceed 0.04 and 0.08. All pairs satisfy the camera matching bounds above. Robot body-motion clips additionally require near-static cameras: mean and peak displacement at most 4 and 8\,mm, and mean and peak rotation at most $0.5^\circ$ and $1^\circ$.

\paragraph{Agreement between paired videos.}
We measure discrepancies between the two recorded trajectories before generation (Table~\ref{tab:motionpair_pair_agreement}). For body motion, we compare the same side only when it exhibits the selected motion in both clips, so a stationary hand cannot dilute the error. We first average over the 12 future frames and active sides within a case, then weight directed cases equally. The maximum is the largest single-frame discrepancy across cases. Paired translations differ by 3.64\,mm on average, compared with the 30\,mm minimum peak displacement required for selection.

\subsubsection{MotionPairBench-Sim}
\label{app:robotwin_test90}
MotionPairBench-Sim contains 90 simulated ALOHA AgileX transfers in RoboTwin 2.0~\cite{chen2026robotwin2}. Replaying the retargeted source motion in the target scene produces a paired 13-frame video reference, both within and across tasks. The zero-shot MoBridge-13 uses the Galaxea interface; clean adaptation uses an embodiment-specific interface. Excluding the 115 clean test episodes leaves 2,335 clean training and 50 validation episodes. The mixed setting adds randomized episodes disjoint from testing and 200 hours of separately collected failures.

\subsubsection{Human2Robot}
\label{app:human2robot}
We apply the motion salience and trajectory matching principles of MotionPairBench to the paired human and robot recordings in Human2Robot~\cite{xie2025human2robot}. We select a 61-frame window from each stream of the same episode, with starts at most 1.5\,s apart. Both windows must exhibit the selected motion. Over the 60 future frames, first-frame-relative displacement must agree within 5\,mm root-mean-square and 10\,mm maximum; rotation must agree within $5^\circ$ on average and $10^\circ$ at worst. Binary opening and closing events must also agree. We retain 318 non-overlapping pairs across 16 tasks and evaluate each in both directions.

Table~\ref{tab:human2robot_pair_agreement} compares the recorded motions before generation. Translation compares first-frame-relative hand-origin and robot end-effector displacements using a fixed axis mapping; their mean discrepancy is 3.99\,mm. Rotation compares the human-derived action in robot coordinates with the measured end-effector rotation. For opening and closing, the binary state transitions match frame for frame; this measures event timing rather than physical aperture. The dataset has no calibrated camera trajectories for a camera-motion category.

\renewcommand{\textfraction}{.05}
\setlength{\dblfloatsep}{8pt plus 2pt minus 2pt}
\setlength{\dbltextfloatsep}{9pt plus 2pt minus 2pt}
\let\defaultpaperstyle\papertablestyle
\renewcommand{\papertablestyle}{\defaultpaperstyle\renewcommand{\arraystretch}{1.0}}
\setlength{\floatsep}{8pt plus 2pt minus 2pt}
\setlength{\textfloatsep}{10pt plus 2pt minus 2pt}
\setlength{\intextsep}{9pt plus 2pt minus 2pt}
\raggedbottom
\section{Additional Experiments}
\label{app:extra_experiments}
We test long-horizon and round-trip transfer, examine which components preserve hand and camera motion, and compare inference cost at a fixed output size. Qualitative comparisons show how the motions appear across scenes and embodiments. Table~\ref{tab:rgbci_generalization} gives paired intervals for the 61-frame simulation and round-trip experiments.

\subsection{61-frame transfer on MotionPairBench-Sim}
\label{app:sim61}
We extend Table~\ref{tab:robotwin_13frames} to 61 frames under the same three training settings. DreamTrue~\cite{li2026dreamtrue} and OSCAR~\cite{wu2026oscar} hold the final action to fill their 101- and 81-frame windows and retain the first 61 outputs. Shorter windows roll forward from generated history: three 21-frame calls for A2World~\cite{huang2026a2world}, two 33-frame calls for Genie Sim Dream~\cite{agibot2026geniesimdream}, and five 13-frame calls for DreamDojo-LAM~\cite{gao2026dreamdojo}. BWM~\cite{bwmteam2026bwm} uses two 57-frame calls, each with nine history frames and 48 predictions. We discard excess predictions and count overlapping frames once.

MoBridge-61 leads on all three metrics in each setting (Table~\ref{tab:sim61}), with its largest PSNR gain after clean-only fine-tuning (4.29\,dB over BWM~\cite{bwmteam2026bwm}). With clean, randomized, and failure episodes, MoBridge achieves higher mean PSNR and SSIM and lower mean LPIPS than DreamTrue~\cite{li2026dreamtrue} at both 13 and 61 frames. The paired intervals support the PSNR gain at both horizons (0.41 and 0.46\,dB, respectively) and the LPIPS reduction at 61 frames (0.0190; Table~\ref{tab:rgbci_generalization}).

\begin{table}[!htbp]
\centering
\caption{61-frame transfer on MotionPairBench-Sim. $^\dagger$/$^\ddagger$: RoboTwin fine-tuning on clean-only/clean+random+failure data.}
\label{tab:sim61}
\papertablestyle
\makeatletter
\newcommand{\settingcell}[2]{\raisebox{\dimexpr-#1\ht\@arstrutbox-#1\dp\@arstrutbox+.5\ht\@arstrutbox-.5\dp\@arstrutbox-.5\height+.5\depth\relax}[0pt][0pt]{#2}}
\makeatother
\begin{tabular*}{\columnwidth}{@{\extracolsep{\fill}}llccc@{}}
\toprule
Setting & Method & PSNR$\uparrow$ & SSIM$\uparrow$ & LPIPS$\downarrow$ \\
\midrule
\settingcell{2.2}{Zero-shot}
 & A2World~\cite{huang2026a2world} & 12.0792 & 0.4701 & 0.6536 \\
 & OSCAR~\cite{wu2026oscar} & \underline{16.3166} & \underline{0.7542} & \underline{0.2322} \\
 & Genie Sim Dream~\cite{agibot2026geniesimdream} & 13.3884 & 0.7506 & 0.3204 \\
 & DreamDojo-LAM~\cite{gao2026dreamdojo} & 13.6804 & 0.6789 & 0.3469 \\
\cmidrule(l){2-5}
 & \textbf{MoBridge-61} & \textbf{16.9275} & \textbf{0.7793} & \textbf{0.2130} \\
\midrule
\settingcell{.7}{Clean-only}
 & BWM~\cite{bwmteam2026bwm}$^\dagger$ & \underline{14.2791} & \underline{0.7638} & \underline{0.2255} \\
\cmidrule(l){2-5}
 & \textbf{MoBridge-61}$^\dagger$ & \textbf{18.5669} & \textbf{0.8172} & \textbf{0.1615} \\
\midrule
\settingcell{.7}{\shortstack[l]{Clean\\+random\\+failure}}
 & DreamTrue~\cite{li2026dreamtrue}$^\ddagger$ & \underline{22.5990} & \underline{0.8675} & \underline{0.0885} \\
\cmidrule(l){2-5}
 & \textbf{MoBridge-61}$^\ddagger$ & \textbf{23.0616} & \textbf{0.8708} & \textbf{0.0695} \\
\bottomrule
\end{tabular*}
\end{table}

\subsection{Round-trip motion transfer}\label{app:guide_cycle}
\paragraph{Protocol.}
We first transfer motion from the source video to the target first frame. We then re-encode the generated clip and use it to animate the original source first frame, keeping the source timing on both legs. MoBridge-13 extracts fresh body-motion and camera latents from the lossless first-leg output. We compare the recovered frames 1--12 with the corresponding original source frames.

\paragraph{Results.}
Table~\ref{tab:cycle_transfer} tests what survives this round trip: errors from either transfer can appear in the recovered source video. MoBridge-13 gives the closest overall recovery, with the highest PSNR and SSIM and roughly half the LPIPS of the next best method (0.0440 vs.\ 0.0872). Here the motion must remain recognizable after it has been rendered in a different scene and encoded again.

\begin{table}[!ht]
\centering
\caption{Round-trip motion transfer.}
\label{tab:cycle_transfer}
\papertablestyle
\begin{tabular*}{\columnwidth}{@{\extracolsep{\fill}}l*{3}{c}@{}}
\toprule
Method & PSNR$\uparrow$ & SSIM$\uparrow$ & LPIPS$\downarrow$ \\
\midrule
AdaWorld~\cite{gao2025adaworld} & 23.044 & 0.7660 & 0.2745 \\
DisMo~\cite{resslerantal2025dismo} & \underline{26.934} & \underline{0.8662} & \underline{0.0872} \\
FlexAM~\cite{sheng2026flexam} & 26.721 & 0.8552 & 0.0999 \\
RynnWorld-Latent~\cite{zhao2026rynnworldlatent} & 26.239 & 0.8594 & 0.1020 \\
DreamDojo-LAM~\cite{gao2026dreamdojo} & 24.138 & 0.8098 & 0.1071 \\
\midrule
\textbf{MoBridge-13} & \textbf{27.839} & \textbf{0.8812} & \textbf{0.0440} \\
\bottomrule
\end{tabular*}
\end{table}

\subsection{Transfer ablations: video quality and motion fidelity}
\label{app:ablation_protocol}
We supplement the video scores in Table~\ref{tab:ablation_video} with hand and camera trajectory errors (Table~\ref{tab:ablation_motion_fidelity}; settings in Sec.~\ref{app:ablation_settings}, metrics in Sec.~\ref{app:eval_metrics}). Opening $\Delta$-MAE measures the mean absolute error in aperture change from the first frame. Distances and aperture errors are in millimeters, rotations in degrees, and camera TransErr is normalized.

Coverage is reported per setting, but hand errors use only observations valid for the same hand and frame in all seven settings. The two PA metrics share 4,468 hand-frames across 216 clips; TCP ADE, rotation, and aperture change share 4,191 across 217 clips. TCP FDE uses 333 hand endpoints at frame~12 across 209 clips. For each metric, we average within each retained clip, then weight clips equally.

\begin{table*}[!t]
\centering
\caption{MotionPairBench transfer ablations. Top: mean motion errors against the retargeted source hand and source camera. Hand coverage is over 5,040 eligible hand-frames; FDE uses the final frame. All 80 camera trajectories were recovered; two near-static references are excluded only from TransErr. Middle: paired motion-error differences against the strongest ablation per metric (lower favors Full). Bottom: paired video-quality differences for Table~\ref{tab:ablation_video}. All differences are Full minus comparator, with per-comparison 95\% intervals.}
\label{tab:ablation_motion_fidelity}
\papertablestyle
\begin{tabular*}{\textwidth}{@{\extracolsep{\fill}}lrrrrrrrrrrr@{}}
\toprule
 & \multicolumn{3}{c}{Hand articulation} & \multicolumn{5}{c}{Hand TCP motion} & \multicolumn{3}{c}{Camera motion} \\
\cmidrule(lr){2-4}\cmidrule(lr){5-9}\cmidrule(l){10-12}
Setting & PA-MPJPE & PA-MPVPE & Cov. & ADE & FDE & Rot. & Opening $\Delta$-MAE & Cov. & RotErr & TransErr & Pose cov. \\
\midrule
Full & \textbf{8.431} & \textbf{8.379} & 92.7 & \textbf{21.550} & \textbf{31.745} & \textbf{4.538} & \textbf{3.510} & 86.6 & \textbf{0.5708} & \underline{0.4595} & 100.0 \\
Regression & 8.507 & 8.453 & 92.5 & 22.443 & 32.073 & 4.933 & \underline{3.586} & 86.3 & 0.6532 & 0.4669 & 100.0 \\
AdaLN & 8.477 & 8.415 & 92.4 & \underline{21.831} & 32.067 & 4.912 & 3.728 & 86.3 & 0.7343 & 0.4769 & 100.0 \\
No dual-mask & 8.463 & 8.411 & 92.6 & 21.926 & \underline{32.058} & 4.964 & 3.765 & 86.2 & 0.6280 & \textbf{0.4589} & 100.0 \\
No cross & 8.517 & 8.456 & 92.6 & 26.001 & 37.207 & 6.144 & 4.792 & 85.9 & \underline{0.6184} & 0.4755 & 100.0 \\
Joint & \underline{8.434} & \underline{8.386} & 91.9 & 24.687 & 34.631 & \underline{4.908} & 3.766 & 86.3 & 0.6540 & 0.4764 & 100.0 \\
Joint+Cam & 9.075 & 8.968 & 92.0 & 37.627 & 57.221 & 9.890 & 6.324 & 85.4 & 0.6406 & 0.4807 & 100.0 \\
\bottomrule
\end{tabular*}
\par\smallskip
\begin{tabular*}{\textwidth}{@{\extracolsep{\fill}}llrr@{\hspace{2em}}llrr@{}}
\toprule
Metric & Comparator & Diff. & 95\% CI & Metric & Comparator & Diff. & 95\% CI \\
\midrule
PA-MPJPE (mm) & Joint & \(-0.003\) & \([-0.012,0.004]\) & TCP rotation (\(^\circ\)) & Joint & \(-0.370\) & \([-0.578,-0.209]\) \\
PA-MPVPE (mm) & Joint & \(-0.007\) & \([-0.013,-0.002]\) & Opening \(\Delta\)-MAE (mm) & Regression & \(-0.076\) & \([-0.49,0.31]\) \\
TCP ADE (mm) & AdaLN & \(-0.281\) & \([-0.469,-0.115]\) & Camera RotErr (\(^\circ\)) & No cross & \(-0.0476\) & \([-0.101,0.007]\) \\
TCP FDE (mm) & No dual-mask & \(-0.313\) & \([-6.23,4.64]\) & Camera TransErr & No dual-mask & \(+0.0006\) & \([-0.023,0.026]\) \\
\bottomrule
\end{tabular*}

\par\smallskip
\begin{tabular*}{\textwidth}{@{\extracolsep{\fill}}lccc@{}}
\toprule
Comparator & $\Delta$PSNR (dB) $\uparrow$ & $\Delta$SSIM $\uparrow$ & $\Delta$LPIPS $\downarrow$ \\
\midrule
Regression & $+0.414\;[0.287,0.547]$ & $+0.0140\;[0.0101,0.0182]$ & $-0.0033\;[-0.0048,-0.0020]$ \\
AdaLN & $+0.562\;[0.447,0.674]$ & $+0.0097\;[0.0071,0.0122]$ & $-0.0027\;[-0.0038,-0.0017]$ \\
No dual-mask & $+0.259\;[0.178,0.340]$ & $+0.0033\;[0.0017,0.0048]$ & $-0.0022\;[-0.0031,-0.0014]$ \\
No cross & $+0.265\;[0.174,0.356]$ & $+0.0043\;[0.0026,0.0060]$ & $-0.0025\;[-0.0033,-0.0016]$ \\
Joint & $+0.991\;[0.832,1.155]$ & $+0.0318\;[0.0266,0.0372]$ & $-0.0096\;[-0.0114,-0.0078]$ \\
Joint+Cam & $+0.954\;[0.798,1.119]$ & $+0.0190\;[0.0157,0.0224]$ & $-0.0104\;[-0.0121,-0.0087]$ \\
\bottomrule
\end{tabular*}
\end{table*}

For video quality, all seven settings score the same 539 transfer clips. We average paired differences over clips and bootstrap the 288 groups linked by a shared source or target recording (20,000 draws). Full improves PSNR, SSIM, and LPIPS over each ablation; all 18 intervals exclude zero. Although Regression has higher self-reconstruction PSNR in Table~\ref{tab:ablation_video}, Full gains 0.41\,dB on transfer. The largest PSNR gaps are against Joint and Joint+Cam (0.99 and 0.95\,dB), including when both latent groups come from the same source.

Full has the lowest mean aligned hand errors. Against Joint, the paired interval excludes zero for vertex error (PA-MPVPE) but includes zero for joint error (PA-MPJPE). Table~\ref{tab:motion_control_ci} compares clip-averaged errors on the common observations above, resampling clips that share a source or target recording together. Cross-pair supervision reduces average TCP displacement error by 4.45\,mm relative to No cross (95\% CI for Full minus No cross: $[-6.32,-2.79]$\,mm). It also reduces aperture-change error, although the interval for endpoint error includes zero. Relative to Joint+Cam, Full reduces both trajectory and endpoint errors, tracks hand rotation and aperture changes more accurately, and improves camera rotation. The paired comparison does not resolve a difference in normalized camera translation.

\begin{figure*}[t]
  \centering
  \includegraphics[width=.93\textwidth]{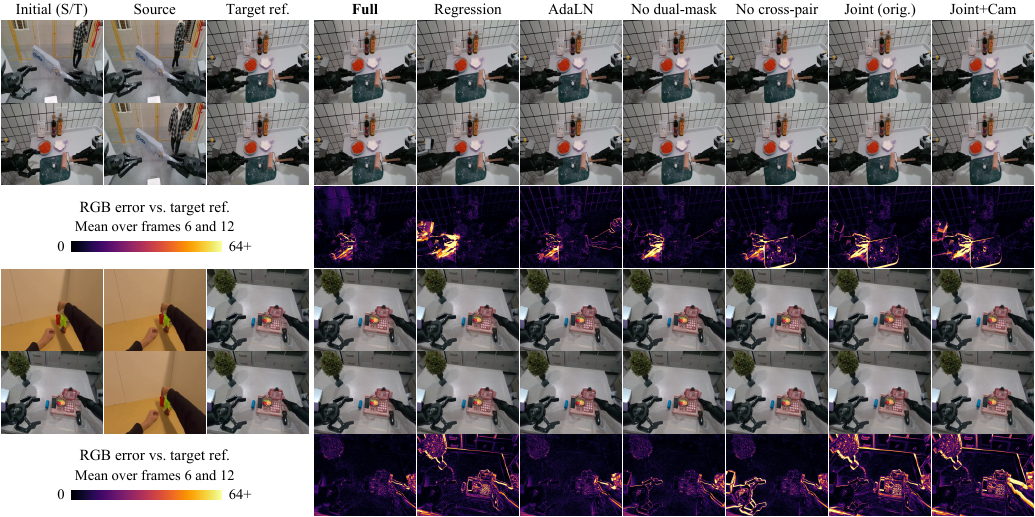}
  \caption{Transfer ablations: AgiBot to AgiBot (top) and EgoDex to AgiBot (bottom). All three AgiBot clips have stationary cameras. The first column shows source and target initial frames; the others show frames 6 and 12. Heatmaps show absolute RGB error against the paired target reference, averaged over channels and both frames (brighter is larger).}
  \label{fig:ablation_transfer_errors}
\end{figure*}

Figure~\ref{fig:ablation_transfer_errors} illustrates the transfer errors behind Table~\ref{tab:ablation_video}. In the first case, only the left gripper should close. Full closes it without appreciable wrist rotation; Regression adds a visible twist. With AdaLN the idle right arm jitters, while with No cross-pair or Joint even the cutting board shifts.

In the second case, the EgoDex source's right hand descends as its camera shakes slightly. Full transfers the descent to the right arm and keeps the viewpoint nearly fixed. Joint (orig.) reproduces the camera shake; Joint+Cam still shifts the background when its last 12 slots come from a repeated first frame. Regression also shows viewpoint drift with this static input. With No dual-mask or No cross-pair, the idle left arm jitters.

\subsection{Inference cost}
\label{app:inference_cost}
For profiling, each method generates 13 frames at \(320\times256\). Each video sampling call uses 50 steps, except for AdaWorld; AdaWorld~\cite{gao2025adaworld} makes one call per future frame and each call uses 5 steps. Methods run separately on one A800 (80\,GB), with batch size one, guidance 1 and no CPU offloading. Video-driven methods share source clips and target images; action-driven methods share cases within each target group and start from native controls. For Genie Sim Dream~\cite{agibot2026geniesimdream}, the output grid covers all three views together. BWM~\cite{bwmteam2026bwm} uses simulation inputs.

Timing starts with inputs in memory and ends with decoded RGB frames on the host. It includes online conditioning, sampling, and decoding, but excludes model loading, offline control preparation, and video-file I/O. We report mean latency over three clips after one warm-up.

\begin{table}[t]
\centering
\caption{Mean inference latency per 13-frame clip at a matched output size.}
\label{tab:inference_cost}
\papertablestyle
\begin{tabular*}{\columnwidth}{@{\extracolsep{\fill}}lrr@{}}
\toprule
Method & Steps & Time (s) \\
\midrule
\multicolumn{3}{@{}l}{\emph{Video-driven}} \\
AdaWorld & $12\times5$ & 21.13 \\
DisMo & 50 & 39.73 \\
FlexAM & 50 & 41.01 \\
RynnWorld-Latent & 50 & 14.82 \\
DreamDojo-LAM & 50 & 19.46 \\
MoBridge-13 & 50 & 18.87 \\
\midrule
\multicolumn{3}{@{}l}{\emph{Robot actions}} \\
A2World & 50 & 14.81 \\
DreamDojo-AC & 50 & 19.36 \\
DreamTrue & 50 & 16.72 \\
OSCAR & 50 & 7.74 \\
Genie Sim Dream & 50 & 4.80 \\
MoBridge-13-AC & $10+50$ & 19.17 \\
\midrule
\multicolumn{3}{@{}l}{\emph{Hand actions}} \\
JointControlVideo & 50 & 19.74 \\
Hand2World & 50 & 45.51 \\
Mask2IV & 50 & 16.81 \\
\midrule
\multicolumn{3}{@{}l}{\emph{Simulation actions}} \\
BWM & 50 & 2.20 \\
\bottomrule
\end{tabular*}

\end{table}

Among video-driven methods in Table~\ref{tab:inference_cost}, MoBridge-13 takes 18.87\,s per clip: faster than DisMo~\cite{resslerantal2025dismo}, FlexAM~\cite{sheng2026flexam} and DreamDojo-LAM~\cite{gao2026dreamdojo}, but slower than RynnWorld-Latent~\cite{zhao2026rynnworldlatent}. MoBridge-13-AC replaces source-video encoding with a 10-step latent predictor and uses the same video generator; on robot actions, the full pipeline takes 19.17\,s, which is faster than DreamDojo-AC~\cite{gao2026dreamdojo}.

\subsection{Additional qualitative results}
\label{app:qual_comparisons}
\begin{figure*}[t]
  \centering
  \includegraphics[width=.93\textwidth]{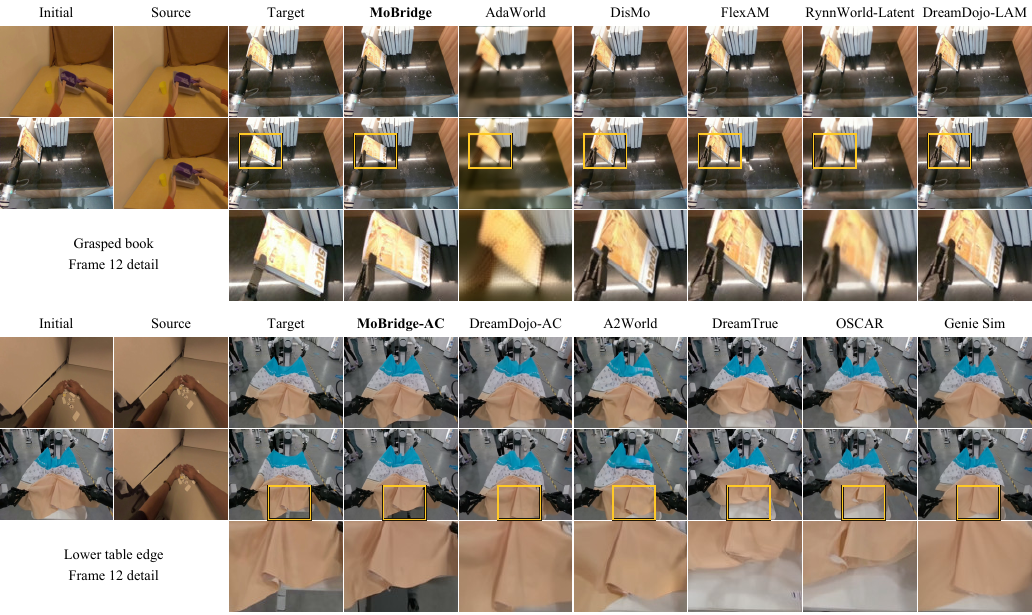}
  \caption{Additional MotionPairBench transfers: video-driven EgoDex to RealSource (top) and action-driven EgoDex to AgiBot (bottom). The first column shows the source and target initial frames; the others show frames 6 and 12. Boxes on frame 12 mark the grasped book (top) and the lower table edge (bottom). The third row of each case enlarges the same region in the target reference and all generated frames.}
  \label{fig:qual_motionpair_video_more}
\end{figure*}

\begin{figure*}[t]
  \centering
  \includegraphics[width=.93\textwidth]{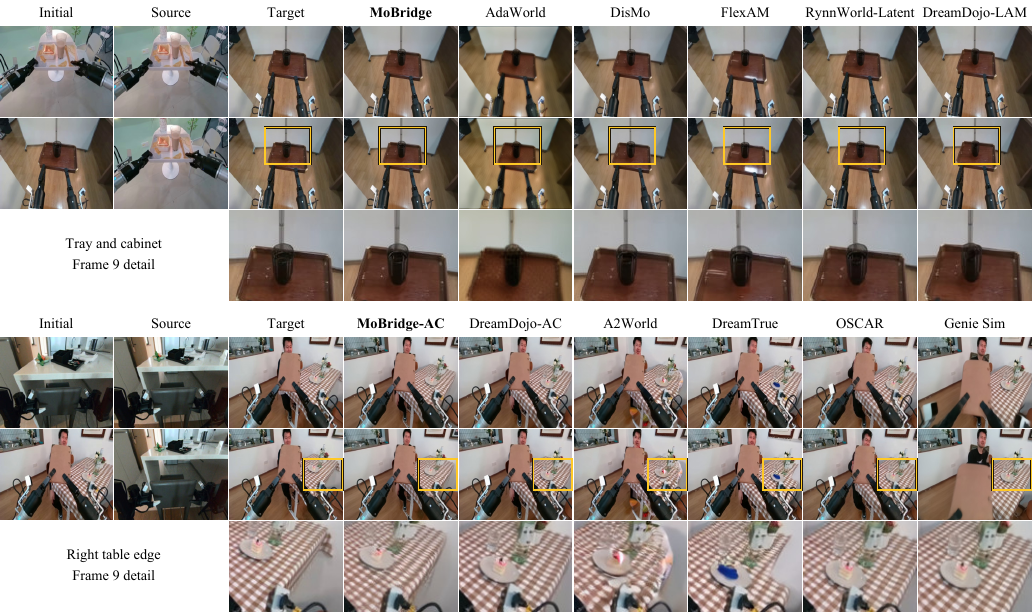}
  \caption{Camera-motion transfer with video-driven control on AgiBot (top) and action-driven control from Galaxea to AgiBot (bottom), shown at frames 6 and 9. Each third row enlarges the boxed region of frame 9 at identical coordinates across methods and the target reference. The tray rim against the distant cabinet (top) reveals shifts of the grasped tray relative to the background; the right table edge (bottom) provides a fixed scene landmark for comparing viewpoints.}
  \label{fig:qual_motionpair_camera}
\end{figure*}

\begin{figure*}[t]
  \centering
  \includegraphics[width=.93\textwidth]{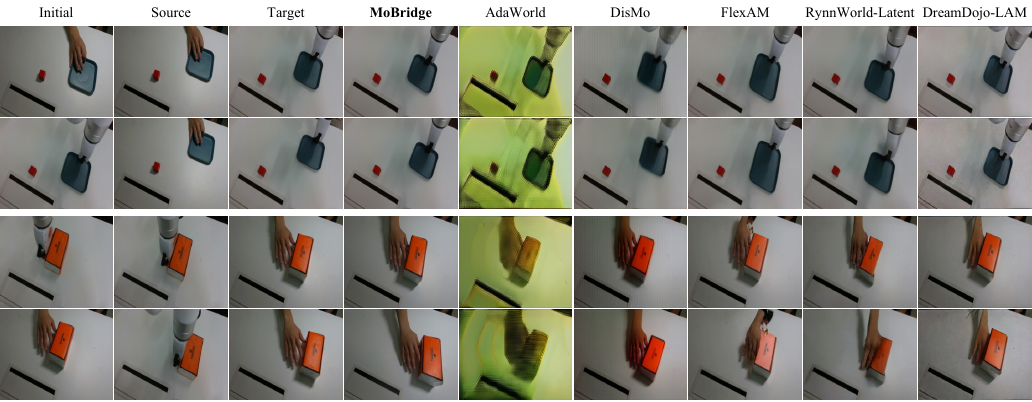}
  \caption{61-frame transfer on Human2Robot~\cite{xie2025human2robot}. Top: a human plate pull transferred to a robot (frames 34 and 60). Bottom: a robot box push transferred to a human (frames 29 and 60). The first column shows the source and target at frame 0.}
  \label{fig:qual_human2robot}
\end{figure*}

Figure~\ref{fig:qual_motionpair_video_more} compares two ways to transfer a human demonstration to a robot: video-driven transfer to RealSource and action-driven transfer to AgiBot. The paired target frames show how the hand movement should appear when executed by each gripper. Figure~\ref{fig:qual_motionpair_camera} shows camera-motion cases: the changing positions of the table edges and background objects make viewpoint changes visible independently of gripper motion. Figure~\ref{fig:qual_human2robot} shows both directions on the longer Human2Robot clips.

\begin{figure*}[p]
\centering
\includegraphics[width=\textwidth,height=.91\textheight,keepaspectratio]{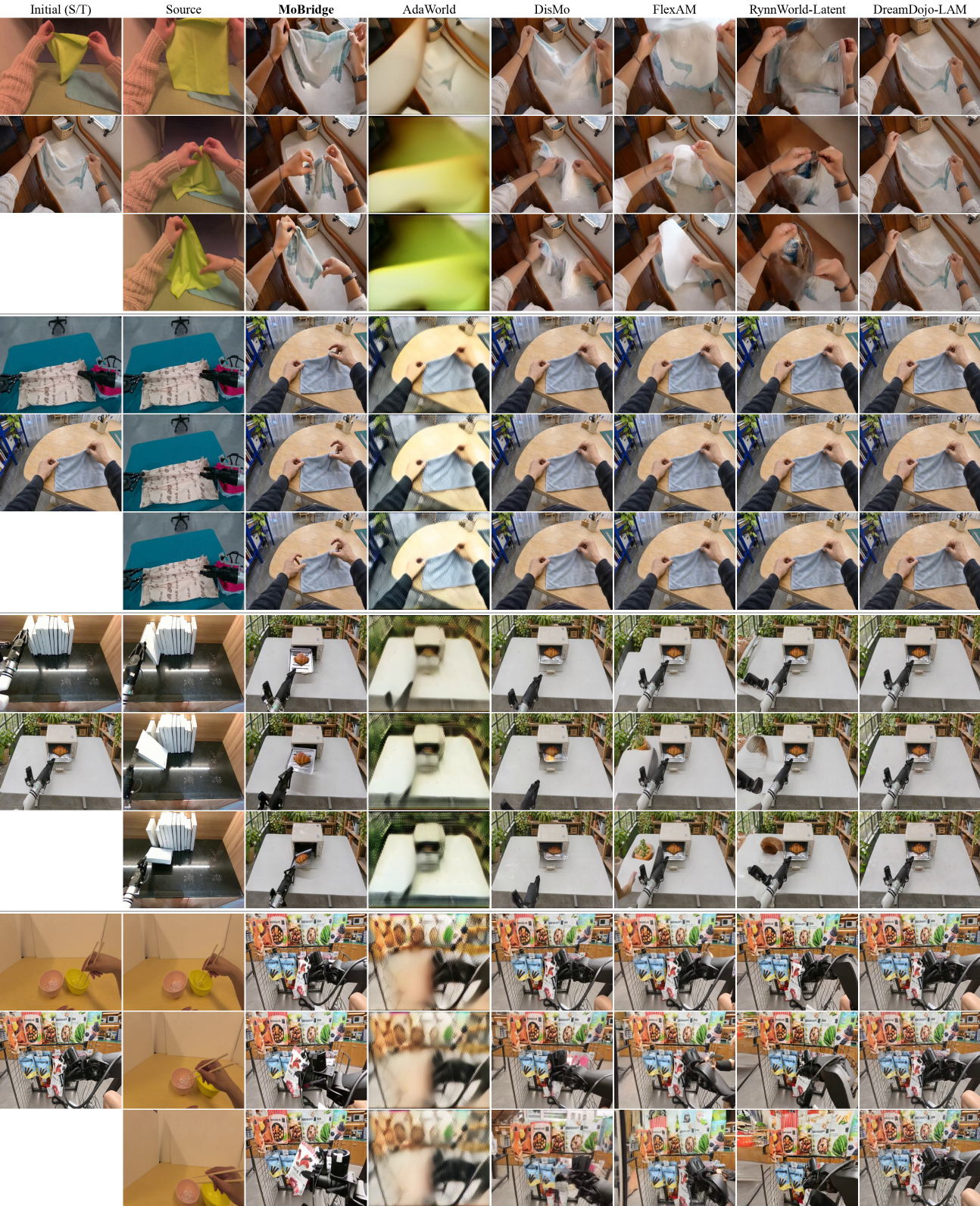}
\caption{\textbf{Video-driven transfer to in-the-wild targets.} From top to bottom: human to human, robot to human, robot to robot, and human to robot. The first column shows the source and target initial frames. At frames 20, 40, and 60, \emph{Source} shows the demonstration; \emph{MoBridge} and the baseline columns show generated target videos.}
\label{fig:itw_video}
\end{figure*}

\begin{figure*}[p]
\centering
\includegraphics[width=\textwidth,height=.91\textheight,keepaspectratio]{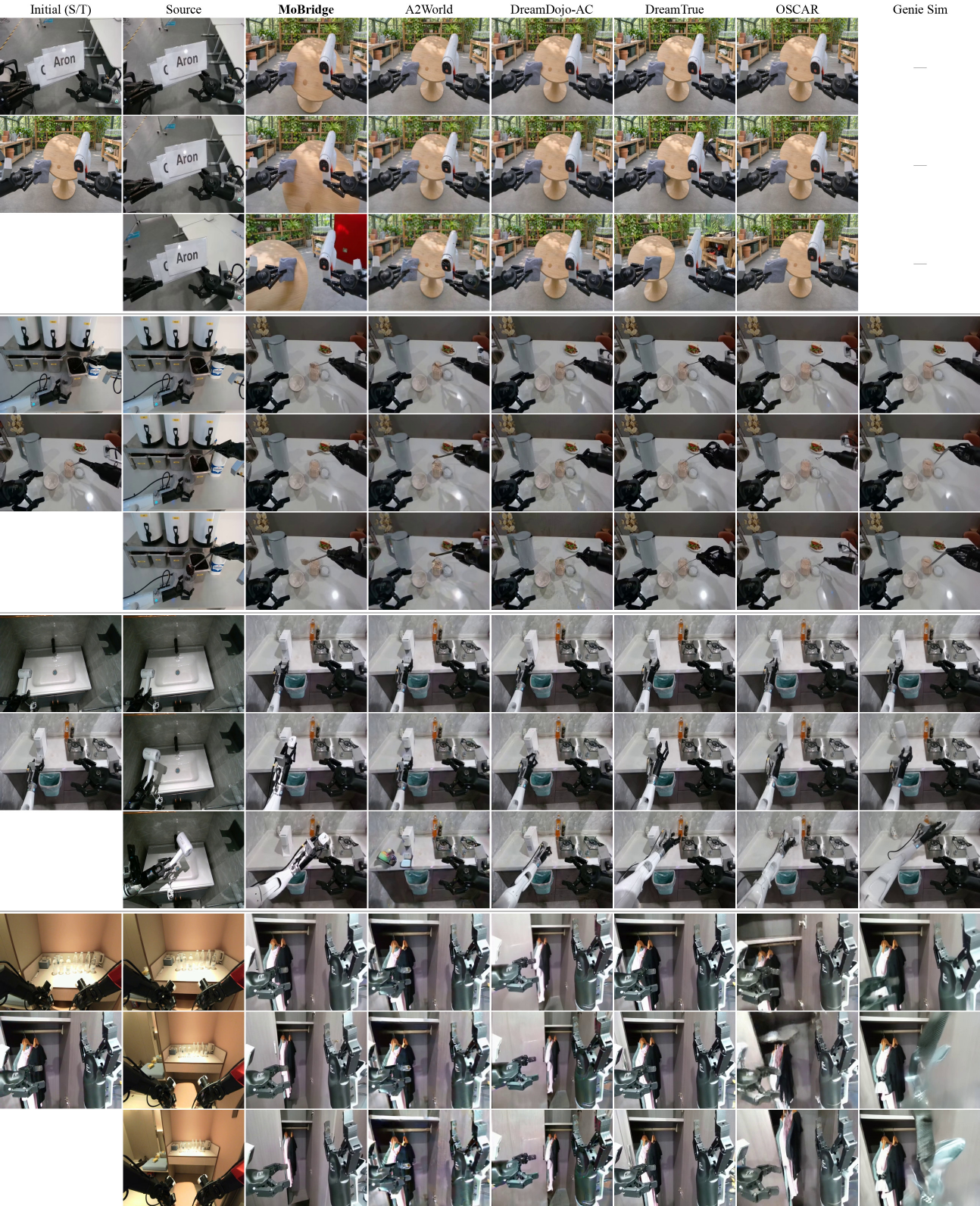}
\caption{\textbf{In-the-wild robot targets: comparison with action-driven baselines.} From top to bottom: camera motion, end-effector rotation, gripper opening or closing, and camera motion. \emph{Source} shows the demonstration; \emph{MoBridge} shows the generated target video. The baselines use source actions retargeted to the target robot arm. Genie Sim~\cite{agibot2026geniesimdream} requires three synchronized initial views: head, left wrist, and right wrist. The first target provides only the head view, so dashes mark all three frames (20, 40, and 60) as unavailable.}
\label{fig:itw_robot}
\end{figure*}

\begin{figure*}[p]
\centering
\includegraphics[width=\textwidth,height=.91\textheight,keepaspectratio]{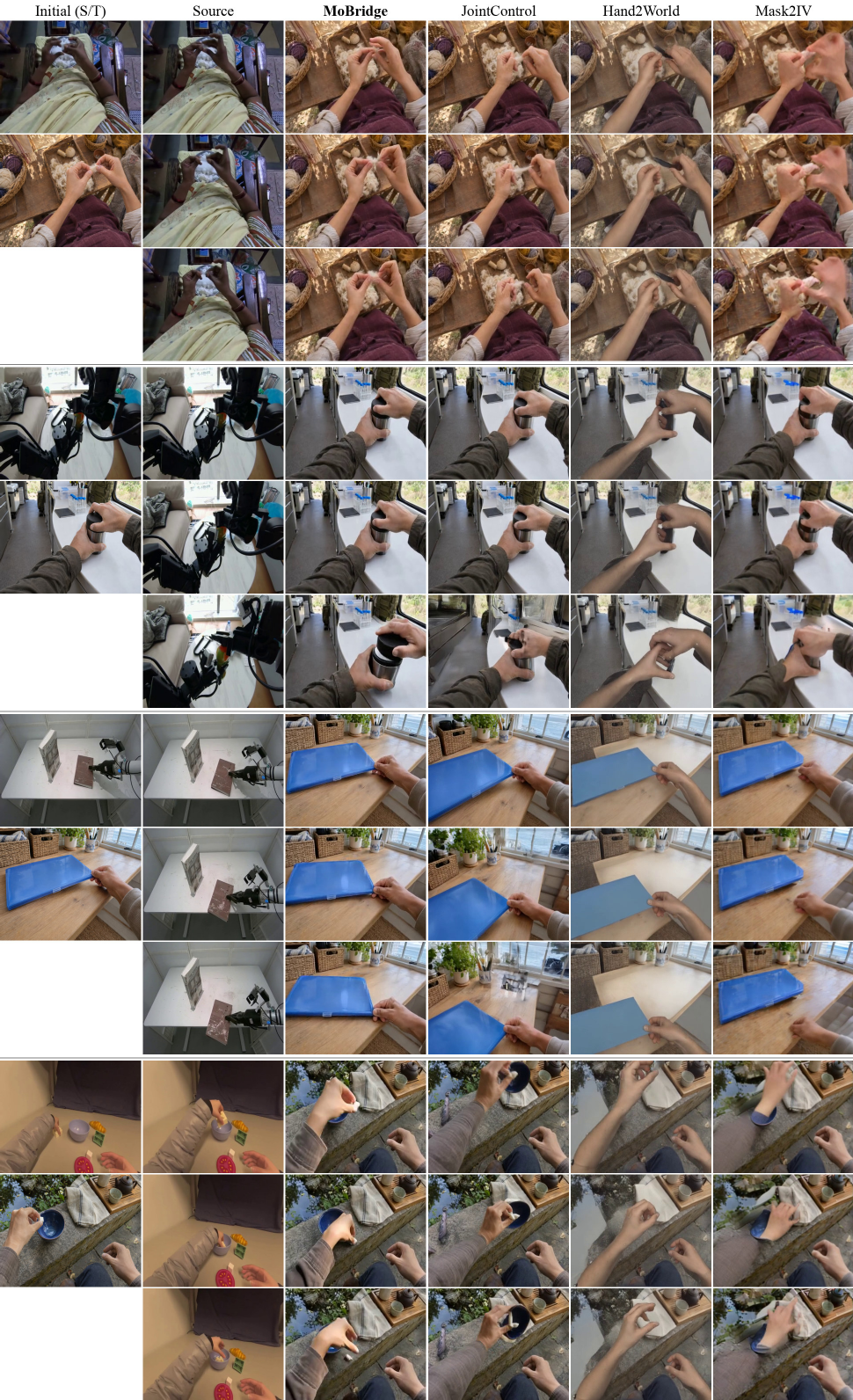}
\caption{\textbf{In-the-wild human targets: comparison with action-driven baselines.} \emph{Source} shows the demonstration; \emph{MoBridge} shows the generated target video. The baselines use source actions retargeted to the target hand. Rows show frames 20, 40, and 60.}
\label{fig:itw_hand}
\end{figure*}

\paragraph{Transfer to in-the-wild target images.}
Figures~\ref{fig:itw_video}--\ref{fig:itw_hand} compare how a demonstrated motion appears in a new scene. In each block, \emph{Source} shows the demonstration, whereas \emph{MoBridge} shows the target video generated by transferring that motion to the target first frame. Comparing these columns reveals whether the target hand or gripper follows the demonstration; comparing the result with the target first frame reveals whether its appearance is preserved. The baselines in Fig.~\ref{fig:itw_video} take the source video as input. Those in Figs.~\ref{fig:itw_robot} and~\ref{fig:itw_hand} take source actions retargeted to the robot arm and the human hand, respectively.

\section{Detailed Results for the Main Experiments}
\label{app:additional_metrics}
We examine hand-motion fidelity under action control, compare self-reconstruction with transfer, and break down MotionPairBench results by direction and motion type. We then report the two Human2Robot transfer directions separately and examine how the generated viewpoint responds to an independent camera input. Section~\ref{app:rgbci} collects the paired intervals for video quality, motion fidelity, and independent control.

\subsection{Hand-motion fidelity under GT action control}
Table~\ref{tab:gt_hand_fidelity} supplements the human-target panel of Table~\ref{tab:action_comparison}. Each model receives the target hand's own annotated action. The aligned joint and mesh errors measure articulation, while TCP errors measure the translation and rotation that alignment removes. MoBridge-13-AC leads on both: TCP displacement and rotation errors are 19.74\,mm and $4.45^\circ$, versus 24.07\,mm and $5.88^\circ$ for the next best method. Its advantage thus extends beyond reproducing finger configuration to placing and orienting the hand during the action.

\begin{table}[!ht]
\centering
\caption{GT-action hand-motion fidelity on MotionPairBench (Table~\ref{tab:action_comparison}), for human-target body-motion cases. Below the mean errors, we report paired differences (MoBridge-13-AC minus baseline) with 95\% intervals. Negative values favor MoBridge-13-AC.}
\label{tab:gt_hand_fidelity}
\papertablestyle
\begin{tabular*}{\columnwidth}{@{\extracolsep{\fill}}lrrrr@{}}
\toprule
 & \multicolumn{2}{c}{Hand articulation} & \multicolumn{2}{c}{TCP motion} \\
\cmidrule(lr){2-3}\cmidrule(l){4-5}
Method & PA-MPJPE$\downarrow$ & PA-MPVPE$\downarrow$ & ADE$\downarrow$ & Rot.$\downarrow$ \\
\midrule
JointControlVideo~\cite{zhang2026jointcontrol} & \underline{3.69} & \underline{3.56} & \underline{24.07} & \underline{5.88} \\
Hand2World~\cite{wang2026hand2world} & 7.99 & 7.68 & 93.64 & 20.21 \\
Mask2IV~\cite{li2026mask2iv} & 5.21 & 5.03 & 27.19 & 6.98 \\
\midrule
\textbf{MoBridge-13-AC} & \textbf{3.14} & \textbf{3.03} & \textbf{19.74} & \textbf{4.45} \\
\bottomrule
\end{tabular*}
\par\smallskip
\begin{tabular*}{\columnwidth}{@{\extracolsep{\fill}}lrr@{}}
\toprule
Baseline ref. & PA-MPJPE (mm) & PA-MPVPE (mm) \\
\midrule
\cite{zhang2026jointcontrol} & \(-0.56\;[-0.82,-0.31]\) & \(-0.54\;[-0.79,-0.30]\) \\
\cite{wang2026hand2world} & \(-4.94\;[-5.52,-4.40]\) & \(-4.73\;[-5.29,-4.22]\) \\
\cite{li2026mask2iv} & \(-2.09\;[-2.45,-1.74]\) & \(-2.02\;[-2.38,-1.68]\) \\
\midrule
Baseline ref. & TCP ADE (mm) & TCP Rot. (\(^\circ\)) \\
\midrule
\cite{zhang2026jointcontrol} & \(-3.05\;[-8.88,1.72]\) & \(-1.44\;[-2.56,-0.46]\) \\
\cite{wang2026hand2world} & \(-71.57\;[-92.83,-54.28]\) & \(-15.37\;[-19.27,-12.00]\) \\
\cite{li2026mask2iv} & \(-7.32\;[-13.47,-1.76]\) & \(-2.56\;[-4.02,-1.35]\) \\
\bottomrule
\end{tabular*}

\end{table}

For the paired comparisons in Table~\ref{tab:gt_hand_fidelity}, we retain hand-frames recovered by both methods, average within each clip, and resample clips linked by a source or target recording together (20,000 draws). This gives 177--179 matched clips per comparison. The upper panel uses each method's own valid observations. On matched hand-frames, MoBridge-13-AC has lower aligned joint and mesh errors and lower TCP rotation error than all three baselines. The TCP displacement interval favors MoBridge-13-AC in two of the three comparisons and includes zero against JointControlVideo~\cite{zhang2026jointcontrol}.

\begin{table*}[t]
\centering
\caption{Video-driven MotionPairBench transfer across scenes and embodiments.}
\label{tab:video_transfer_directions}
\papertablestyle
\begin{tabular*}{\textwidth}{@{\extracolsep{\fill}}l*{15}{c}@{}}
\toprule
Method & \multicolumn{3}{c}{Intra-emb.} & \multicolumn{3}{c}{Cross-robot} & \multicolumn{3}{c}{Human-to-robot} & \multicolumn{3}{c}{Cross-human} & \multicolumn{3}{c}{Robot-to-human} \\
\cmidrule(lr){2-4}\cmidrule(lr){5-7}\cmidrule(lr){8-10}\cmidrule(lr){11-13}\cmidrule(lr){14-16}
 & PSNR$\uparrow$ & SSIM$\uparrow$ & LPIPS$\downarrow$ & PSNR$\uparrow$ & SSIM$\uparrow$ & LPIPS$\downarrow$ & PSNR$\uparrow$ & SSIM$\uparrow$ & LPIPS$\downarrow$ & PSNR$\uparrow$ & SSIM$\uparrow$ & LPIPS$\downarrow$ & PSNR$\uparrow$ & SSIM$\uparrow$ & LPIPS$\downarrow$ \\
\midrule
AdaWorld~\cite{gao2025adaworld} & 22.089 & 0.7527 & 0.2792 & 22.051 & 0.7530 & 0.2714 & 21.871 & 0.7513 & 0.2729 & 22.723 & 0.7245 & 0.2905 & 23.233 & 0.7404 & 0.2573 \\
DisMo~\cite{resslerantal2025dismo} & 25.251 & 0.8668 & 0.0804 & 24.752 & 0.8576 & 0.0756 & \underline{22.958} & 0.7827 & 0.0965 & 25.638 & 0.7717 & 0.0916 & 25.675 & 0.8090 & 0.0837 \\
FlexAM~\cite{sheng2026flexam} & 25.208 & 0.8525 & 0.0877 & 24.746 & 0.8574 & 0.0740 & 22.780 & 0.7761 & 0.0961 & \underline{25.644} & \underline{0.7735} & 0.0984 & \underline{26.288} & \underline{0.8133} & 0.0773 \\
RynnWorld-Latent~\cite{zhao2026rynnworldlatent} & \underline{25.295} & \underline{0.8674} & \underline{0.0783} & \underline{24.937} & \underline{0.8642} & \underline{0.0727} & 22.781 & \underline{0.8004} & 0.1081 & 25.632 & 0.7720 & 0.1060 & 26.123 & 0.8105 & 0.0830 \\
DreamDojo-LAM~\cite{gao2026dreamdojo} & 23.652 & 0.8189 & 0.0932 & 23.463 & 0.8274 & 0.0881 & 22.806 & 0.7993 & \underline{0.0952} & 25.478 & 0.7715 & \underline{0.0894} & 25.938 & 0.7981 & \underline{0.0760} \\
\midrule
\textbf{MoBridge-13} & \textbf{26.818} & \textbf{0.8869} & \textbf{0.0509} & \textbf{26.320} & \textbf{0.8833} & \textbf{0.0505} & \textbf{24.661} & \textbf{0.8482} & \textbf{0.0662} & \textbf{27.420} & \textbf{0.8123} & \textbf{0.0687} & \textbf{28.280} & \textbf{0.8538} & \textbf{0.0505} \\
\bottomrule
\end{tabular*}
\end{table*}

\begin{table*}[t]
\centering
\caption{Video-driven camera-motion transfer on MotionPairBench by target domain.}
\label{tab:video_camera_targets}
\papertablestyle
\begin{tabular*}{\textwidth}{@{\extracolsep{\fill}}l*{10}{c}@{}}
\toprule
Method & \multicolumn{5}{c}{Robot targets} & \multicolumn{5}{c}{Human targets} \\
\cmidrule(lr){2-6}\cmidrule(lr){7-11}
 & PSNR$\uparrow$ & SSIM$\uparrow$ & LPIPS$\downarrow$ & RotErr$\downarrow$ & TransErr$\downarrow$ & PSNR$\uparrow$ & SSIM$\uparrow$ & LPIPS$\downarrow$ & RotErr$\downarrow$ & TransErr$\downarrow$ \\
\midrule
AdaWorld~\cite{gao2025adaworld} & 19.620 & 0.6569 & 0.3305 & \underline{0.81} & 0.721 & 21.566 & 0.7122 & 0.3025 & 1.78 & 0.722 \\
DisMo~\cite{resslerantal2025dismo} & 20.600 & 0.6869 & 0.1538 & 1.04 & 0.643 & 23.079 & \underline{0.7308} & 0.1398 & \textbf{1.51} & 0.599 \\
FlexAM~\cite{sheng2026flexam} & 20.479 & 0.6760 & \underline{0.1495} & 1.08 & 0.661 & 22.727 & 0.7252 & 0.1554 & 1.95 & 0.605 \\
RynnWorld-Latent~\cite{zhao2026rynnworldlatent} & \underline{20.963} & \underline{0.7041} & 0.1519 & 0.94 & \underline{0.595} & \underline{23.408} & \textbf{0.7356} & 0.1485 & 1.65 & \underline{0.598} \\
DreamDojo-LAM~\cite{gao2026dreamdojo} & 18.843 & 0.6284 & 0.1784 & 1.24 & 0.727 & 23.068 & 0.7291 & \underline{0.1347} & 1.70 & 0.616 \\
\midrule
\textbf{MoBridge-13} & \textbf{22.210} & \textbf{0.7362} & \textbf{0.1076} & \textbf{0.68} & \textbf{0.484} & \textbf{23.505} & 0.7271 & \textbf{0.1243} & \underline{1.56} & \textbf{0.480} \\
\bottomrule
\end{tabular*}
\end{table*}

\begin{table*}[t]
\centering
\caption{Video-driven robot-target transfer on MotionPairBench by body-motion category. Video-quality scores cover all robot targets; gripper ADE uses AgiBot targets.}
\label{tab:robot_body_categories}
\papertablestyle
\begin{tabular*}{\textwidth}{@{\extracolsep{\fill}}l*{12}{c}@{}}
\toprule
Method & \multicolumn{4}{c}{Translation} & \multicolumn{4}{c}{Rotation} & \multicolumn{4}{c}{Opening/closing} \\
\cmidrule(lr){2-5}\cmidrule(lr){6-9}\cmidrule(lr){10-13}
 & PSNR$\uparrow$ & SSIM$\uparrow$ & LPIPS$\downarrow$ & Gripper ADE$\downarrow$ & PSNR$\uparrow$ & SSIM$\uparrow$ & LPIPS$\downarrow$ & Gripper ADE$\downarrow$ & PSNR$\uparrow$ & SSIM$\uparrow$ & LPIPS$\downarrow$ & Gripper ADE$\downarrow$ \\
\midrule
AdaWorld~\cite{gao2025adaworld} & 21.997 & 0.7640 & 0.2648 & 6.49 & 21.052 & 0.7409 & 0.2866 & 5.02 & 24.103 & 0.7959 & 0.2420 & 4.09 \\
DisMo~\cite{resslerantal2025dismo} & \underline{23.721} & 0.8359 & \underline{0.0780} & 2.55 & 22.410 & 0.8197 & 0.0977 & 3.32 & 27.915 & 0.8888 & 0.0490 & 1.89 \\
FlexAM~\cite{sheng2026flexam} & 23.292 & 0.8246 & 0.0848 & \underline{2.46} & 22.602 & 0.8200 & \underline{0.0964} & \underline{2.44} & 27.911 & 0.8852 & \underline{0.0469} & \underline{1.39} \\
RynnWorld-Latent~\cite{zhao2026rynnworldlatent} & 23.327 & \underline{0.8443} & 0.0834 & 2.76 & \underline{22.650} & \underline{0.8342} & 0.1006 & 3.95 & \underline{27.921} & \underline{0.8934} & 0.0539 & 1.76 \\
DreamDojo-LAM~\cite{gao2026dreamdojo} & 23.083 & 0.8353 & 0.0803 & 3.63 & 22.033 & 0.8217 & 0.1021 & 4.59 & 26.717 & 0.8657 & 0.0544 & 3.46 \\
\midrule
\textbf{MoBridge-13} & \textbf{25.469} & \textbf{0.8808} & \textbf{0.0506} & \textbf{1.76} & \textbf{24.053} & \textbf{0.8672} & \textbf{0.0661} & \textbf{1.60} & \textbf{29.396} & \textbf{0.9180} & \textbf{0.0321} & \textbf{1.13} \\
\bottomrule
\end{tabular*}
\end{table*}

\begin{table*}[t]
\centering
\caption{Video-driven self-reconstruction and transfer on MotionPairBench, pooled by target domain.}
\label{tab:motionpair_reconstruction_controls}
\papertablestyle
\begin{tabular*}{\textwidth}{@{\extracolsep{\fill}}l*{12}{c}@{}}
\toprule
Method & \multicolumn{3}{c}{Robot self} & \multicolumn{3}{c}{Human self} & \multicolumn{3}{c}{Robot transfer} & \multicolumn{3}{c}{Human transfer} \\
\cmidrule(lr){2-4}\cmidrule(lr){5-7}\cmidrule(lr){8-10}\cmidrule(lr){11-13}
 & PSNR$\uparrow$ & SSIM$\uparrow$ & LPIPS$\downarrow$ & PSNR$\uparrow$ & SSIM$\uparrow$ & LPIPS$\downarrow$ & PSNR$\uparrow$ & SSIM$\uparrow$ & LPIPS$\downarrow$ & PSNR$\uparrow$ & SSIM$\uparrow$ & LPIPS$\downarrow$ \\
\midrule
AdaWorld~\cite{gao2025adaworld} & 22.792 & 0.7663 & 0.2614 & 24.498 & 0.7763 & 0.2353 & 21.979 & 0.7522 & 0.2735 & 23.047 & 0.7346 & 0.2694 \\
DisMo~\cite{resslerantal2025dismo} & 26.999 & 0.8921 & 0.0567 & 30.469 & \underline{0.8978} & \underline{0.0411} & \underline{24.061} & 0.8266 & \underline{0.0856} & 25.662 & 0.7954 & 0.0866 \\
FlexAM~\cite{sheng2026flexam} & \textbf{29.064} & \textbf{0.9149} & \underline{0.0460} & \textbf{31.596} & \textbf{0.9122} & 0.0432 & 23.973 & 0.8209 & 0.0862 & \underline{26.053} & \underline{0.7988} & 0.0850 \\
RynnWorld-Latent~\cite{zhao2026rynnworldlatent} & 26.631 & 0.8918 & 0.0554 & 28.701 & 0.8625 & 0.0524 & \underline{24.061} & \underline{0.8369} & 0.0893 & 25.943 & 0.7964 & 0.0914 \\
DreamDojo-LAM~\cite{gao2026dreamdojo} & 25.059 & 0.8602 & 0.0679 & 28.125 & 0.8457 & 0.0571 & 23.211 & 0.8135 & 0.0922 & 25.770 & 0.7884 & \underline{0.0809} \\
\midrule
\textbf{MoBridge-13} & \underline{28.027} & \underline{0.9021} & \textbf{0.0407} & \underline{30.775} & 0.8954 & \textbf{0.0324} & \textbf{25.688} & \textbf{0.8686} & \textbf{0.0575} & \textbf{27.966} & \textbf{0.8386} & \textbf{0.0572} \\
\bottomrule
\end{tabular*}
\end{table*}

\begin{table*}[t]
\centering
\caption{MotionPairBench transfer driven by source actions retargeted to the target embodiment and initial state. For body motion, Grip. denotes gripper ADE; PA-J and PA-V are aligned hand joint and vertex errors, and ADE and Rot. measure TCP motion against the retargeted source. For all panels, higher PSNR and SSIM and lower remaining metrics are better.}
\label{tab:motionpair_action_motion_types}
\papertablestyle
\begin{tabular*}{\textwidth}{@{\extracolsep{\fill}}l*{13}{r}@{}}
\toprule
\textit{(a) AgiBot targets} & \multicolumn{6}{c}{Body motion} & \multicolumn{7}{c}{Camera motion} \\
\cmidrule(lr){2-7}\cmidrule(lr){8-14}
Method & PSNR & SSIM & LPIPS & FID & FVD & Grip. & PSNR & SSIM & LPIPS & FID & FVD & RotErr & TransErr \\
\midrule
DreamDojo-AC~\cite{gao2026dreamdojo} & 24.325 & 0.8580 & 0.0634 & \underline{23.65} & 192.71 & 2.80 & 19.247 & 0.6717 & 0.1717 & \underline{46.33} & 646.46 & 1.14 & 0.614 \\
A2World~\cite{huang2026a2world} & 23.965 & 0.8398 & 0.0754 & 35.55 & 234.80 & 2.12 & 19.027 & 0.6569 & 0.1826 & 65.56 & \underline{624.18} & 0.84 & \underline{0.558} \\
DreamTrue~\cite{li2026dreamtrue} & 24.007 & 0.8654 & 0.0630 & 29.19 & 193.77 & 2.83 & \underline{20.251} & \underline{0.7029} & \underline{0.1411} & 47.49 & 662.94 & \underline{0.82} & 0.726 \\
OSCAR~\cite{wu2026oscar} & 23.711 & 0.8310 & 0.0778 & 28.07 & 233.44 & 2.54 & 19.077 & 0.6519 & 0.1988 & 56.09 & 743.45 & 2.23 & 0.732 \\
Genie Sim Dream~\cite{agibot2026geniesimdream} & \textbf{26.262} & \textbf{0.8950} & \underline{0.0518} & \textbf{22.72} & \underline{174.29} & \underline{1.91} & 20.021 & 0.6830 & 0.1850 & 53.53 & 875.64 & 1.16 & 0.578 \\
\midrule
\textbf{MoBridge-13-AC} & \underline{25.919} & \underline{0.8854} & \textbf{0.0461} & 25.26 & \textbf{134.16} & \textbf{1.67} & \textbf{22.512} & \textbf{0.7576} & \textbf{0.0989} & \textbf{38.58} & \textbf{392.93} & \textbf{0.43} & \textbf{0.473} \\
\bottomrule
\end{tabular*}
\par\smallskip
\begin{tabular*}{\textwidth}{@{\extracolsep{\fill}}l*{16}{r}@{}}
\toprule
\textit{(b) Human targets} & \multicolumn{9}{c}{Body motion} & \multicolumn{7}{c}{Camera motion} \\
\cmidrule(lr){2-10}\cmidrule(lr){11-17}
Method & PSNR & SSIM & LPIPS & FID & FVD & PA-J & PA-V & ADE & Rot. & PSNR & SSIM & LPIPS & FID & FVD & RotErr & TransErr \\
\midrule
JointControlVideo~\cite{zhang2026jointcontrol} & 24.097 & 0.7497 & 0.0878 & \underline{34.07} & \underline{127.20} & \underline{4.03} & \underline{3.89} & \underline{24.22} & \underline{5.88} & 22.466 & 0.7172 & \underline{0.1389} & \underline{47.50} & \underline{378.21} & \underline{1.84} & 0.719  \\
Hand2World~\cite{wang2026hand2world} & 19.102 & 0.6766 & 0.2553 & 127.73 & 366.89 & 8.17 & 7.85 & 100.57 & 20.34 & 18.619 & 0.6524 & 0.2706 & 147.51 & 714.72 & 4.84 & \underline{0.640}  \\
Mask2IV~\cite{li2026mask2iv} & \underline{26.381} & \underline{0.8038} & \underline{0.0840} & 39.12 & 146.65 & 5.19 & 5.01 & 27.29 & 7.07 & \underline{22.838} & \underline{0.7271} & 0.1617 & 55.74 & 493.22 & 2.03 & 0.783  \\
\midrule
\textbf{MoBridge-13-AC} & \textbf{29.244} & \textbf{0.8671} & \textbf{0.0397} & \textbf{22.97} & \textbf{80.77} & \textbf{3.15} & \textbf{3.04} & \textbf{18.39} & \textbf{4.14} & \textbf{23.730} & \textbf{0.7367} & \textbf{0.1230} & \textbf{38.96} & \textbf{275.21} & \textbf{1.59} & \textbf{0.481}  \\
\bottomrule
\end{tabular*}
\end{table*}

\begin{table*}[t]
\centering
\caption{MotionPairBench transfer by direction, driven by retargeted source actions. Higher PSNR and SSIM and lower LPIPS, FID, and FVD are better.}
\label{tab:motionpair_robot_directions}
\label{tab:motionpair_human_directions}
\papertablestyle
\begin{tabular*}{\textwidth}{@{\extracolsep{\fill}}l*{15}{r}@{}}
\toprule
\textit{(a) AgiBot targets} & \multicolumn{5}{c}{Intra-embodiment} & \multicolumn{5}{c}{Cross-robot} & \multicolumn{5}{c}{Human-to-robot} \\
\cmidrule(lr){2-6}\cmidrule(lr){7-11}\cmidrule(lr){12-16}
Method & PSNR & SSIM & LPIPS & FID & FVD & PSNR & SSIM & LPIPS & FID & FVD & PSNR & SSIM & LPIPS & FID & FVD \\
\midrule
DreamDojo-AC~\cite{gao2026dreamdojo} & 25.136 & \underline{0.8695} & \underline{0.0800} & \textbf{30.80} & \underline{263.09} & 24.219 & 0.8452 & 0.0675 & \textbf{30.51} & 269.74 & 21.586 & 0.7696 & 0.1094  & 33.57 & 394.81 \\
A2World~\cite{huang2026a2world} & 23.281 & 0.8190 & 0.1070 & 56.91 & 532.95 & 24.145 & 0.8356 & 0.0756 & 43.67 & 351.79 & 21.603 & 0.7581 & 0.1184  & 46.16 & \underline{355.31} \\
DreamTrue~\cite{li2026dreamtrue} & 24.415 & 0.8463 & 0.0822 & 39.51 & 367.34 & 23.846 & 0.8510 & 0.0686 & 37.77 & 300.71 & 22.101 & 0.8002 & 0.0919  & 35.89 & 364.57 \\
OSCAR~\cite{wu2026oscar} & 22.882 & 0.7378 & 0.1578 & 51.64 & 508.09 & 24.570 & 0.8500 & 0.0664 & 34.21 & 285.11 & 21.098 & 0.7599 & 0.1192  & 37.17 & 449.61 \\
Genie Sim Dream~\cite{agibot2026geniesimdream} & \underline{25.359} & 0.8364 & 0.1193 & 45.62 & 530.36 & \underline{25.991} & \underline{0.8779} & \underline{0.0657} & 30.83 & \underline{267.77} & \underline{23.623} & \underline{0.8200} & \underline{0.0867}  & \textbf{30.63} & 374.19 \\
\midrule
\textbf{MoBridge-13-AC} & \textbf{27.049} & \textbf{0.8872} & \textbf{0.0500} & \underline{32.76} & \textbf{203.46} & \textbf{26.208} & \textbf{0.8851} & \textbf{0.0459} & \underline{30.77} & \textbf{195.66} & \textbf{23.647} & \textbf{0.8212} & \textbf{0.0713}  & \underline{31.50} & \textbf{243.13} \\
\bottomrule
\end{tabular*}
\par\smallskip
\begin{tabular*}{\textwidth}{@{\extracolsep{\fill}}l*{10}{r}@{}}
\toprule
\textit{(b) Human targets} & \multicolumn{5}{c}{Cross-human} & \multicolumn{5}{c}{Robot-to-human} \\
\cmidrule(lr){2-6}\cmidrule(lr){7-11}
Method & PSNR & SSIM & LPIPS & FID & FVD & PSNR & SSIM & LPIPS & FID & FVD \\
\midrule
JointControlVideo~\cite{zhang2026jointcontrol} & 23.201 & 0.7207 & \underline{0.1128} & \underline{44.18} & \underline{241.25} & 24.143 & 0.7570 & 0.0881  & \underline{35.77} & \underline{158.84} \\
Hand2World~\cite{wang2026hand2world} & 18.284 & 0.6465 & 0.2805 & 148.32 & 544.57 & 19.434 & 0.6869 & 0.2452  & 135.76 & 404.68 \\
Mask2IV~\cite{li2026mask2iv} & \underline{24.976} & \underline{0.7628} & 0.1170 & 50.65 & 282.80 & \underline{26.170} & \underline{0.8054} & \underline{0.0873}  & 41.50 & 183.02 \\
\midrule
\textbf{MoBridge-13-AC} & \textbf{27.514} & \textbf{0.8148} & \textbf{0.0689} & \textbf{30.67} & \textbf{140.34} & \textbf{28.648} & \textbf{0.8597} & \textbf{0.0469}  & \textbf{25.11} & \textbf{108.67} \\
\bottomrule
\end{tabular*}
\end{table*}

\begin{table*}[t]
\centering
\caption{61-frame Human2Robot transfer by direction. Robot-to-human TCP FDE uses the paired target video (Sec.~\ref{app:benchmark_scoring}).}
\label{tab:human2robot_directional}
\papertablestyle
\begin{tabular*}{\textwidth}{@{\extracolsep{\fill}}l*{9}{c}@{}}
\toprule
& \multicolumn{4}{c}{Human-to-robot} & \multicolumn{5}{c}{Robot-to-human} \\
\cmidrule(lr){2-5}\cmidrule(l){6-10}
Method & FVD$\downarrow$ & PSNR$\uparrow$ & SSIM$\uparrow$ & LPIPS$\downarrow$ & FVD$\downarrow$ & PSNR$\uparrow$ & SSIM$\uparrow$ & LPIPS$\downarrow$ & TCP FDE$\downarrow$ \\
\midrule
AdaWorld~\cite{gao2025adaworld} & 1077.02 & 18.819 & 0.7518 & 0.6687 & 924.87 & 18.688 & 0.7666 & 0.6262 & 302.96 \\
DisMo~\cite{resslerantal2025dismo} & 232.13 & 23.626 & 0.8709 & 0.3664 & \underline{146.44} & 23.198 & 0.8665 & 0.3358 & 52.41 \\
FlexAM~\cite{sheng2026flexam} & \underline{129.71} & \underline{25.771} & \underline{0.8973} & \underline{0.2379} & 151.77 & 25.074 & 0.8849 & \underline{0.2255} & \underline{45.84} \\
RynnWorld-Latent~\cite{zhao2026rynnworldlatent} & 147.53 & 25.242 & 0.8944 & 0.2532 & 184.46 & 24.208 & 0.8826 & 0.2450 & 60.56 \\
DreamDojo-LAM~\cite{gao2026dreamdojo} & 187.53 & 24.785 & 0.8883 & 0.2954 & 214.88 & \textbf{26.121} & \underline{0.8953} & 0.2560 & 47.23 \\
\midrule
\textbf{MoBridge-61} & \textbf{106.04} & \textbf{26.581} & \textbf{0.9075} & \textbf{0.2088} & \textbf{87.17} & \underline{26.048} & \textbf{0.8982} & \textbf{0.1951} & \textbf{44.42} \\
\bottomrule
\end{tabular*}
\end{table*}

\begin{figure*}[tp]
  \centering
  \includegraphics[width=.93\textwidth]{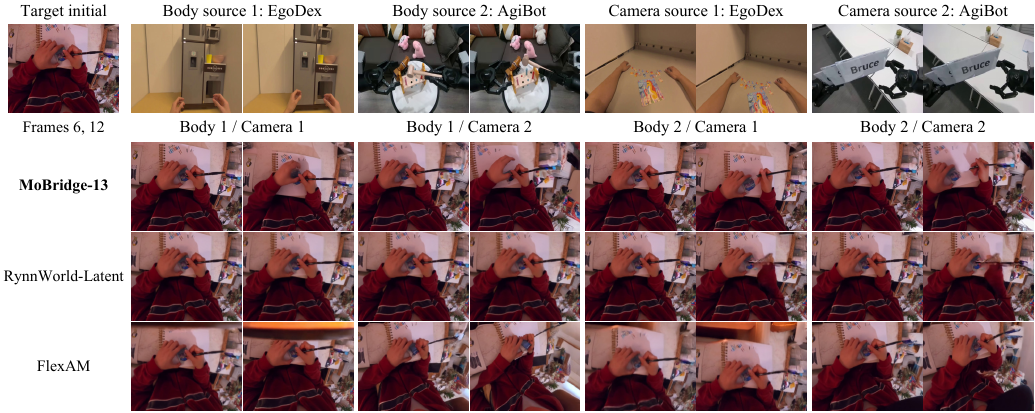}
  \caption{Independent body-motion and camera control on a fixed Ego4D target. The top row shows the target first frame and two sources for each control. Each method row shows all four body--camera combinations at frames 6 and 12. Compare adjacent groups (1 vs.\ 2 or 3 vs.\ 4) to swap only the camera; compare 1 vs.\ 3 or 2 vs.\ 4 to swap only body motion.}
  \label{fig:independent_egovid_008}
\end{figure*}

\subsection{MotionPairBench breakdowns}
\label{app:motionpair_directions}
\paragraph{Video-driven transfer.}
Tables~\ref{tab:video_comparison} and~\ref{tab:video_camera_comparison} group cases by body or camera motion. Regrouping them by transfer direction (Table~\ref{tab:video_transfer_directions}), MoBridge-13 leads on PSNR, SSIM, and LPIPS in all five directions, including both human-to-robot and robot-to-human. On camera-motion cases (Table~\ref{tab:video_camera_targets}), it yields the lowest camera translation error for both target domains; its rotation error ranks first on robot targets and second on human targets. For robot body motion (Table~\ref{tab:robot_body_categories}), the lower gripper tracking error on AgiBot holds for translation, rotation, and opening/closing alike.

For human-target body motion in Table~\ref{tab:video_comparison}, we also compare TCP ADE on the hand-frames recovered by both methods, resampling clips that share a source or target recording together. On this common support, MoBridge-13's mean error is within 0.4\,mm of both FlexAM~\cite{sheng2026flexam} and DreamDojo-LAM~\cite{gao2026dreamdojo}; neither paired interval resolves a difference (Table~\ref{tab:motion_control_ci}).

\paragraph{Reconstruction and transfer.}
Table~\ref{tab:motionpair_reconstruction_controls} compares the transfer results of Tables~\ref{tab:video_comparison} and~\ref{tab:video_camera_comparison} with self-reconstruction. FlexAM~\cite{sheng2026flexam} achieves the highest self-reconstruction PSNR and SSIM on both robot and human targets. The PSNR ranking reverses under transfer: MoBridge-13 scores 1.72\,dB higher on robots and 1.91\,dB higher on humans, with lower LPIPS in both domains. One explanation is that a motion representation can retain cues such as the source object's appearance. These cues help reconstruct the very clip they came from, but offer little guidance about how a different hand or gripper should move in a new scene. A higher reconstruction score therefore need not identify the more transferable motion representation.

\paragraph{Retargeted action control.}\phantomsection\label{app:guide_action}
Table~\ref{tab:action_comparison} drives each target with its own action; Tables~\ref{tab:motionpair_action_motion_types} and~\ref{tab:motionpair_robot_directions} instead drive it with the source action retargeted to the target's embodiment and initial state. MoBridge-13-AC gives the lowest gripper tracking error on AgiBot and the lowest hand TCP displacement error on human targets. The distinction from image quality is clearest for AgiBot body motion: Genie Sim Dream~\cite{agibot2026geniesimdream} achieves higher PSNR, yet its gripper tracking error is 1.91 pixels compared with 1.67 for MoBridge-13-AC. When body- and camera-motion cases are pooled by direction, MoBridge-13-AC has the highest PSNR in each of the five settings. For human targets pooled over motion types, final TCP displacement errors against the retargeted source are 29.50\,mm for MoBridge-13 and 25.46\,mm for MoBridge-13-AC; using the paired target video as the reference gives 30.13 and 28.80\,mm, respectively.

\subsection{Human2Robot directional results}
Table~\ref{tab:human2robot_61frames} averages video quality over the two transfer directions. Table~\ref{tab:human2robot_directional} shows that MoBridge-61 attains the lowest FVD and LPIPS in each direction, so the pooled result is not driven solely by one target embodiment. On robot-to-human transfer, it ranks second on PSNR but has the lowest error in hand TCP displacement from the first to the final frame (44.42\,mm relative to the paired target video).

\subsection{Further details on independent control}\label{app:guide_response}
We omit RynnWorld-Latent~\cite{zhao2026rynnworldlatent} from the quantitative comparison in Table~\ref{tab:independent_control}. With body motion held fixed, swapping its camera input changed the estimated camera rotation by only $0.07^\circ$ on average, against a requested $6.65^\circ$. A model that barely responds to the camera input can score well on camera stability when body motion changes.

Table~\ref{tab:motion_control_ci} compares MoBridge-13 with FlexAM~\cite{sheng2026flexam} on the same targets, keeping each target's four combinations together when resampling. On the 12 human targets, MoBridge reduces TCP following error by 7.35\,mm (95\% CI for MoBridge minus FlexAM: $[-12.17,-2.33]$\,mm). Across all 24 targets, changing body motion induces less camera drift in both rotation and translation. When only the camera changes, mean hand drift is also lower, but its interval includes zero.

Figure~\ref{fig:independent_egovid_008} illustrates the distinction. With body source~2 fixed, switching camera sources changes the framing of the notebook for MoBridge-13, while the framing remains nearly unchanged for RynnWorld-Latent. Conversely, with camera source~2 fixed, switching body sources changes where MoBridge-13 places the right hand on the page.

\subsection{Paired comparisons of video quality and motion}\label{app:rgbci}
Tables~\ref{tab:ablation_motion_fidelity}, \ref{tab:gt_hand_fidelity}, and~\ref{tab:motion_control_ci} report paired motion-error intervals. For video quality (Tables~\ref{tab:rgbci_motionpair}--\ref{tab:rgbci_extra}), we average within-clip differences (MoBridge minus baseline) and bootstrap groups linked by a shared source or target recording, keeping both Human2Robot directions together. Positive PSNR and SSIM differences and negative LPIPS differences favor MoBridge. Brackets give unadjusted 95\% percentile intervals from 20,000 resamples of evaluation data, not training runs.

All 45 paired video-quality differences for video-driven MotionPairBench transfer favor MoBridge, and 44 intervals exclude zero. The same advantage holds across Human2Robot and the 13-frame zero-shot and clean-only simulation comparisons, with every interval excluding zero.

\begin{table*}[!tp]
\centering
\caption{Paired video-quality differences on MotionPairBench (Tables~\ref{tab:video_comparison}--\ref{tab:action_comparison}). The video-driven comparisons use MoBridge-13; the GT-action comparisons use MoBridge-13-AC.}
\label{tab:rgbci_motionpair}
\papertablestyle
\begin{tabular*}{\textwidth}{@{\extracolsep{\fill}}lccc@{}}
\toprule
Baseline & $\Delta$PSNR (dB) [95\% CI] & $\Delta$SSIM [95\% CI] & $\Delta$LPIPS [95\% CI] \\
\midrule
\multicolumn{4}{@{}l}{\emph{Table~\ref{tab:video_comparison}: video-driven body motion, robot targets (280 clips; 207 clusters)}} \\
AdaWorld~\cite{gao2025adaworld} & \(3.87\;[3.54,4.20]\) & \(0.1217\;[0.1139,0.1299]\) & \(-0.2151\;[-0.2210,-0.2097]\) \\
DisMo~\cite{resslerantal2025dismo} & \(1.63\;[1.38,1.89]\) & \(0.0410\;[0.0340,0.0485]\) & \(-0.0256\;[-0.0291,-0.0224]\) \\
FlexAM~\cite{sheng2026flexam} & \(1.71\;[1.47,1.97]\) & \(0.0459\;[0.0390,0.0533]\) & \(-0.0269\;[-0.0304,-0.0235]\) \\
RynnWorld-Latent~\cite{zhao2026rynnworldlatent} & \(1.68\;[1.40,1.97]\) & \(0.0316\;[0.0244,0.0393]\) & \(-0.0300\;[-0.0346,-0.0257]\) \\
DreamDojo-LAM~\cite{gao2026dreamdojo} & \(2.35\;[2.00,2.70]\) & \(0.0476\;[0.0376,0.0583]\) & \(-0.0296\;[-0.0340,-0.0253]\) \\
\addlinespace[2pt]
\multicolumn{4}{@{}l}{\emph{Table~\ref{tab:video_comparison}: video-driven body motion, human targets (180 clips; 152 clusters)}} \\
AdaWorld~\cite{gao2025adaworld} & \(5.59\;[5.22,5.97]\) & \(0.1240\;[0.1123,0.1361]\) & \(-0.2198\;[-0.2312,-0.2089]\) \\
DisMo~\cite{resslerantal2025dismo} & \(2.72\;[2.41,3.05]\) & \(0.0538\;[0.0450,0.0628]\) & \(-0.0325\;[-0.0364,-0.0289]\) \\
FlexAM~\cite{sheng2026flexam} & \(2.17\;[1.87,2.47]\) & \(0.0484\;[0.0397,0.0572]\) & \(-0.0272\;[-0.0303,-0.0242]\) \\
RynnWorld-Latent~\cite{zhao2026rynnworldlatent} & \(2.45\;[2.11,2.81]\) & \(0.0535\;[0.0444,0.0631]\) & \(-0.0365\;[-0.0422,-0.0314]\) \\
DreamDojo-LAM~\cite{gao2026dreamdojo} & \(2.59\;[2.28,2.91]\) & \(0.0620\;[0.0517,0.0730]\) & \(-0.0267\;[-0.0312,-0.0227]\) \\
\addlinespace[2pt]
\multicolumn{4}{@{}l}{\emph{Table~\ref{tab:video_camera_comparison}: video-driven camera motion, all targets (80 clips; 49 clusters)}} \\
AdaWorld~\cite{gao2025adaworld} & \(2.26\;[1.64,2.94]\) & \(0.0471\;[0.0258,0.0701]\) & \(-0.2005\;[-0.2221,-0.1811]\) \\
DisMo~\cite{resslerantal2025dismo} & \(1.02\;[0.55,1.51]\) & \(0.0228\;[0.0101,0.0364]\) & \(-0.0308\;[-0.0403,-0.0223]\) \\
FlexAM~\cite{sheng2026flexam} & \(1.25\;[0.67,1.95]\) & \(0.0310\;[0.0159,0.0487]\) & \(-0.0365\;[-0.0578,-0.0195]\) \\
RynnWorld-Latent~\cite{zhao2026rynnworldlatent} & \(0.67\;[0.23,1.14]\) & \(0.0118\;[-0.0003,0.0242]\) & \(-0.0342\;[-0.0426,-0.0261]\) \\
DreamDojo-LAM~\cite{gao2026dreamdojo} & \(1.90\;[1.10,2.76]\) & \(0.0529\;[0.0270,0.0802]\) & \(-0.0406\;[-0.0621,-0.0210]\) \\
\addlinespace[2pt]
\multicolumn{4}{@{}l}{\emph{Table~\ref{tab:action_comparison}: GT action, AgiBot targets, body motion (90 clips; 87 clusters)}} \\
DreamDojo-AC~\cite{gao2026dreamdojo} & \(1.09\;[0.59,1.62]\) & \(0.0130\;[0.0042,0.0225]\) & \(-0.0085\;[-0.0151,-0.0035]\) \\
A2World~\cite{huang2026a2world} & \(2.46\;[1.79,3.14]\) & \(0.0511\;[0.0406,0.0620]\) & \(-0.0328\;[-0.0401,-0.0260]\) \\
DreamTrue~\cite{li2026dreamtrue} & \(2.30\;[1.90,2.71]\) & \(0.0227\;[0.0182,0.0274]\) & \(-0.0137\;[-0.0169,-0.0108]\) \\
OSCAR~\cite{wu2026oscar} & \(2.61\;[1.85,3.41]\) & \(0.0588\;[0.0373,0.0839]\) & \(-0.0327\;[-0.0482,-0.0200]\) \\
Genie Sim Dream~\cite{agibot2026geniesimdream} & \(-1.33\;[-1.70,-0.97]\) & \(-0.0194\;[-0.0234,-0.0155]\) & \(-0.0016\;[-0.0032,0.00002]\) \\
\addlinespace[2pt]
\multicolumn{4}{@{}l}{\emph{Table~\ref{tab:action_comparison}: GT action, AgiBot targets, camera motion (30 clips; 29 clusters)}} \\
DreamDojo-AC~\cite{gao2026dreamdojo} & \(4.63\;[3.01,6.26]\) & \(0.1139\;[0.0770,0.1515]\) & \(-0.0967\;[-0.1311,-0.0630]\) \\
A2World~\cite{huang2026a2world} & \(4.35\;[3.03,5.86]\) & \(0.1159\;[0.0874,0.1452]\) & \(-0.0782\;[-0.1019,-0.0567]\) \\
DreamTrue~\cite{li2026dreamtrue} & \(4.17\;[3.06,5.30]\) & \(0.1211\;[0.0904,0.1530]\) & \(-0.0640\;[-0.0877,-0.0426]\) \\
OSCAR~\cite{wu2026oscar} & \(5.20\;[4.10,6.29]\) & \(0.1534\;[0.1237,0.1833]\) & \(-0.1070\;[-0.1460,-0.0728]\) \\
Genie Sim Dream~\cite{agibot2026geniesimdream} & \(3.98\;[2.40,5.74]\) & \(0.1285\;[0.0875,0.1725]\) & \(-0.1080\;[-0.1517,-0.0696]\) \\
\addlinespace[2pt]
\multicolumn{4}{@{}l}{\emph{Table~\ref{tab:action_comparison}: GT action, human targets, body motion (180 clips; 152 clusters)}} \\
JointControlVideo~\cite{zhang2026jointcontrol} & \(5.59\;[5.21,5.97]\) & \(0.1218\;[0.1074,0.1366]\) & \(-0.0440\;[-0.0494,-0.0390]\) \\
Hand2World~\cite{wang2026hand2world} & \(10.97\;[10.32,11.61]\) & \(0.2064\;[0.1872,0.2260]\) & \(-0.2266\;[-0.2483,-0.2060]\) \\
Mask2IV~\cite{li2026mask2iv} & \(3.49\;[3.21,3.78]\) & \(0.0755\;[0.0661,0.0852]\) & \(-0.0478\;[-0.0512,-0.0445]\) \\
\addlinespace[2pt]
\multicolumn{4}{@{}l}{\emph{Table~\ref{tab:action_comparison}: GT action, human targets, camera motion (40 clips; 34 clusters)}} \\
JointControlVideo~\cite{zhang2026jointcontrol} & \(2.83\;[1.79,3.79]\) & \(0.0696\;[0.0346,0.1036]\) & \(-0.0445\;[-0.0705,-0.0180]\) \\
Hand2World~\cite{wang2026hand2world} & \(6.81\;[5.71,7.88]\) & \(0.1394\;[0.1077,0.1695]\) & \(-0.1901\;[-0.2283,-0.1519]\) \\
Mask2IV~\cite{li2026mask2iv} & \(2.43\;[1.94,2.95]\) & \(0.0590\;[0.0396,0.0798]\) & \(-0.0709\;[-0.0844,-0.0582]\) \\
\bottomrule
\end{tabular*}
\end{table*}

\begin{table*}[!tp]
\centering
\caption{Paired video-quality differences for unseen embodiments and round-trip transfer. The Human2Robot comparison gives equal weight to both directions of each matched pair.}
\label{tab:rgbci_generalization}
\papertablestyle
\begin{tabular*}{\textwidth}{@{\extracolsep{\fill}}lccc@{}}
\toprule
Baseline & $\Delta$PSNR (dB) [95\% CI] & $\Delta$SSIM [95\% CI] & $\Delta$LPIPS [95\% CI] \\
\midrule
\multicolumn{4}{@{}l}{\emph{Table~\ref{tab:robotwin_13frames}: MotionPairBench-Sim, 13 frames, zero-shot (90 clips; 51 clusters)}} \\
DreamDojo-LAM~\cite{gao2026dreamdojo} & \(3.56\;[2.88,4.18]\) & \(0.0391\;[0.0286,0.0489]\) & \(-0.0570\;[-0.0697,-0.0442]\) \\
A2World~\cite{huang2026a2world} & \(5.50\;[4.68,6.40]\) & \(0.0784\;[0.0664,0.0907]\) & \(-0.0729\;[-0.0878,-0.0595]\) \\
OSCAR~\cite{wu2026oscar} & \(2.28\;[1.69,2.91]\) & \(0.0412\;[0.0330,0.0494]\) & \(-0.0308\;[-0.0373,-0.0241]\) \\
Genie Sim Dream~\cite{agibot2026geniesimdream} & \(4.47\;[3.79,5.14]\) & \(0.0259\;[0.0151,0.0363]\) & \(-0.0701\;[-0.0878,-0.0534]\) \\
\addlinespace[2pt]
\multicolumn{4}{@{}l}{\emph{Table~\ref{tab:robotwin_13frames}: MotionPairBench-Sim, 13 frames, clean-only (90 clips; 51 clusters)}} \\
BWM~\cite{bwmteam2026bwm} & \(5.20\;[4.46,5.87]\) & \(0.0388\;[0.0297,0.0481]\) & \(-0.0410\;[-0.0551,-0.0294]\) \\
\addlinespace[2pt]
\multicolumn{4}{@{}l}{\emph{Table~\ref{tab:robotwin_13frames}: MotionPairBench-Sim, 13 frames, clean+random+failure}} \\
DreamTrue~\cite{li2026dreamtrue} & \(0.413\;[0.289,0.601]\) & \(0.0069\;[-0.0013,0.0167]\) & \(-0.0036\;[-0.0092,0.0014]\) \\
\addlinespace[2pt]
\multicolumn{4}{@{}l}{\emph{Table~\ref{tab:human2robot_61frames}: Human2Robot, 61 frames, both directions (636 clips; 239 clusters)}} \\
AdaWorld~\cite{gao2025adaworld} & \(7.56\;[7.30,7.82]\) & \(0.1437\;[0.1413,0.1461]\) & \(-0.4455\;[-0.4496,-0.4413]\) \\
DisMo~\cite{resslerantal2025dismo} & \(2.90\;[2.70,3.11]\) & \(0.0342\;[0.0326,0.0358]\) & \(-0.1491\;[-0.1516,-0.1466]\) \\
FlexAM~\cite{sheng2026flexam} & \(0.89\;[0.70,1.09]\) & \(0.0118\;[0.0092,0.0144]\) & \(-0.0297\;[-0.0332,-0.0265]\) \\
RynnWorld-Latent~\cite{zhao2026rynnworldlatent} & \(1.59\;[1.39,1.79]\) & \(0.0144\;[0.0120,0.0168]\) & \(-0.0471\;[-0.0505,-0.0439]\) \\
DreamDojo-LAM~\cite{gao2026dreamdojo} & \(0.86\;[0.61,1.11]\) & \(0.0111\;[0.0094,0.0128]\) & \(-0.0738\;[-0.0770,-0.0705]\) \\
\addlinespace[2pt]
\multicolumn{4}{@{}l}{\emph{Table~\ref{tab:sim61}: MotionPairBench-Sim, 61 frames, zero-shot (90 clips; 38 clusters)}} \\
DreamDojo-LAM~\cite{gao2026dreamdojo} & \(3.25\;[2.72,3.76]\) & \(0.1004\;[0.0859,0.1145]\) & \(-0.1339\;[-0.1512,-0.1144]\) \\
A2World~\cite{huang2026a2world} & \(4.85\;[4.05,5.70]\) & \(0.3092\;[0.2883,0.3303]\) & \(-0.4406\;[-0.4758,-0.4051]\) \\
OSCAR~\cite{wu2026oscar} & \(0.61\;[0.05,1.20]\) & \(0.0251\;[0.0062,0.0489]\) & \(-0.0192\;[-0.0341,-0.0046]\) \\
Genie Sim Dream~\cite{agibot2026geniesimdream} & \(3.54\;[2.70,4.30]\) & \(0.0287\;[0.0078,0.0494]\) & \(-0.1074\;[-0.1280,-0.0849]\) \\
\addlinespace[2pt]
\multicolumn{4}{@{}l}{\emph{Table~\ref{tab:sim61}: MotionPairBench-Sim, 61 frames, clean-only (90 clips; 38 clusters)}} \\
BWM~\cite{bwmteam2026bwm} & \(4.29\;[3.61,4.92]\) & \(0.0534\;[0.0388,0.0662]\) & \(-0.0640\;[-0.0856,-0.0443]\) \\
\addlinespace[2pt]
\multicolumn{4}{@{}l}{\emph{Table~\ref{tab:sim61}: MotionPairBench-Sim, 61 frames, clean+random+failure}} \\
DreamTrue~\cite{li2026dreamtrue} & \(0.4626\;[0.3108,0.6519]\) & \(0.0033\;[-0.0017,0.0102]\) & \(-0.0190\;[-0.0365,-0.0048]\) \\
\addlinespace[2pt]
\multicolumn{4}{@{}l}{\emph{Table~\ref{tab:cycle_transfer}: round-trip transfer (540 clips; 288 clusters)}} \\
AdaWorld~\cite{gao2025adaworld} & \(4.79\;[4.57,5.03]\) & \(0.1152\;[0.1091,0.1213]\) & \(-0.2306\;[-0.2356,-0.2256]\) \\
DisMo~\cite{resslerantal2025dismo} & \(0.90\;[0.72,1.09]\) & \(0.0150\;[0.0111,0.0189]\) & \(-0.0432\;[-0.0458,-0.0408]\) \\
FlexAM~\cite{sheng2026flexam} & \(1.12\;[0.94,1.30]\) & \(0.0260\;[0.0226,0.0295]\) & \(-0.0560\;[-0.0588,-0.0534]\) \\
RynnWorld-Latent~\cite{zhao2026rynnworldlatent} & \(1.60\;[1.42,1.78]\) & \(0.0218\;[0.0183,0.0254]\) & \(-0.0580\;[-0.0615,-0.0547]\) \\
DreamDojo-LAM~\cite{gao2026dreamdojo} & \(3.70\;[3.44,3.97]\) & \(0.0714\;[0.0642,0.0788]\) & \(-0.0631\;[-0.0670,-0.0594]\) \\
\bottomrule
\end{tabular*}
\end{table*}

\begin{table*}[!tp]
\centering
\caption{Paired video-quality differences for self-reconstruction (MoBridge-13) and transfer driven by retargeted source actions (MoBridge-13-AC). Human-target body-motion comparisons under retargeted actions use the clips scored for both methods.}
\label{tab:rgbci_extra}
\papertablestyle
\begin{tabular*}{\textwidth}{@{\extracolsep{\fill}}lccc@{}}
\toprule
Baseline & $\Delta$PSNR (dB) [95\% CI] & $\Delta$SSIM [95\% CI] & $\Delta$LPIPS [95\% CI] \\
\midrule
\multicolumn{4}{@{}l}{\emph{Table~\ref{tab:motionpair_reconstruction_controls}: self-reconstruction, robot targets (320 clips; 307 clusters)}} \\
AdaWorld~\cite{gao2025adaworld} & \(5.23\;[4.98,5.49]\) & \(0.1358\;[0.1280,0.1439]\) & \(-0.2207\;[-0.2262,-0.2156]\) \\
DisMo~\cite{resslerantal2025dismo} & \(1.03\;[0.82,1.24]\) & \(0.0100\;[0.0064,0.0137]\) & \(-0.0160\;[-0.0183,-0.0138]\) \\
FlexAM~\cite{sheng2026flexam} & \(-1.04\;[-1.21,-0.85]\) & \(-0.0127\;[-0.0158,-0.0095]\) & \(-0.0053\;[-0.0076,-0.0033]\) \\
RynnWorld-Latent~\cite{zhao2026rynnworldlatent} & \(1.40\;[1.19,1.60]\) & \(0.0103\;[0.0074,0.0132]\) & \(-0.0147\;[-0.0164,-0.0131]\) \\
DreamDojo-LAM~\cite{gao2026dreamdojo} & \(2.97\;[2.66,3.28]\) & \(0.0419\;[0.0340,0.0504]\) & \(-0.0272\;[-0.0309,-0.0237]\) \\
\addlinespace[2pt]
\multicolumn{4}{@{}l}{\emph{Table~\ref{tab:motionpair_reconstruction_controls}: self-reconstruction, human targets (220 clips; 207 clusters)}} \\
AdaWorld~\cite{gao2025adaworld} & \(6.28\;[5.94,6.61]\) & \(0.1190\;[0.1088,0.1291]\) & \(-0.2029\;[-0.2101,-0.1958]\) \\
DisMo~\cite{resslerantal2025dismo} & \(0.31\;[0.07,0.54]\) & \(-0.0025\;[-0.0066,0.0017]\) & \(-0.0087\;[-0.0099,-0.0075]\) \\
FlexAM~\cite{sheng2026flexam} & \(-0.82\;[-1.12,-0.49]\) & \(-0.0168\;[-0.0229,-0.0105]\) & \(-0.0108\;[-0.0165,-0.0066]\) \\
RynnWorld-Latent~\cite{zhao2026rynnworldlatent} & \(2.07\;[1.80,2.35]\) & \(0.0329\;[0.0265,0.0394]\) & \(-0.0200\;[-0.0218,-0.0182]\) \\
DreamDojo-LAM~\cite{gao2026dreamdojo} & \(2.65\;[2.31,2.99]\) & \(0.0497\;[0.0401,0.0597]\) & \(-0.0248\;[-0.0289,-0.0212]\) \\
\addlinespace[2pt]
\multicolumn{4}{@{}l}{\emph{Table~\ref{tab:motionpair_action_motion_types}: retargeted action, AgiBot targets, body motion (90 clips; 87 clusters)}} \\
DreamDojo-AC~\cite{gao2026dreamdojo} & \(1.59\;[1.11,2.08]\) & \(0.0274\;[0.0163,0.0394]\) & \(-0.0174\;[-0.0247,-0.0112]\) \\
A2World~\cite{huang2026a2world} & \(1.95\;[1.42,2.51]\) & \(0.0456\;[0.0354,0.0562]\) & \(-0.0294\;[-0.0365,-0.0228]\) \\
DreamTrue~\cite{li2026dreamtrue} & \(1.91\;[1.43,2.39]\) & \(0.0200\;[0.0127,0.0277]\) & \(-0.0170\;[-0.0231,-0.0116]\) \\
OSCAR~\cite{wu2026oscar} & \(2.21\;[1.53,2.94]\) & \(0.0544\;[0.0331,0.0794]\) & \(-0.0317\;[-0.0465,-0.0195]\) \\
Genie Sim Dream~\cite{agibot2026geniesimdream} & \(-0.34\;[-0.73,0.04]\) & \(-0.0096\;[-0.0152,-0.0039]\) & \(-0.0057\;[-0.0083,-0.0034]\) \\
\addlinespace[2pt]
\multicolumn{4}{@{}l}{\emph{Table~\ref{tab:motionpair_action_motion_types}: retargeted action, AgiBot targets, camera motion (30 clips; 29 clusters)}} \\
DreamDojo-AC~\cite{gao2026dreamdojo} & \(3.27\;[1.88,4.85]\) & \(0.0859\;[0.0582,0.1153]\) & \(-0.0728\;[-0.0965,-0.0506]\) \\
A2World~\cite{huang2026a2world} & \(3.49\;[2.23,5.01]\) & \(0.1007\;[0.0735,0.1287]\) & \(-0.0837\;[-0.1080,-0.0616]\) \\
DreamTrue~\cite{li2026dreamtrue} & \(2.26\;[1.18,3.45]\) & \(0.0547\;[0.0236,0.0876]\) & \(-0.0422\;[-0.0664,-0.0202]\) \\
OSCAR~\cite{wu2026oscar} & \(3.44\;[2.39,4.52]\) & \(0.1057\;[0.0696,0.1441]\) & \(-0.0999\;[-0.1415,-0.0622]\) \\
Genie Sim Dream~\cite{agibot2026geniesimdream} & \(2.49\;[0.78,4.42]\) & \(0.0746\;[0.0275,0.1266]\) & \(-0.0861\;[-0.1343,-0.0442]\) \\
\addlinespace[2pt]
\multicolumn{4}{@{}l}{\emph{Table~\ref{tab:motionpair_action_motion_types}: retargeted action, human targets, body motion (178 clips; 151 clusters)}} \\
JointControlVideo~\cite{zhang2026jointcontrol} & \(5.14\;[4.74,5.54]\) & \(0.1164\;[0.1018,0.1314]\) & \(-0.0480\;[-0.0547,-0.0418]\) \\
Hand2World~\cite{wang2026hand2world} & \(10.16\;[9.52,10.80]\) & \(0.1901\;[0.1724,0.2080]\) & \(-0.2164\;[-0.2362,-0.1973]\) \\
Mask2IV~\cite{li2026mask2iv} & \(2.85\;[2.57,3.14]\) & \(0.0626\;[0.0545,0.0711]\) & \(-0.0441\;[-0.0470,-0.0412]\) \\
\addlinespace[2pt]
\multicolumn{4}{@{}l}{\emph{Table~\ref{tab:motionpair_action_motion_types}: retargeted action, human targets, camera motion (40 clips; 34 clusters)}} \\
JointControlVideo~\cite{zhang2026jointcontrol} & \(1.26\;[0.74,1.77]\) & \(0.0195\;[0.0033,0.0355]\) & \(-0.0159\;[-0.0305,0.0006]\) \\
Hand2World~\cite{wang2026hand2world} & \(5.11\;[4.16,6.06]\) & \(0.0842\;[0.0629,0.1050]\) & \(-0.1476\;[-0.1817,-0.1152]\) \\
Mask2IV~\cite{li2026mask2iv} & \(0.89\;[0.44,1.44]\) & \(0.0096\;[-0.0031,0.0240]\) & \(-0.0387\;[-0.0502,-0.0278]\) \\
\bottomrule
\end{tabular*}
\end{table*}

\begin{table*}[!tp]
\centering
\caption{Paired differences in motion and control errors (first method minus comparator). Negative differences favor the first method throughout. Intervals are per-comparison 95\% bootstrap percentile intervals from 20,000 resamples. For (a,b), clips linked by a source or target recording are resampled together; for (c), the four control combinations of each target stay together.}
\label{tab:motion_control_ci}
\papertablestyle
\begin{tabular*}{\textwidth}{@{\extracolsep{\fill}}llrrr@{}}
\toprule
Comparison & Error metric & Support & Mean difference & 95\% CI \\
\midrule
\multicolumn{5}{@{}l}{\emph{(a) Transfer ablations on common observations (Sec.~\ref{app:ablation_protocol})}} \\
Full vs.\ No cross & TCP ADE (mm) & 217 clips & \(-4.451\) & \([-6.32,-2.79]\) \\
 & TCP FDE (mm) & 209 clips & \(-5.46\) & \([-12.45,0.53]\) \\
 & Opening \(\Delta\)-MAE (mm) & 217 clips & \(-1.28\) & \([-2.88,-0.31]\) \\
\addlinespace[2pt]
Full vs.\ Joint+Cam & TCP ADE (mm) & 217 clips & \(-16.077\) & \([-25.71,-6.58]\) \\
 & TCP FDE (mm) & 209 clips & \(-25.48\) & \([-36.81,-15.63]\) \\
 & TCP rotation (\(^\circ\)) & 217 clips & \(-5.352\) & \([-9.84,-2.16]\) \\
 & Opening \(\Delta\)-MAE (mm) & 217 clips & \(-2.81\) & \([-4.07,-1.84]\) \\
 & Camera RotErr (\(^\circ\)) & 80 clips & \(-0.070\) & \([-0.132,-0.013]\) \\
 & Camera TransErr (normalized) & 78 clips & \(-0.021\) & \([-0.050,0.006]\) \\
\midrule
\multicolumn{5}{@{}l}{\emph{(b) Video-driven transfer to human targets, pairwise common hand-frames (Table~\ref{tab:video_comparison})}} \\
MoBridge-13 vs.\ FlexAM~\cite{sheng2026flexam} & TCP ADE (mm) & 178 clips & \(-0.30\) & \([-4.16,3.17]\) \\
MoBridge-13 vs.\ DreamDojo-LAM~\cite{gao2026dreamdojo} & TCP ADE (mm) & 177 clips & \(-0.35\) & \([-4.91,4.32]\) \\
\midrule
\multicolumn{5}{@{}l}{\emph{(c) Independent body-motion and camera control on a fixed target (Table~\ref{tab:independent_control})}} \\
MoBridge-13 vs.\ FlexAM~\cite{sheng2026flexam} & TCP following (mm) & 12 targets & \(-7.35\) & \([-12.17,-2.33]\) \\
 & TCP drift under camera swap (mm) & 12 targets & \(-8.38\) & \([-19.06,3.42]\) \\
 & Camera rotation drift under body swap (\(^\circ\)) & 24 targets & \(-1.42\) & \([-2.23,-0.73]\) \\
 & Camera translation drift under body swap (normalized) & 24 targets & \(-0.371\) & \([-0.441,-0.299]\) \\
\bottomrule
\end{tabular*}
\end{table*}

\section{Discussion}
\label{app:limitations}

\paragraph{Limitations.}
MoBridge transfers TCP motion relative to the target's initial pose. If an object is farther from the target gripper than it was in the demonstration, faithfully reproducing the reach can leave the gripper closing short of the object. The same TCP path can also admit several arm configurations. We screen the labels used for cross-pair supervision, but do not check that a target robot can follow the entire path within its joint limits and without collisions. Our offline benchmarks measure motion fidelity. Whether the transferred motion succeeds in closed-loop execution, or whether training a policy on the generated demonstrations improves task success, remains open.

\clearpage
\clearpage
\clearpage

\end{document}